\pdfoutput=1

\documentclass[preprint,5p]{elsarticle}
\PassOptionsToPackage{dvipsnames}{xcolor}
\usepackage{graphicx} 
\usepackage[utf8]{inputenc}
\usepackage{amsmath}
\usepackage{enumitem}
\usepackage{geometry}
\usepackage[most]{tcolorbox}
\usepackage{listings}
\usepackage{colortbl}

\usepackage{tikz}
\usetikzlibrary{shapes, arrows.meta, positioning, shadows, calc}
\usetikzlibrary{shapes, arrows.meta, positioning, shadows, decorations.pathmorphing}
\usepackage{xcolor}
\usetikzlibrary{shapes.geometric, arrows.meta, positioning, fit, decorations.pathreplacing}

\definecolor{iotblue}{RGB}{52, 152, 219}
\definecolor{llmgreen}{RGB}{46, 204, 113}
\definecolor{ragpurple}{RGB}{155, 89, 182}
\definecolor{standardorange}{RGB}{230, 126, 34}
\definecolor{conflictred}{RGB}{231, 76, 60}
\definecolor{lightgray}{RGB}{236, 240, 241}

\definecolor{delim}{RGB}{20,105,176}
\definecolor{numb}{RGB}{106, 109, 32}
\definecolor{string}{rgb}{0.64,0.08,0.08}

\lstdefinelanguage{json}{
    frame=single,
    rulecolor=\color{black},
    showspaces=false,
    showtabs=false,
    breaklines=true,
    upquote=true,
    morestring=[b]",
    stringstyle=\color{string},
    literate=
     *{0}{{{\color{numb}0}}}{1}
      {1}{{{\color{numb}1}}}{1}
      {2}{{{\color{numb}2}}}{1}
      {3}{{{\color{numb}3}}}{1}
      {4}{{{\color{numb}4}}}{1}
      {5}{{{\color{numb}5}}}{1}
      {6}{{{\color{numb}6}}}{1}
      {7}{{{\color{numb}7}}}{1}
      {8}{{{\color{numb}8}}}{1}
      {9}{{{\color{numb}9}}}{1}
      {\{}{{{\color{delim}{\{}}}}{1}
      {\}}{{{\color{delim}{\}}}}}{1}
      {[}{{{\color{delim}{[}}}}{1}
      {]}{{{\color{delim}{]}}}}{1},
}
\makeatletter
\def\lst@lettertrue{\let\lst@ifletter\iffalse}
\makeatother

\usepackage{amssymb}
\usepackage{booktabs}
\usepackage{multirow, makecell}
\usepackage{multicol}

\newcommand{\inlinecode}[1]{
  \texttt{
    \setlength{\spaceskip}{0.5em plus 1em minus 0.1em}
    \ifdim\lastskip>0pt \unskip\hspace{0.5em plus 0.5em minus 0.1em}\fi
    #1
  }
}

\usepackage[acronym]{glossaries}

\makeglossaries

\newacronym{rs}{RS}{reasoning-specialized}
\newacronym{cs}{CS}{code-specialized}
\newacronym{dm}{DM}{data model}
\newacronym{sdm}{SDM}{smart data model}
\newacronym{gp}{GP}{general purpose}
\newacronym{llm}{LLM}{large language model}
\newacronym{er}{ER}{entity resolution}
\newacronym{sem}{SEM}{Subject Exact Match}
\newacronym{dmem}{DMEM}{Data Model Exact Match}
\newacronym{aid}{AID}{Average Inference Duration}
\newacronym{iot}{IoT}{Internet of Things}
\newacronym{lm}{LM}{language model}
\newacronym{ml}{ML}{Machine Learning}
\newacronym{dl}{DL}{Deep Learning}
\newacronym{wot}{WoT}{Web of Things}
\newacronym{saref}{SAREF}{Smart Applications REFerence Ontology}
\newacronym{ogc}{OGC}{Open Geospatial Consortium}
\newacronym{fhir}{FHIR}{Fast Healthcare Interoperability Resources}
\newacronym{mim}{MIM}{Minimum Interoperability Mechanisms}
\newacronym{oasc}{OASC}{Open Agile Smart City}
\newacronym{opcua}{OPC UA}{Open Platform Communications Unified Architecture}
\newacronym{shacl}{SHACL}{Shapes Constraint Language}
\newacronym{diim}{DIIM}{Data and Information Interoperability Model}
\newacronym{mda}{MDA}{Model-Driven Architecture}
\newacronym{swn}{SWN}{Smart Water Networks}
\newacronym{bimiotdi}{BIM-IoTDI}{BIM-IoT Data Integration}
\newacronym{bim}{BIM}{Building Information Modeling}
\newacronym{tfidf}{TF-IDF}{Term Frequency–Inverse Document Frequency}
\newacronym{fair}{FAIR}{Findable, Accessible, Interoperable, Reusable}
\newacronym{hpc}{HPC}{High-Performance Computing}
\newacronym{cc}{CC}{Compute Continuum}

\definecolor{light-green}{HTML}{7cf280}
\definecolor{light-yellow}{HTML}{ffe987}
\definecolor{light-red}{HTML}{fc9595}

\usepackage{caption}
\usepackage{newfloat}
\usepackage{placeins}
\usepackage{tcolorbox}
\usepackage[breaklinks=true]{hyperref}
\DeclareFloatingEnvironment[
  fileext=lob,
  listname={List of Boxes},
  name=Listing,
  placement=htp,
]{BOX}

\usepackage{amsmath,amssymb}
\usepackage{float}
\usepackage{pgfplots}
\pgfplotsset{compat=1.18}
\usetikzlibrary{shapes, arrows.meta, positioning, shadows, calc}
\usetikzlibrary{shapes, arrows.meta, positioning, shadows, decorations.pathmorphing}
\usetikzlibrary{shapes.geometric, arrows.meta, positioning, fit, decorations.pathreplacing}
\definecolor{iotblue}{RGB}{52, 152, 219}
\definecolor{llmgreen}{RGB}{46, 204, 113}
\definecolor{ragpurple}{RGB}{155, 89, 182}
\definecolor{standardorange}{RGB}{230, 126, 34}
\definecolor{conflictred}{RGB}{231, 76, 60}
\definecolor{lightgray}{RGB}{236, 240, 241}
\definecolor{delim}{RGB}{20,105,176}
\definecolor{numb}{RGB}{106, 109, 32}
\definecolor{string}{rgb}{0.64,0.08,0.08}
\usepackage{collcell}
\usepackage{etoolbox}
\usepackage{multirow}
\definecolor{light-green}{HTML}{7cf280}
\definecolor{light-yellow}{HTML}{ffe987}
\definecolor{light-red}{HTML}{fc9595}
\usepackage{academicons}
\usepackage{stfloats}
\definecolor{idcolor}{HTML}{A6CE39}
\newcommand{\orcid}[1]{\href{https://orcid.org/#1}{\color{idcolor}\aiOrcid}}
\newif\ifshowchecks \showcheckstrue

\newif\iftypestripped \typestrippedfalse
\newif\ifblind \blindfalse

\definecolor{RedOrange}{rgb}{1.0,0.33,0.0}
\usepackage{orcidlink}
\usepackage{longtable}
\usepackage{changepage}
\usepackage{adjustbox}
\newacronym{em}{EM}{entity matching}
\newacronym{dmi}{DMI}{data model identification}
\newacronym{moe}{MoE}{mixture-of-experts}

\title{Lightweight Language Models for Entity Resolution to Smart Data Models: Benchmarks across the Compute Continuum and Edge-Fog Environments}
\author[add1]{Motaz Saad\,\orcidlink{0000-0002-1080-7276}}
\ead{motazk.saad@unisalento.it}
\author[add1]{Cristian Martella\,\orcidlink{0000-0001-9751-9367}}
\ead{cristian.martella@unisalento.it}
\author[add1]{Antonella Longo\,\orcidlink{0000-0002-6902-0160}}
\ead{antonella.longo@unisalento.it}
\author[add1]{Angelo Martella\,\orcidlink{0000-0002-1082-7293}\corref{cor1}}
\ead{angelo.martella@unisalento.it}
\address[add1]{Department of Engineering for Innovation, University of Salento, Lecce, Italy}
\cortext[cor1]{Corresponding author}
\date{}

\begin{document}
\begin{sloppypar}
\begin{abstract}
Entity resolution (ER) over heterogeneous IoT data requires each incoming entity to be related to a shared, FAIR-compliant representation such as a Smart Data Model (SDM). This article evaluates lightweight open-source language models (LMs) for this data model identification step with two benchmarks that share the task, the constrained prompt and the scoring rule but differ in SDM snapshot, model set and hardware. Benchmark A evaluates 21 models (0.5B--4B parameters) on 263 SDMs from seven domains, compares them with lexical and dense retrieval baselines, and validates selected models on Raspberry Pi 4, BeagleBone AI-64 and Jetson AGX Orin. Benchmark B evaluates 25 open-weight models (0.27B--120B parameters) on 228 SDMs from three domains on a fog-class workstation, with confidence intervals and an analysis of output validity and abstention under constrained selection and unconstrained generation. In both benchmarks, the two protocols rank models differently, output-format failures depend on the model release and prompt rather than on size, and accuracy is not monotonic in parameter count; in Benchmark B, accuracy saturates at 85--90\% from about 4--8B parameters. Both benchmarks use canonical repository examples, so the results are an upper bound for the cold-start onboarding of real vendor payloads, which remains to be tested.
\end{abstract}
\maketitle

\section{Introduction}
\label{s:introduction}
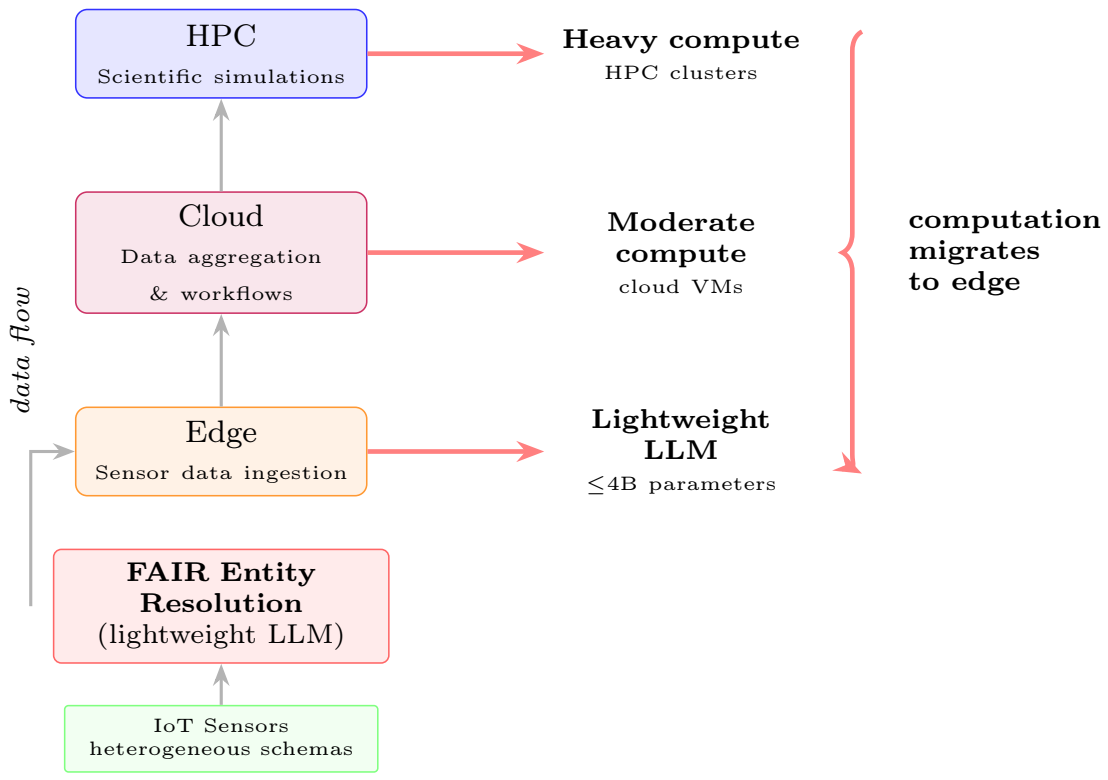
\begin{figure}[!htb]
\centering
\resizebox{\linewidth}{!}{
\begin{tikzpicture}[
    tier/.style={rectangle, rounded corners=3pt, draw=#1!80, fill=#1!10,
                 text width=2.4cm, align=center, minimum height=0.8cm, font=\footnotesize},
    arrow/.style={-{Stealth[length=2mm]}, thick, draw=gray!60},
    carr/.style={-{Stealth[length=2.5mm]}, very thick, draw=red!50},
    lbl/.style={font=\footnotesize\bfseries},
    note/.style={font=\scriptsize, align=center, text width=2.2cm}
]
\node[tier=blue]   (hpc)   at (0, 4)   {HPC\\{\tiny Scientific simulations}};
\node[tier=purple] (cloud) at (0, 2.2) {Cloud\\{\tiny Data aggregation \& workflows}};
\node[tier=orange] (edge)  at (0, 0.4) {Edge\\{\tiny Sensor data ingestion}};

\node[draw=red!60, fill=red!8, rounded corners=2pt,
      text width=2.8cm, align=center, font=\scriptsize, minimum height=0.5cm]
      (fair) at (0, -1.0) {\textbf{FAIR Entity Resolution}\\(lightweight LLM)};

\node[draw=green!50, fill=green!5, rounded corners=1pt,
      text width=2.6cm, align=center, font=\tiny, minimum height=0.5cm]
      (sensors) at (0, -2.2) {IoT Sensors\\{\tiny heterogeneous schemas}};

\draw[arrow] (sensors.north) -- (fair.south);
\draw[arrow] (fair.west) ++(-0.2,0) |- (edge.west);
\draw[arrow] (edge.north) -- (cloud.south);
\draw[arrow] (cloud.north) -- (hpc.south);
\node[font=\scriptsize\itshape, rotate=90] at (-1.8, 1.3) {data flow};

\draw[carr] (hpc.east) -- ++(1.6,0) node[right, note] {\textbf{Heavy compute}\\{\tiny HPC clusters}};
\draw[carr] (cloud.east) -- ++(1.6,0) node[right, note] {\textbf{Moderate compute}\\{\tiny cloud VMs}};
\draw[carr] (edge.east) -- ++(1.6,0) node[right, note] {\textbf{Lightweight LLM}\\{\tiny $\leq$4B parameters}};

\draw[carr, decorate, decoration={brace, amplitude=5pt, mirror}]
  (5.8, 4.2) -- (5.8, 0.2)
  node[midway, right=8pt, font=\scriptsize\bfseries, align=left] {computation\\migrates\\to edge};
\end{tikzpicture}
}
\caption{Conceptual convergence of the compute continuum: data flows from edge sensors through cloud intermediaries to HPC resources (left), while lightweight LLM-based \gls{fair} entity resolution migrates computation from centralized tiers to the edge (right), enabling automated data standardization at the point of ingestion.}
\label{fig:cc-convergence}
\end{figure}

The convergence of \gls{hpc}, cloud, and edge infrastructures into a \gls{cc} (Figure~\ref{fig:cc-convergence}) is transforming eScience by enabling scientific workflows to operate across heterogeneous, distributed environments~\cite{Montella2026,Masip-Bruin2024,Sedlak2024,Cardellini2025}. A fundamental requirement for such workflows is \gls{fair} data interoperability: data ingested at the edge must be standardized and semantically aligned before it can be processed, analyzed, and archived across distributed continuum resources. However, the proliferation of heterogeneous data sources across domains such as smart cities, energy management, and environmental monitoring poses significant challenges to automated data standardization, particularly at resource-constrained edge nodes where traditional schema matching and ontology alignment approaches are impractical. \Glspl{sdm} play a critical role in the data standardization landscape, providing harmonized representation formats across multiple industrial domains. This paper aims to systematically evaluate the feasibility of lightweight open-source \glspl{lm} for \gls{fair}-enabling entity resolution within the \gls{cc}. To achieve this, the study explores a range of \gls{gp}, \gls{rs}, and \gls{cs} models, benchmarking their performance on diverse \Glspl{sdm} drawn from multiple domains.

Throughout this article, \emph{lightweight} language models are what the literature increasingly calls \emph{small language models} (SLMs): models small enough to run locally on an edge device, a single GPU or a fog server, without access to a cloud service. There is no agreed parameter threshold. One survey of open-source SLMs considers models with 100M--5B parameters~\cite{Lu2024SLMSurvey}, which is consistent with the $\leq$4B bound used for edge deployment in this work, whereas another characterizes SLMs as models in the 1--8B range~\cite{Gupta2025SLMSurvey}; further surveys describe SLMs by their deployment setting and efficiency rather than by a fixed bound~\cite{Wang2024SLMSurvey,Nguyen2024SLMSurvey}. Benchmark~A follows the stricter convention (at most 4B parameters). Benchmark~B spans 0.27B--120B parameters: its models up to 8B fall within the broader convention, and the larger models serve as references for what fog-class hardware can additionally support.

A representative scenario is one where environmental sensors and monitoring stations from four different vendors transmit data to a centralized repository. Despite measuring identical physical phenomena (such as temperature and humidity) and tracking the same types of entities (\textit{customers} or \textit{users}), each vendor employs distinct attribute naming conventions and data schemas. For instance, temperature readings are variously encoded as \textit{temperature}, \textit{temp}, \textit{ambientTemp}, and \textit{tmp}, while customer identifiers appear as \textit{client}, \textit{customer}, \textit{cust}, and \textit{person}. This syntactic heterogeneity, combined with the absence of standardized metadata vocabularies, creates substantial barriers to semantic interoperability and automated data fusion, underscoring the need for sophisticated ontology alignment and schema matching techniques in modern \gls{iot} platforms.

In this context, \gls{er} is the process of identifying and matching records that refer to the same real-world entity across different datasets or data streams. The role of \Gls{er} in data model standardization is to identify and link semantically equivalent attributes and records across heterogeneous data models, thereby enabling interoperability and consistent representation of entities across diverse systems and domains.

In the literature, various approaches exist to address \Gls{er} that can be organized into 4 main research lines based on rules, ontologies, \gls{ml} and \gls{dl} techniques, and \gls{llm} technology, respectively. The most recent studies on \glspl{llm} appear to be promising, although they are often resource- and cost intensive.
Furthermore, \Gls{er} and data model standardization primarily focus on large-scale cloud-based models or traditional heuristic approaches, and comparatively little work has investigated lightweight models suitable for edge nodes in the \gls{cc}. Less attention has also been paid to the role of entity resolution as a \gls{fair}-enabling preprocessing stage for scientific workflows. As a consequence, there is limited understanding of how different model architectures, parameter sizes, and task formulations influence classification accuracy in resource-constrained scenarios along the compute continuum. This work seeks to address these gaps with two benchmarks, covering 21 lightweight models (Benchmark~A) and 25 open-weight models (Benchmark~B) executed locally, providing practical insights and actionable recommendations for deploying automated \gls{fair} entity resolution systems in heterogeneous \gls{cc} environments. In doing so, it aims to advance the state of knowledge toward scalable, efficient, and domain-robust data integration methodologies for scientific workflows.

It is important to position this work relative to established deterministic approaches to \gls{iot} sensor onboarding. Standards such as W3C \gls{wot} Thing Descriptions\footnote{\scriptsize{\url{https://www.w3.org/TR/wot-thing-description/}}}, NGSI-LD explicit context definitions, and declarative transformation languages such as JSONata\footnote{\scriptsize{\url{https://jsonata.org/}}} provide guaranteed precision and sub-millisecond latency when device schemas are pre-registered or hand-authored mapping rules exist. For known, well-documented device types these approaches are the natural and preferred choice. However, they fundamentally require upfront manual engineering: a domain expert must author and maintain a mapping rule or Thing Description for each device type. The multi-vendor heterogeneity described above, where four vendors independently encode the same physical phenomenon using incompatible naming conventions, represents the pervasive cold-start condition encountered when integrating third-party, legacy, or previously unseen devices for which no pre-existing mapping exists. 

In this context, \gls{llm}-based \gls{er} does not compete with deterministic methods; rather, it addresses the prior step of automated entity discovery, classifying incoming data entities against a standardized \gls{sdm} taxonomy to bootstrap the onboarding process and reduce the manual authoring effort required before deterministic integration can be established.

A common approach to comparing pieces of text, such as an incoming data entity's JSON keys and candidate taxonomy entries, is to first convert each text into a numerical vector — a process known as text vectorization — and then measure the cosine of the angle between the resulting vectors. Two widely used vectorization schemes are compared in this work as baselines. The first, \gls{tfidf}, represents each text by the (weighted) frequency of its constituent tokens; it captures lexical overlap and requires no training. The second embeds the same text with a lightweight sentence encoder (\texttt{all-MiniLM-L6-v2}), producing dense, semantically-grounded vectors that can generalise beyond exact token matches. By benchmarking the surveyed \glspl{llm} against both a lexical and a semantic baseline on the same classification task, the study provides a concrete reference point for assessing when the additional cost of an \gls{llm} is justified.

This research illustrates the trade-offs between model complexity, accuracy, and inference efficiency, by systematically analyzing the performance of various lightweight models across multiple classification strategies and domain-specific datasets. Critical factors such as task formulation, model specialization, and parameter scaling are investigated, challenging conventional assumptions about the supremacy of certain architectures for structured data classification. Furthermore, this work highlights significant research gaps, including the limited focus on resource-efficient models for \gls{fair} data preparation at the edge of the \gls{cc}. Addressing this issue, the study provides foundational insights that can guide practitioners and researchers in designing scalable, accurate, and computationally feasible models for semantic data integration across the compute continuum, ultimately contributing to more interoperable and intelligent scientific workflows in smart city, energy management, and environmental monitoring domains.

This article reports two benchmarks that share the task, the constrained prompt and the scoring rule, but differ in their \gls{sdm} snapshot, model set and hardware. Benchmark~A (263 \glspl{dm} from seven domains) evaluates 21 lightweight models with at most 4B parameters on a workstation and validates the most favourable ones on three edge devices. Benchmark~B (228 \glspl{dm} from three domains) evaluates 25 open-weight models from 0.27B to 120B parameters on a single fog-class workstation and analyses output validity, abstention and the effect of removing the candidate catalogue. Sections~\ref{s:background} and~\ref{s:related_work} give the background and related work, Section~\ref{s:methods} describes the task, the \gls{sdm} snapshots, the models, the prompts, the metrics and the experimental setup of both benchmarks, Sections~\ref{s:results_a} and~\ref{s:results_b} report the results, Section~\ref{s:discussion} discusses them, including threats to validity, Section~\ref{s:rag} proposes a retrieval-augmented generation (RAG) pipeline that addresses some of the observed limitations, and Section~\ref{s:conclusions} concludes. Because the two benchmarks differ in snapshot, model set and protocol details, absolute accuracies are not compared across them; cross-benchmark statements are limited to qualitative patterns observed in both.

\section{Background}
\label{s:background}

This section establishes the conceptual foundations for this study: \gls{dm} standardization, \gls{fair} principles in the \gls{cc}, and the \gls{er} process. The following section reviews related work.

Schema and attribute name resolution is a fundamental task in data integration, enabling systems to identify semantically equivalent attributes across heterogeneous \Glspl{dm} (e.g., mapping "cust\_id" to "customerID"). Traditional approaches rely on lexical similarity, rule-based heuristics, or supervised \gls{ml}, but these methods often struggle with semantic heterogeneity and lack scalability.

Recent research explores the use of \Glspl{llm} for schema and attribute-level matching, leveraging their contextual and semantic understanding.

\begin{figure}[!h]
\centering
\definecolor{iotblue}{RGB}{52, 152, 219}
\definecolor{llmgreen}{RGB}{46, 204, 113}
\definecolor{conflictred}{RGB}{231, 76, 60}
\begin{tikzpicture}[
    node distance=0.4cm and 0.4cm,
    vendor/.style={
        rectangle, rounded corners=3pt,
        minimum width=2.2cm, minimum height=0.8cm,
        text centered, font=\scriptsize\sffamily,
        draw=iotblue!70, fill=iotblue!10, text=black,
        line width=0.6pt
    },
    repo/.style={
        rectangle, rounded corners=4pt,
        minimum width=2.0cm, minimum height=0.8cm,
        text centered, font=\scriptsize\sffamily\bfseries,
        draw=llmgreen!70, fill=llmgreen!10, text=black,
        line width=0.9pt
    },
    arr/.style={-Stealth, thin, gray!60}
]

\node[vendor] (v1) at (0.27, 3.9) {
    \begin{tabular}{ll}
    \multicolumn{2}{c}{\textbf{Vendor A}}\\[1pt]
    {\scriptsize\ttfamily\color{conflictred}\textbf{temperature}} & {\scriptsize\ttfamily 22.5}\\
    {\scriptsize\ttfamily\color{gray!70} humidity}                & {\scriptsize\ttfamily 60.1}\\
    {\scriptsize\ttfamily\color{conflictred}\textbf{client}}      & {\scriptsize\ttfamily "C-001"}\\
    {\scriptsize\ttfamily\color{gray!70} location}                & {\scriptsize\ttfamily "Rome"}
    \end{tabular}
};

\node[vendor] (v2) at (0, 2.0) {
    \begin{tabular}{ll}
    \multicolumn{2}{c}{\textbf{Vendor B}}\\[1pt]
    {\scriptsize\ttfamily\color{conflictred}\textbf{temp}}        & {\scriptsize\ttfamily 22.5}\\
    {\scriptsize\ttfamily\color{gray!70} relHumidity}             & {\scriptsize\ttfamily 0.601}\\
    {\scriptsize\ttfamily\color{conflictred}\textbf{customer}}    & {\scriptsize\ttfamily "C001"}\\
    {\scriptsize\ttfamily\color{gray!70} coords}                  & {\scriptsize\ttfamily [41.9,12.5]}
    \end{tabular}
};

\node[vendor] (v3) at (0.066, 0.1) {
    \begin{tabular}{ll}
    \multicolumn{2}{c}{\textbf{Vendor C}}\\[1pt]
    {\scriptsize\ttfamily\color{conflictred}\textbf{ambientTemp}} & {\scriptsize\ttfamily 295.65}\\
    {\scriptsize\ttfamily\color{gray!70} hum}                     & {\scriptsize\ttfamily 60}\\
    {\scriptsize\ttfamily\color{conflictred}\textbf{cust}}        & {\scriptsize\ttfamily "client-1"}\\
    {\scriptsize\ttfamily\color{gray!70} geoPos}                  & {\scriptsize\ttfamily "41N,12E"}
    \end{tabular}
};

\node[vendor] (v4) at (0, -1.8) {
    \begin{tabular}{ll}
    \multicolumn{2}{c}{\textbf{Vendor D}}\\[1pt]
    {\scriptsize\ttfamily\color{conflictred}\textbf{tmp}}         & {\scriptsize\ttfamily "22.5C"}\\
    {\scriptsize\ttfamily\color{gray!70} moistureLevel}           & {\scriptsize\ttfamily 60.13}\\
    {\scriptsize\ttfamily\color{conflictred}\textbf{person}}      & {\scriptsize\ttfamily "usr\_001"}\\
    {\scriptsize\ttfamily\color{gray!70} position}                & {\scriptsize\ttfamily "Rome,IT"}
    \end{tabular}
};

\node[repo] (repo) at (4.4, 2.0) {
    \begin{tabular}{c}
    \textbf{Centralized}\\
    \textbf{Repository}\\[3pt]
    {\scriptsize\sffamily\color{gray!70} Heterogeneous}\\
    {\scriptsize\sffamily\color{gray!70} Data Store}
    \end{tabular}
};

\draw[arr] (v1.east) -- ++(0.4,0) |- (repo.west);
\draw[arr] (v2.east) -- ++(0.4,0) |- (repo.west);
\draw[arr] (v3.east) -- ++(0.4,0) |- (repo.west);
\draw[arr] (v4.east) -- ++(0.4,0) |- (repo.west);

\node[
    rectangle, rounded corners=2pt,
    draw=conflictred!60, fill=conflictred!8,
    text width=2.6cm, align=left,
    font=\scriptsize\sffamily,
    line width=0.6pt
] (conflict) at (4.4, -0.9) {
    {\color{conflictred}\textbf{Schema Conflicts}}\\[2pt]
    \textit{Temperature:}\\
    {\ttfamily\scriptsize °C vs K vs string}\\[1pt]
    \textit{Humidity:}\\
    {\ttfamily\scriptsize \% vs ratio vs integer}\\[1pt]
    \textit{Customer ID:}\\
    {\ttfamily\scriptsize 4 different field names}\\[1pt]
    \textit{Location:}\\
    {\ttfamily\scriptsize string vs coords vs code}
};

\draw[-Stealth, conflictred!50, dashed, thin]
    (repo.south) -- (conflict.north);

\foreach \v in {v1, v2, v3, v4}{
    \node[
        circle, fill=iotblue!30, draw=iotblue!60,
        minimum size=0.25cm, line width=0.5pt
    ] at (\v.north west) {};
}

\end{tikzpicture}
\caption{Cross vendors and domain semantic heterogeneity in \gls{iot}. Same physical phenomena, different names and formats $\Rightarrow$ Semantic heterogeneity across vendors and domains.}
\label{fig:vendor_heterogeneity}
\vspace{-.25cm}
\end{figure}
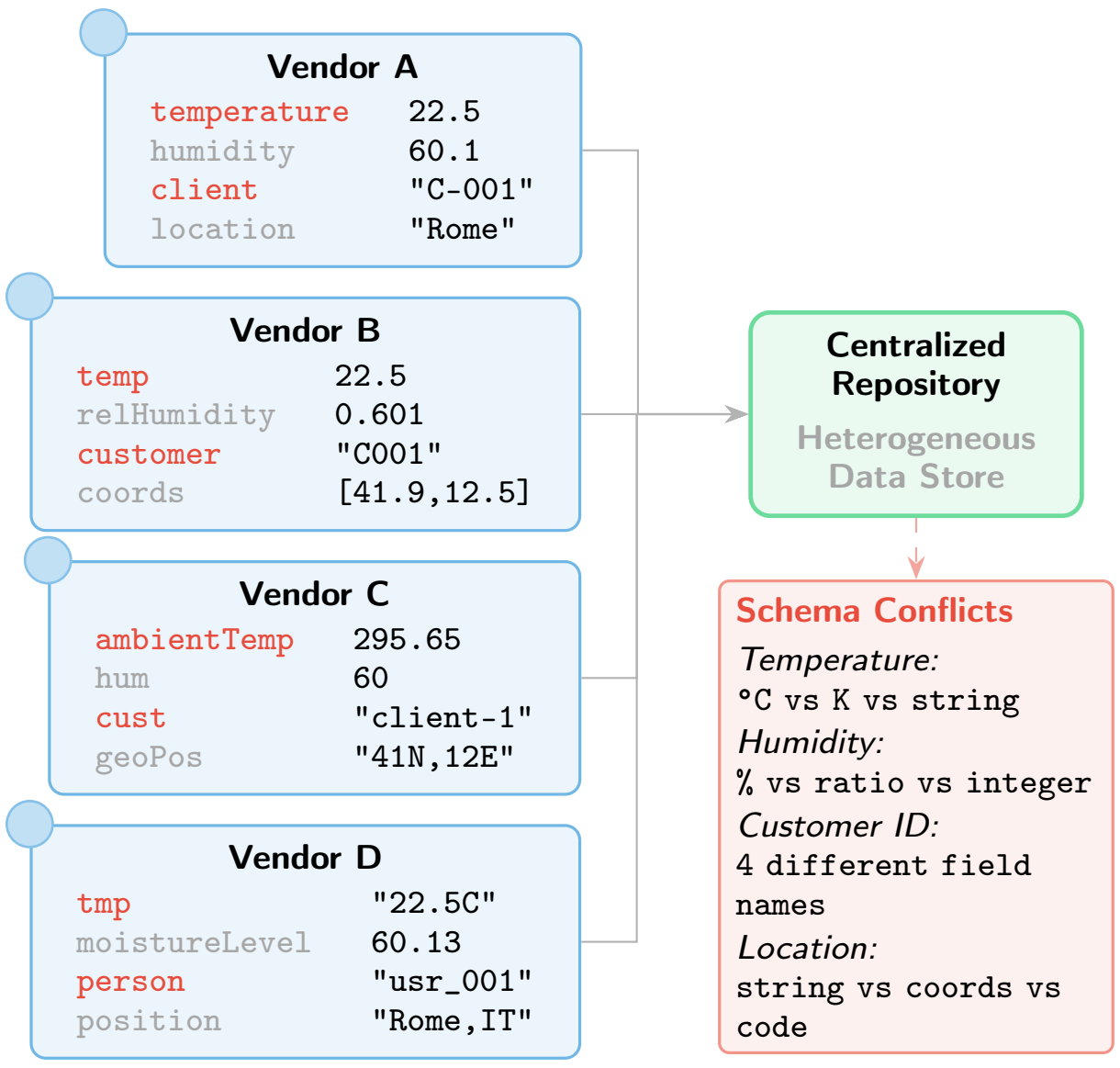

\subsection{Data Model Standardization}
\label{ss:data_model_standardization}
Entity \gls{dm} standardization involves creating consistent, interoperable frameworks for representing and exchanging data about entities across different systems and domains. Such a standardization is achieved by defining and maintaining the interoperable data entity representation frameworks and by designing and implementing \Gls{er} flows.
In this sense, \Gls{er} is the process of identifying and linking records that refer to the same real-world entity across different datasets.

Entity \gls{dm} standardization has evolved along various distinct methodological trajectories optimized for different application contexts. Ontology-based semantic approaches using \gls{saref}~\cite{Bjrnskov2023}, Brick~\cite{Pereira2025}, and \gls{ogc} standards~\cite{Huang2022} dominate in \gls{iot}, building, and smart city applications where semantic richness and flexible integration of heterogeneous data sources are paramount, achieving demonstrated consistent efficiency gains in building control deployment but facing challenges with traditional modeling tool compatibility~\cite{Bjrnskov2023}. Schema-based standards like \gls{fhir}~\cite{Tabari2024} and FIWARE’s NGSI-LD~\cite{Bauer2022} prevail in healthcare and cross-domain platforms where formal validation and broad adoption are critical. In particular, NGSI-LD is adopted as a \gls{mim} by the \gls{oasc} network and \gls{fhir} being recognized as a highly promising healthcare interoperability standard, though both NGSI-LD and \gls{fhir} face ongoing challenges in data integration, performance, and scalability. Industrial automation employs specialized standards including \gls{opcua} and Asset Administration Shell~\cite{Schlemitz2024}, where no single standard covers all use cases~\cite{Miny2023}, necessitating integration strategies that combine multiple standards.

The effectiveness of each approach depends fundamentally on domain requirements rather than inherent technical superiority. Federated and modular architectures achieve scalability through loose coupling and reusability~\cite{Ahle2022}, while standardized APIs and semantic alignment enable interoperability improvements, yet universal agreement on standards remains challenging and interoperability gaps persist at domain integration points~\cite{Bauer2022,Huaranga-Junco2024}. Healthcare applications face critical needs for \gls{dm} convergence across diverse data modalities~\cite{Cremonesi2023}, smart cities struggle with proprietary technology integration~\cite{Bauer2022}, and construction faces challenges from the proliferation of different approaches~\cite{Nuyts2024}, with \gls{shacl} emerging as the most standardized Linked Data validation method.
Currently, many initiatives to \gls{dm} standardization are in going and among them the most significant for this study is \Glspl{sdm}.

The \Glspl{sdm} initiative is a collaborative program that provides harmonised representation formats and semantics for applications to consume and publish data across multiple industrial domains. The initiative is jointly led by FIWARE Foundation, IUDX (India Urban Data Exchange), TM Forum, and \gls{oasc}, with the goal of creating interoperable and replicable smart solutions.

Datasets are hosted on GitHub\footnote{\scriptsize{\url{https://github.com/smart-data-models}}} as an organization containing 101 repositories organized hierarchically. The structure comprises an umbrella repository that contains all \Glspl{dm} across domain collections for each industry sector with submodules linking to subjects, and subject-specific vertical sub-repositories that contain the corresponding \Glspl{dm}.

The structure includes an umbrella repository containing all \Glspl{dm} from different verticals, domain repositories for each industrial sector containing submodules linking to subjects, and vertical repositories for each subject containing the specific \Glspl{dm}.

The \Glspl{sdm} are structured as JSON-LD (JSON for Linking Data) documents following JSON Schema specifications with accompanying documentation and context specification. Each model in our dataset includes: (a) A JSON-LD example demonstrating the complete structure and proper usage; (b) Semantic annotations using standard vocabularies (schema.org, FIWARE, etc.); (c) Property definitions with data types, constraints, and relationships; (d) Context information linking to external vocabularies.

The models follow a driven-by-implementation approach where specifications are considered stable once enough end-user organizations have validated them in practice. Each model is versioned annually with the \textit{schemaVersion} parameter denoting the version.

NGSI-LD has been standardized by the ETSI Industry Specification Group on Context Information Management. Furthermore, the \Glspl{sdm} initiative provides compatible, domain-specific \glspl{dm} to facilitate data sharing and understanding across different applications \cite{bauer2022fiware}. FIWARE models are designed to be generic and reusable across different domains, while ontologies are often tailored to specific applications or industries. This means that FIWARE models may not capture all the nuances and complexities of a particular domain, but they provide a common foundation for data integration and exchange. These models, alongside NGSI-LD, have been adopted by the \gls{oasc} network as \gls{mim}.

Several other initiatives aim to address interoperability challenges using ontologies and semantic web technologies. Among the domain-specific ontologies, it is worth mentioning the proposal of a \gls{diim} that combines semantic web technologies and \gls{mda} to facilitate syntactic and semantic interoperability in \gls{iot}-enabled \gls{swn}~\cite{Singh2022}. In smart buildings domain, \gls{bimiotdi}~\cite{Eneyew2022} enables semantic interoperability between \gls{bim} and \gls{iot} data sources.

Other relevant initiatives include the following: IDSA Information Model\footnote{\scriptsize{\url{https://github.com/International-Data-SpacesAssociation/InformationModel}}}, \gls{saref} ontology\footnote{\scriptsize{\url{https://saref.etsi.org/}}}, Blockchain in Transport Alliance (BiTAS)\footnote{\scriptsize{\url{https://www.bita.studio/}}}, DCSA Interface for Track \& Trace\footnote{\scriptsize{\url{https://dcsa.org/standards/track-trace/}}}, United Nations Centre for Trade Facilitation and Electronic Business (UN/CEFACT) model, IPSO Smart Objects (OMA SpecWorks)\footnote{\scriptsize{\url{https://omaspecworks.org/develop-with-oma-specworks/ipso-smart-objects/}}}.

Recent studies focus on the integration of \Glspl{llm} with ontologies, showcasing new opportunities for enhancing ontology learning and knowledge extraction \cite{Peng2024,Bendiken2024}. \glspl{llm} can be used to automate and improve the ontology and information model learning process, offering insights into effective methodologies for future developments in this field. Systematic reviews of \gls{llm} applications in \gls{iot} contexts confirm that lightweight model deployment for data interoperability at the edge remains an open challenge, with high computational demands identified as the primary barrier to adoption~\cite{LLMs4IoT2025}.

\subsection{FAIR Principles in the Compute Continuum}
\label{ss:fair_compute_continuum}

The \gls{fair} guiding principles~\cite{Wilkinson2016} establish a framework for ensuring that digital resources are Findable, Accessible, Interoperable, and Reusable. In the context of the \gls{cc}~\cite{Montella2026}, where scientific workflows span heterogeneous resources from edge sensors to \gls{hpc} facilities, \gls{fair} compliance becomes both a critical requirement and a significant challenge.

FAIR data interoperability across the \gls{cc} requires automated mechanisms for aligning heterogeneous data representations at each tier of the infrastructure. Recent initiatives have applied \gls{fair} principles to computational workflows~\cite{Goble2020,FAIR4RS,Wilkinson2025,Schintke2024,Pritchard2025}, establishing that not only data but also workflow components and their inputs/outputs should be \gls{fair}-compliant. The \gls{fair} \gls{fair}ifier framework~\cite{Wilkinson2019} and \gls{fair} data point architectures~\cite{Auer2021} demonstrate the feasibility of automated metadata enrichment and semantic alignment, but these approaches typically assume stable, pre-registered schemas rather than dynamic, previously unseen data sources at the network edge.

Entity resolution is a fundamental enabler of \gls{fair} data interoperability: before data can be Findable and Interoperable across the \gls{cc}, its schema must be resolved against a shared, standardized representation. While deterministic schema matching~\cite{Bjrnskov2023,Bauer2022} achieves this with high precision, it requires upfront manual rule authoring. Lightweight \glspl{llm} offer a complementary approach, automating the initial entity-to-schema alignment at edge nodes where manual intervention is costly and the diversity of data sources is high. This study directly addresses this gap by evaluating the feasibility of lightweight \glspl{llm} as \gls{fair}-enabling components for entity resolution at the edge of the \gls{cc}.

\subsection{Entity Resolution}
\label{ss:entity_resolution}
The \gls{er} process is a method in literature that aims to enhance data quality by uniformly representing entities in datasets or streams~\cite{Martella2024,Christophides2020}. It involves a series of steps (primarily blocking, matching and clustering) to identify matching pairs of entity descriptions corresponding to real-world objects, also called \textit{duplicates}. The steps in a typical \gls{er} process are described in the following, along with significant state-of-the-art works.

The \textit{Blocking} and \textit{Block Processing} stage helps handle large volumes of data by separating input into blocks based on similarity criteria. Dynamic indexing techniques like Similarity-aware Index~\cite{Christen2009} and DySimII~\cite{Ramadan2013} update these blocks based on entity descriptions obtained through queries or streams of entities, which can be interpreted as sequences of queries.

\textit{Matching} involves forwarding entity descriptions to a matching function based on binary similarity. Dynamic Matching approaches like QuERy~\cite{Altwaijry2015} and QDA~\cite{Altwaijry2017} are not designed for incremental execution and do not support functions considering more than two values. In other words, such approaches are not designed to deal with data streamed dynamically by diverse data sources, but rather perform best with static datasets. BrewER~\cite{Simonini2022,Zecchini2022} can be employed within each block to reduce similarity comparisons and feed the query tree with resolved entities, dynamically and on demand. This approach is preferred due to its reliability, effectiveness, and efficiency.

In the \textit{Clustering} stage, duplicates are inferred by grouping them within clusters, improving the similarity function used in the Matching stage. This results in a set of entity clusters, each described by features of a real world object. Incremental Correlation Clustering is the leading approach to Dynamic Clustering~\cite{Gruenheid2014}, capable of performing updates on clusters without prior knowledge of the number of clusters involved.

Given its complexity, traditionally \gls{er} is a resource intensive task that requires significant computing power to achieve valid performance~\cite{Christophides2020}. Moreover, parallelization strategies for \gls{er} tasks are adopted to scale to large volumes of data. Yet, such strategies are not feasible to support incremental or streaming \gls{er}~\cite{Gazzarri2021}, i.e. \gls{er} performed on live data streamed by dynamic data sources such as \gls{iot} devices.
Constraints related to computing resources or time have been overlooked by research, but are becoming increasingly influent as edge-cloud continuum paradigm takes the stage. The main goal of such architectures is to shift high-performance computing tasks towards the edge of the Internet, closer to where data is produced or consumed~\cite{Martella2024}. In this way, network traffic and computing load balance are optimized, while offering opportunities in terms of data sovereignty constraints and privacy preservation.
Budget-aware \gls{er} are intended to provide the best possible partial solution in resource constrained environments~\cite{Christophides2020}.

\paragraph{Relationship to Entity Resolution.} Figure~\ref{p3:fig:er_workflow} places the classification task within the ER pipeline. It is important to clarify how the tasks in this study relate to the broader \gls{er} literature. The constrained classification task corresponds to \textit{identity resolution} (also called record linkage or schema matching): a set of known canonical entity types (the \gls{sdm} taxonomy) is provided, and the goal is to map each incoming data entity to its correct identity within that set. The unconstrained task corresponds to \textit{entity type classification} or \textit{named entity recognition}: the model must infer the entity's type label from its structural and semantic content alone, without a predefined candidate list. Neither task performs full \gls{er} (which additionally involves pairwise entity matching across data sources, entity clustering, and record merging), but both are enabling components: the constrained path automates the initial schema-alignment step that makes downstream entity linkage feasible, while the unconstrained path is relevant when no taxonomy exists and candidate types must be proposed. We adopt the term \gls{er} in its broader sense of facilitating entity interoperability, consistent with the \gls{fair} data principles that motivate this work.

\section{Related Work}
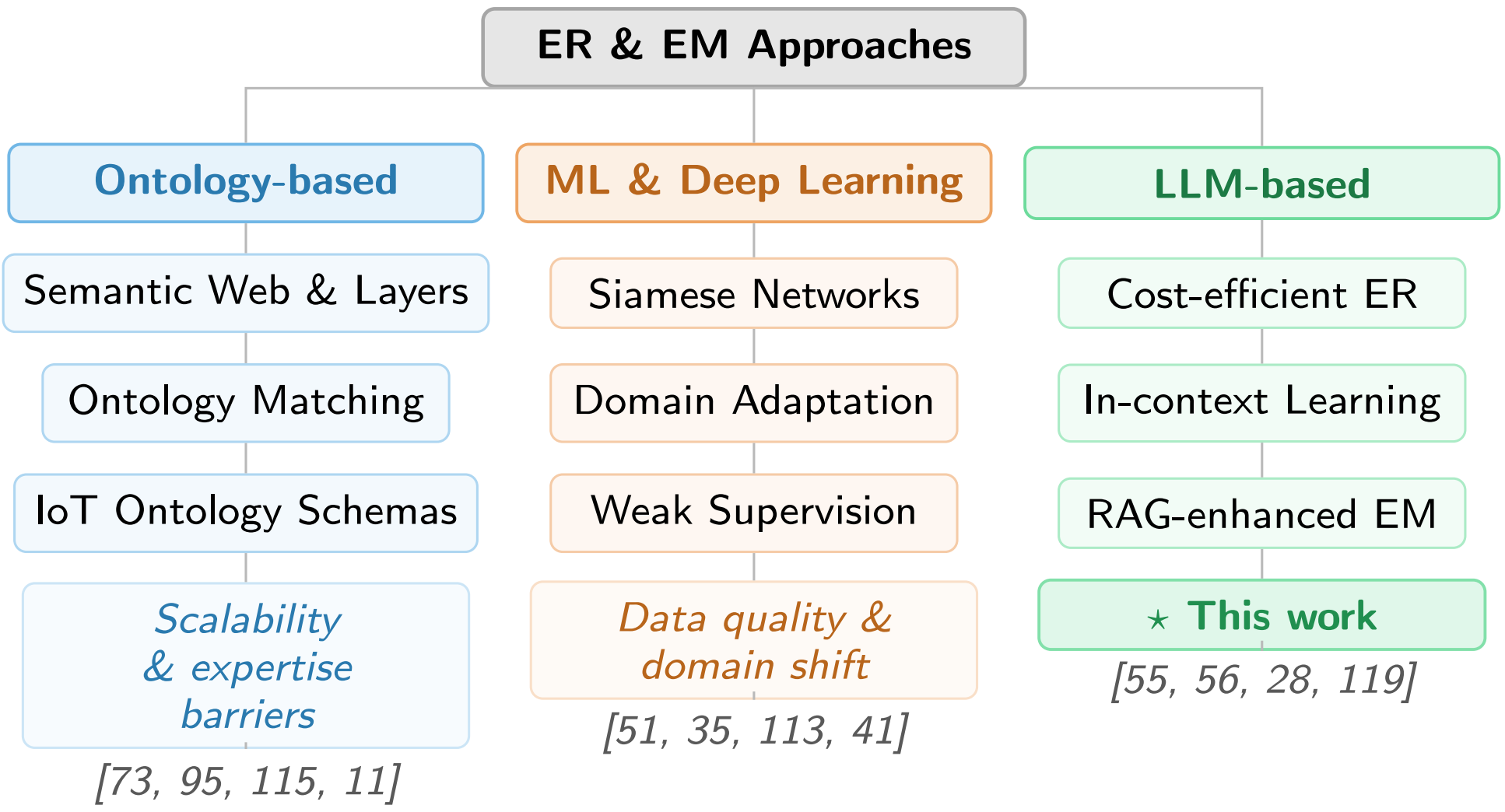
\begin{figure*}[!h]
\centering
\definecolor{iotblue}{RGB}{52, 152, 219}
\definecolor{llmgreen}{RGB}{46, 204, 113}
\definecolor{conflictred}{RGB}{231, 76, 60}
\definecolor{standardorange}{RGB}{230, 126, 34}

\begin{adjustbox}{width=0.8\textwidth,center}
\begin{tikzpicture}[
    font=\scriptsize\sffamily,
    root/.style={
        rectangle, rounded corners=2pt,
        minimum width=3.2cm, minimum height=0.45cm,
        text centered, draw=gray!70, fill=gray!20,
        font=\scriptsize\bfseries\sffamily, line width=0.6pt
    },
    cat/.style={
        rectangle, rounded corners=2pt,
        minimum width=2.8cm, minimum height=0.42cm,
        text centered, font=\scriptsize\bfseries\sffamily,
        line width=0.5pt, align=center
    },
    leaf/.style={
        rectangle, rounded corners=2pt,
        minimum width=2.4cm, minimum height=0.38cm,
        text centered, font=\scriptsize\sffamily,
        line width=0.4pt, align=center
    },
    lim/.style={
        rectangle, rounded corners=2pt,
        text width=2.4cm, align=center,
        font=\scriptsize\itshape\sffamily,
        line width=0.4pt
    },
    edge/.style={gray!55, thin},
]

\node[root] (root) at (0,0) {ER \& EM Approaches};

\node[cat, draw=iotblue!70, fill=iotblue!12, text=iotblue!80!black]
    (onto) at (-3.0, -0.8) {Ontology-based};

\node[leaf, draw=iotblue!40, fill=iotblue!6]
    (o1) at (-3.0, -1.45) {Semantic Web \& Layers};
\node[leaf, draw=iotblue!40, fill=iotblue!6]
    (o2) at (-3.0, -2.1) {Ontology Matching};
\node[leaf, draw=iotblue!40, fill=iotblue!6]
    (o3) at (-3.0, -2.75) {\gls{iot} Ontology Schemas};
\node[lim, draw=iotblue!25, fill=iotblue!4, text=iotblue!80!black]
    (olim) at (-3.0, -3.65) {Scalability \& expertise\\barriers};
\node[font=\scriptsize\itshape\sffamily, text=gray!70!black]
    (ocit) at (-3.0, -4.35)
    {\cite{Pandolfo2021,Swar2022,Xue2024,Bi2025}};

\node[cat, draw=standardorange!70, fill=standardorange!12,
      text=standardorange!80!black]
    (mldl) at (0, -0.8) {ML \& Deep Learning};

\node[leaf, draw=standardorange!40, fill=standardorange!6]
    (m1) at (0, -1.45) {Siamese Networks};
\node[leaf, draw=standardorange!40, fill=standardorange!6]
    (m2) at (0, -2.1) {Domain Adaptation};
\node[leaf, draw=standardorange!40, fill=standardorange!6]
    (m3) at (0, -2.75) {Weak Supervision};
\node[lim, draw=standardorange!25, fill=standardorange!4, text=standardorange!80!black]
    (mlim) at (0, -3.5) {Data quality \&\\domain shift};
\node[font=\scriptsize\itshape\sffamily, text=gray!70!black]
    (mcit) at (0, -4.05)
    {\cite{Krivosheev2021,Gentner2024,Wu2023,He2024}};

\node[cat, draw=llmgreen!70, fill=llmgreen!12, text=llmgreen!60!black]
    (llm) at (3.0, -0.8) {LLM-based};

\node[leaf, draw=llmgreen!40, fill=llmgreen!6]
    (l1) at (3.0, -1.45) {Cost-efficient ER};
\node[leaf, draw=llmgreen!40, fill=llmgreen!6]
    (l2) at (3.0, -2.1) {In-context Learning};
\node[leaf, draw=llmgreen!40, fill=llmgreen!6]
    (l3) at (3.0, -2.75) {RAG-enhanced EM};
\node[
    rectangle, rounded corners=2pt,
    draw=llmgreen!60, fill=llmgreen!15,
    text width=2.4cm, align=center,
    font=\scriptsize\bfseries\sffamily, text=llmgreen!70!black,
    line width=0.5pt
] (lscope) at (3.0, -3.35) {$\star$ This work};
\node[font=\scriptsize\itshape\sffamily, text=gray!70!black]
    (lcit) at (3.0, -3.75)
    {\cite{Huahang2024,Li2024,Fan2024,Zhang2025}};

\draw[edge] (root.south) -| (onto.north);
\draw[edge] (root.south) -- (mldl.north);
\draw[edge] (root.south) -| (llm.north);

\draw[edge] (onto.south) -- (o1.north);
\draw[edge] (o1.south)   -- (o2.north);
\draw[edge] (o2.south)   -- (o3.north);
\draw[edge] (o3.south)   -- (olim.north);
\draw[edge] (olim.south) -- (ocit.north);

\draw[edge] (mldl.south) -- (m1.north);
\draw[edge] (m1.south)   -- (m2.north);
\draw[edge] (m2.south)   -- (m3.north);
\draw[edge] (m3.south)   -- (mlim.north);
\draw[edge] (mlim.south) -- (mcit.north);

\draw[edge] (llm.south)  -- (l1.north);
\draw[edge] (l1.south)   -- (l2.north);
\draw[edge] (l2.south)   -- (l3.north);
\draw[edge] (l3.south)   -- (lscope.north);
\draw[edge] (lscope.south) -- (lcit.north);

\end{tikzpicture}
\end{adjustbox}
\vspace{-0.7cm}
\caption{Taxonomy of \gls{er} and \gls{em} approaches in the literature.
This work contributes to the \gls{llm}-based strand.}
\label{fig:taxonomy_rw}
\vspace{-0.25cm}
\end{figure*}

Figure~\ref{fig:taxonomy_rw} summarises how the ER and EM approaches discussed below are organised.

\label{s:related_work}

The current approaches to \gls{er} can be organized into four main categories, discussed in the following: techniques based on rules, ontologies, \gls{ml} and \gls{dl}, and \Gls{llm} approaches.

\subsection{Rule-based Approaches}
\label{ss:rule_based_approaches}
Beyond schema-based standards, deterministic sensor onboarding pipelines represent the established baseline for \gls{iot} data integration in production deployments. The W3C \gls{wot} architecture defines a Thing Description (TD) format that allows devices to self-describe their capabilities and semantic properties, eliminating runtime schema inference when TDs are available. NGSI-LD context definitions allow platform operators to pre-register entity types and attribute mappings, enabling 100\% precision classification at millisecond latency. Declarative transformation languages such as JSONata provide rule-based field remapping that is both auditable and entirely deterministic. These approaches excel in controlled environments where device schemas are stable and known in advance. Their principal limitation is that they require prior investment in manual rule authoring, which becomes impractical at scale when integrating diverse third-party or legacy devices with heterogeneous and undocumented attribute naming conventions. 

\gls{llm}-based \gls{er} is therefore best understood as complementary to these deterministic pipelines: it targets the cold-start phase of device onboarding where no pre-existing mapping exists, automating initial entity classification to reduce the manual effort required before deterministic rules can be established.

\subsection{Ontology-based Approaches and Semantic Layer Integration}
\label{ss:ontology_based_approaches}
The field of data \Gls{er} has made impressive strides thanks to the use of ontology-based approaches. These methods leverage ontologies to address \Gls{er} to improve accuracy, clarity, and depth of understanding in matching entities. Recent research has shown how ontologies and related semantic frameworks can tackle the challenges that come with \Gls{er} tasks.
Ontology-based approaches to data \Gls{er} in recent years can be clustered into three distinct methodological paradigms, each optimized for different operational contexts.

Embedding-based approaches employ neural networks and statistical learning to automatically align entities across knowledge graphs, with methods like BERT\_INT achieving dominance in datasets with high factual similarity \cite{Fanourakis2023,Sanjak2023}. These approaches offer strong automation benefits through \gls{ml} but face limitations in computational complexity requiring negative sampling for dense datasets, strict assumptions limiting domain transferability, and limited interpretability requiring additional manual effort for translatable results \cite{Fanourakis2023}.

Knowledge-enhanced approaches incorporate external background knowledge via factual queries, structure-based methods, statistical/neural techniques, and logic-based reasoning. They yield higher recall and F-measure when domain-specific resources are available, but scalability is limited by resource size and linking requires manual effort \cite{Portisch2022}.

Domain~-specific semantic integration approaches prioritize interoperability through standardized frameworks like RDF/OWL, enabling SPARQL queries and cross-system integration while facilitating semantic reasoning and structured data interpretation. At the same time, they face challenges in scalability related to developing fully interoperable semantic models, reliance on commercial software, and requirements for specialized expertise across multiple fields \cite{Celeste2022,Belani2025}.

Essentially, ontology-based and semantic-layer approaches provide additional robustness by mapping schema elements to knowledge graphs or controlled vocabularies \cite{molnar2025kgraphrag}.

\subsection{Machine Learning- and Deep Learning-based Approaches}
\label{ss:machine_deep_learning_based_approaches}
\gls{ml} \gls{er} has evolved to address complex data integration challenges, with recent approaches focusing on automation, knowledge integration, and reduced human intervention. 
\gls{ml}-based approaches to \gls{er} typically employ supervised or unsupervised algorithms to identify and match records that refer to the same real-world entity across different datasets. These methods often use feature engineering to extract similarities from entity attributes before applying classification or clustering algorithms to determine matches. 

On the contrary, ontology-based approaches leverage structured knowledge representations and semantic relationships to resolve entities by mapping them to standardized concepts in domain-specific ontologies, using logical reasoning and semantic similarity measures.

Studies in literature span multiple \gls{er} subtasks related to matching \cite{Leone2022}, blocking (which reduces computational complexity by identifying candidate pairs before matching) \cite{Thirumuruganathan2021,Javdani2019,Kasai2019}, and the broader entity alignment problem \cite{DiCicco2019,Dou2024}.

Recent research reveals three primary hybridization strategies for ML and ontologies: learning enhanced ontologies, semantic data mining, and integrated learning reasoning systems \cite{Ghidalia2024,Papadakis2021}.

\gls{dl} consistently outperforms traditional methods on textual and dirty data but shows limited advantages on clean, structured data \cite{Mudgal2018}. Pre-trained language models fine-tuned for pairwise matching, such as Ditto~\cite{Li2020Ditto} and siamese BERT-based matchers~\cite{Li2021}, substantially improved accuracy on relational benchmarks, and pre-trained models fine-tuned on labelled tables also annotate column types~\cite{Suhara2022Doduo}. These methods require labelled examples and are sensitive to domain shift~\cite{Tu2022}, and critical re-evaluations have shown that several popular benchmarks are too easy to discriminate between matchers~\cite{Papadakis2024}.

\subsection{LLM-Based Approaches}
\label{ss:llm_based_approaches}
Approaches to \gls{er} based on \gls{llm} represent a paradigm shift from traditional methods by leveraging the advanced natural language understanding and reasoning capabilities of \glspl{llm} to identify and match entities across datasets. Unlike traditional \gls{ml}-based approaches, LLM-based methods can perform ER through natural language instructions, zero-shot or few-shot prompting, and contextual reasoning without extensive domain-specific training. They also differ from ontology-based approaches by utilizing the implicit world knowledge embedded in pretrained \glspl{lm} to understand semantic relationships and handle ambiguous or incomplete data more flexibly.

Recent LLM-based \gls{er} methodologies demonstrate substantial performance gains with significant accuracy improvements~\cite{Fu2025,Low2024,Ding2024,Hou2024} across diverse tasks including entity matching~\cite{Wang2024,Dou2026}, alignment~\cite{Chen2024}, linking~\cite{Xin2025}, and deduplication~\cite{Li2024,Yan2025}. Key innovations explore varying-size \glspl{llm} for initial filtering and final decision-making of data entities ~\cite{Fu2025}, hybrid methods that integrate knowledge graphs with \glspl{llm}, and uncertainty-reduction frameworks that optimize question selection ~\cite{Li2024,Yan2025}.

Foundation models were shown to perform \gls{em}, error detection and data imputation with few or no examples~\cite{Narayan2022}. Subsequent studies evaluated prompting strategies for \gls{em} with hosted models~\cite{PeetersBizer2023}, compared hosted and open models and in-context learning strategies across benchmarks~\cite{Peeters2023}, studied fine-tuning of \glspl{llm} for \gls{em}~\cite{Steiner2025}, and showed that asking the model to select the matching record among several candidates can outperform independent pairwise decisions~\cite{Wang2025ComEM}; the constrained protocol used in this article follows a similar selection logic at the level of \glspl{dm}. Cost is a recurrent concern: batch prompting and demonstration selection reduce the cost of in-context learning for \gls{er}~\cite{Fan2024}, and \glspl{llm} have been used to reduce the uncertainty of existing matchers at limited cost~\cite{Huahang2024,Li2024BoostER}. \gls{llm}-based matching has also been extended with retrieval-augmented generation (RAG) for geographic entities~\cite{Zhang2025}, fine-tuned with contrastive objectives for product data~\cite{Ruan2025}, and evaluated for blocking~\cite{Wang2024Blocking}. Several studies target small or locally deployable models: Jellyfish instruction-tunes local \glspl{llm} for data preprocessing tasks, including \gls{em} and schema matching~\cite{Zhang2024Jellyfish}, and AnyMatch shows that a small language model can perform zero-shot \gls{em} at a fraction of the cost of large models~\cite{Zhang2024AnyMatch}.

\subsection{Schema Matching and Column Type Annotation}
\label{ss:schema_matching}
\gls{er} over heterogeneous sources also requires alignment at the schema level. Schema matching identifies correspondences between attributes of different schemas~\cite{Koutras2021}, ontology matching aligns concepts of different ontologies~\cite{Portisch2022,Xue2024}, and column type annotation assigns semantic types from a reference vocabulary to table columns. \glspl{llm} have been applied to each of these tasks: an experimental study compared prompting strategies for \gls{llm}-based schema matching~\cite{parciak2024experimental}, Magneto combines small and large language models for scalable schema matching~\cite{Liu2025Magneto}, and column type annotation has been addressed by prompting hosted \glspl{llm}~\cite{Korini2023} and by open-source \glspl{llm} in the ArcheType framework~\cite{Feuer2024ArcheType}, following earlier fine-tuned pre-trained models~\cite{Suhara2022Doduo}. Because automated pipelines must parse model outputs, the reliability of structured (e.g., JSON) generation has also been benchmarked in its own right~\cite{Geng2025JSONSchemaBench}.

\begin{figure*}[t]
\centering
\begin{adjustbox}{max width=\textwidth,center}
\begin{tikzpicture}[
    node distance=0.45cm and 0.55cm,
    box/.style={
        rectangle, rounded corners=2pt,
        minimum width=2.3cm, minimum height=0.9cm,
        text centered, font=\footnotesize\sffamily,
        draw=gray!60, fill=lightgray, text=black,
        align=center
    },
    scopebox/.style={
        rectangle, rounded corners=2pt,
        minimum width=2.6cm, minimum height=0.9cm,
        text centered, font=\footnotesize\bfseries\sffamily,
        draw=iotblue!80, fill=iotblue!25, text=iotblue!80!black,
        line width=0.9pt,
        align=center
    },
    arr/.style={-Stealth, thin, gray!70},
    scopearr/.style={-Stealth, thick, iotblue!80}
]
\node[box] (ec)  {Entity\\collection\\{\scriptsize(multi-vendor JSON)}};
\node[scopebox, right=of ec] (dmi) {\gls{dm}\\identification};
\node[box, right=of dmi] (bl)  {Blocking};
\node[box, right=of bl] (em)  {Entity\\matching};
\node[box, right=of em] (ecl) {Entity\\clustering};
\node[box, right=of ecl] (re)  {Resolved\\entities};
\node[box, below=0.55cm of dmi, minimum width=2.6cm, fill=white, font=\scriptsize\sffamily] (cat) {\gls{sdm} catalogue\\(subject, \gls{dm})};
\draw[arr] (ec)  -- (dmi);
\draw[scopearr] (dmi) -- (bl);
\draw[arr] (bl)  -- (em);
\draw[arr] (em)  -- (ecl);
\draw[arr] (ecl) -- (re);
\draw[arr, dashed] (cat) -- (dmi);
\node[below=0.12cm of bl, font=\scriptsize\itshape\sffamily, text=iotblue!80!black, align=center] {type-based\\blocking key};
\node[below=0.12cm of em, font=\scriptsize\itshape\sffamily, text=iotblue!80!black, align=center] {schema-aligned\\attribute comparison};
\draw[decorate, decoration={brace, amplitude=4pt},
      iotblue!70, line width=0.6pt]
    ([yshift=3pt]dmi.north west) -- ([yshift=3pt]dmi.north east)
    node[midway, above=6pt, font=\scriptsize\sffamily\bfseries, text=iotblue!80!black]
    {Scope of this work};
\draw[decorate, decoration={brace, amplitude=4pt},
      gray!60, line width=0.6pt]
    ([yshift=3pt]bl.north west) -- ([yshift=3pt]ecl.north east)
    node[midway, above=6pt, font=\scriptsize\sffamily, text=black!65]
    {Entity resolution pipeline};
\end{tikzpicture}
\end{adjustbox}
\vspace{-.25cm}
\caption{Position of \gls{dmi} in an \gls{er} pipeline for heterogeneous \gls{iot} data. Each incoming JSON entity is assigned to a reference \gls{sdm}; the identified model provides the blocking key and the target schema used by the subsequent \gls{em} stage. This study evaluates the \gls{dmi} step only.}
\label{p3:fig:er_workflow}
\vspace{-.25cm}
\end{figure*}
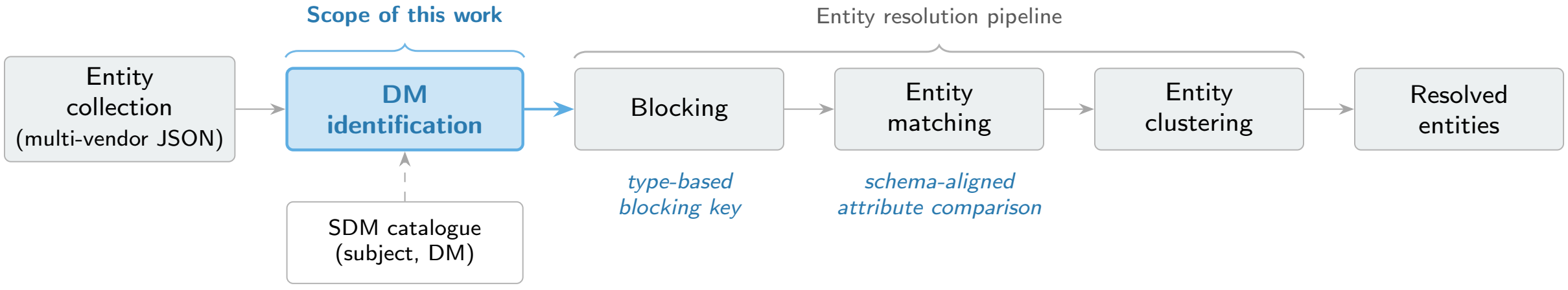

The task studied in this article, \gls{dm} identification, is closest to these schema-level tasks: it assigns a single semi-structured instance, rather than a column or a schema, to one class of a catalogue of standardized models. Its output then serves the record-level stages of \gls{er} as a blocking key and as the target schema for attribute alignment (Figure~\ref{p3:fig:er_workflow}). Unlike most of the work above, which addresses relational record pairs, tables or schemas, it operates on nested JSON entities and is evaluated with models executed locally.

\subsection{Research Gaps and Contributions}
\label{ss:research_gaps}

While recent LLM-based \gls{er} approaches report substantial improvements across matching, alignment, and linking tasks~\cite{Fu2025,Wang2024,Chen2024,Xin2025}, most of the studies we reviewed rely on large models deployed via cloud APIs, with emphasis on accuracy gains and API cost optimization through selective deployment strategies~\cite{Fan2024,Li2024}; notable exceptions instruction-tune or combine small, locally deployable models for matching and preprocessing~\cite{Zhang2024Jellyfish,Zhang2024AnyMatch,Liu2025Magneto}. Within the literature we reviewed, we identify four gaps for \gls{er} in the \gls{cc}. First, \textit{resource constraints}: few studies assess deployment feasibility on edge nodes of the \gls{cc}, where computational resources are limited, cloud connectivity is unreliable, and energy efficiency is critical~\cite{Martella2024,Qi2025}. Second, \textit{domain specificity}: evaluations mostly address relational record pairs, tables or schemas rather than the assignment of semi-structured JSON entities to hierarchical, domain-specific taxonomies such as \Glspl{sdm} that serve as \gls{fair} interoperability standards. Third, \textit{\gls{fair} enablement}: we found little work that examines lightweight \glspl{llm} as \gls{fair}-enabling preprocessing components for scientific workflows in the \gls{cc}. Fourth, \textit{model specialization}: we are not aware of a systematic comparison of \Gls{gp}, \Gls{rs}, and \Gls{cs} models within the lightweight regime ($\leq$4B parameters) for structured classification at the edge. Furthermore, to our knowledge, the assumption that providing a taxonomy uniformly improves classification has not been tested in the context of \gls{er}, despite the potential overhead of large option sets. The two benchmarks in this article address these questions for \gls{sdm} identification; they do not establish that no related evaluation exists.

\section{Materials and Methods}
\label{s:methods}
This section describes both benchmarks in a common frame. Section~\ref{ss:task} defines the task and the two protocols, Section~\ref{ss:snapshots} the \gls{sdm} snapshots and the benchmark datasets, Section~\ref{ss:models} the evaluated models, Section~\ref{ss:prompt-design} the prompts, Section~\ref{ss:metrics} output parsing and the evaluation metrics, Section~\ref{ss:similarity-baselines} the similarity baselines, and Section~\ref{ss:experimental-setup} the hardware and software of each experiment. Table~\ref{tab:benchmarks} summarizes the two benchmarks.

\begin{table*}[!htbp]
\centering
\caption{Overview of the two benchmarks. Both use the constrained prompt of Listing~\ref{box:constrainedP} and exact, case-sensitive matching against labels derived from the repository structure.}
\label{tab:benchmarks}
\footnotesize
\begin{adjustbox}{max width=\textwidth,center}\begin{tabular}{@{}>{\raggedright\arraybackslash}p{0.17\textwidth}>{\raggedright\arraybackslash}p{0.38\textwidth}>{\raggedright\arraybackslash}p{0.38\textwidth}@{}}
\toprule
 & \textbf{Benchmark A} & \textbf{Benchmark B} \\
\midrule
\gls{sdm} source & \gls{sdm} GitHub organization~\cite{sdm2026}; snapshot & \gls{sdm} GitHub organization~\cite{sdm2026}; snapshot accessed in February 2026 \\
Domains / subjects & 7 domains, 38 subjects & 3 domains, 22 distinct subjects (25 domain--subject combinations) \\
Entities & 263, one example payload per \gls{dm}; Smart Cities subsampled from 175 to 109 & 228, one example payload per \gls{dm}; all \glspl{dm} of the selected subjects \\
Candidate catalogue & taxonomy of the 263 \glspl{dm} grouped by subject & 216 distinct subject/\gls{dm} pairs \\
Models & 21 models, 0.5--4B (effective) parameters & 25 models, 0.27--120B total parameters \\
Unconstrained output & one \gls{dm} name & one \gls{dm} name and three alternative names \\
Metrics & \gls{sem}, \gls{dmem}, \gls{aid}, memory footprint, outcome categories T1--T6 & subject and \gls{dm} accuracy with Wilson intervals, coverage, $P@1$, $R@1$, $F1@1$, \gls{aid} \\
Baselines & \gls{tfidf} and dense-embedding retrieval & none \\
Hardware & workstation; Raspberry Pi~4, BeagleBone AI-64, Jetson AGX Orin & workstation \\
\bottomrule
\end{tabular}\end{adjustbox}
\end{table*}

\subsection{Task definition and protocols}
\label{ss:task}

\label{p3:ss:task_definition}
Let $\mathcal{C}=\{(s_j,d_j)\}_{j=1}^{M}$ be a catalogue of subject/\gls{dm} pairs, and let $E=\{e_i\}_{i=1}^{N}$ be a set of JSON entities, each labelled with the pair $y_i=(s_i,d_i)\in\mathcal{C}$ of the \gls{sdm} it instantiates. Given an entity $e_i$, a model must identify its \gls{dm} under one of two protocols:
\begin{itemize}
    \item \textbf{Constrained selection.} The model receives $e_i$ and the full catalogue $\mathcal{C}$ and returns a pair $\hat{y}_i\in\mathcal{C}$ or the abstention label \texttt{NA}. The subject and the \gls{dm} name are evaluated separately against $s_i$ and $d_i$.
    \item \textbf{Unconstrained generation.} The model receives only $e_i$ and returns a \gls{dm} name $\hat{d}_i$ (or \texttt{NA}), together with three alternative names in Benchmark~B. The prediction is correct if $\hat{d}_i$ matches $d_i$.
\end{itemize}

In Benchmark~B, $N=228$ and $M=216$; in Benchmark~A, $N=263$ and the catalogue is the taxonomy of Section~\ref{ss:target-smart-data-models}. In Benchmark~B, the unconstrained protocol additionally requests three alternative names (Section~\ref{p3:ss:prompt-design}). The setting of Benchmark~B is \emph{closed-set}: every entity has its correct pair in the catalogue, and every pair in the catalogue corresponds to at least one entity. Consequently, an \texttt{NA} answer is always an error, and the benchmark does not measure the ability to reject entities whose model is not in the catalogue (see Section~\ref{p3:ss:threats}). Correctness is assessed by exact, case-sensitive string matching: the subject and data model name reported by the model in its structured JSON output are compared for exact equality against the ground-truth pair derived from the entity's source file name, with no lowercasing, trimming, or fuzzy/semantic tolerance applied.

\paragraph{Constrained and unconstrained protocols}
\label{ss:classification-framework}

\begin{figure}[!htb]
\centering
\resizebox{\linewidth}{!}{
\begin{tikzpicture}[
    io/.style={rectangle, rounded corners=5pt, draw=iotblue!80, fill=iotblue!15,
               text width=4cm, align=center, minimum height=1cm, font=\small\bfseries},
    prompt/.style={rectangle, rounded corners=4pt, draw=ragpurple!80, fill=ragpurple!15,
                   text width=4cm, align=center, minimum height=1cm, font=\small},
    proc/.style={rectangle, rounded corners=4pt, draw=llmgreen!80, fill=llmgreen!15,
                 text width=4cm, align=center, minimum height=1cm, font=\small},
    outbox/.style={rectangle, rounded corners=4pt, draw=standardorange!80, fill=standardorange!15,
                text width=4cm, align=center, minimum height=1cm, font=\small},
    arr/.style={->, >=Stealth, thick, draw=gray!60},
    lbl/.style={font=\small\bfseries}
]

\node[io] (input) at (0,0) {IoT Data Entity\\(JSON)};

\node[lbl] at (-3.5,-1.1) {Constrained Path};
\node[lbl] at ( 3.5,-1.1) {Unconstrained Path};

\node[prompt] (cprompt) at (-3.5,-2.4) {Prompt Construction\\{\footnotesize entity + SDM taxonomy\\(7 domains, 38 subjects)}};
\node[proc]   (cllm)    at (-3.5,-4.2) {LLM Inference\\{\footnotesize via Ollama (temp=0.4)}};
\node[proc]   (cparse)  at (-3.5,-5.8) {Output Parsing\\{\footnotesize JSON extraction}};
\node[outbox] (cout)    at (-3.5,-7.4) {Classified SDM\\{\footnotesize \texttt{\{subject, datamodelname\}}}};

\node[prompt] (uprompt) at (3.5,-2.4) {Prompt Construction\\{\footnotesize entity only}};
\node[proc]   (ullm)    at (3.5,-4.2) {LLM Inference\\{\footnotesize via Ollama (temp=0.4)}};
\node[proc]   (uparse)  at (3.5,-5.8) {Output Parsing\\{\footnotesize JSON extraction}};
\node[outbox] (uout)    at (3.5,-7.4) {Classified SDM\\{\footnotesize \texttt{\{datamodelname\}}}};

\draw[thick, gray!60] (input.south) -- ++(0,-0.5) coordinate (fork);
\draw[arr] (fork) -| (cprompt.north);
\draw[arr] (fork) -| (uprompt.north);

\draw[arr] (cprompt) -- (cllm);
\draw[arr] (cllm)    -- (cparse);
\draw[arr] (cparse)  -- (cout);

\draw[arr] (uprompt) -- (ullm);
\draw[arr] (ullm)    -- (uparse);
\draw[arr] (uparse)  -- (uout);

\end{tikzpicture}
}
\caption{Overview of the LLM-based \gls{sdm} classification pipeline with constrained and unconstrained paths.}
\label{fig:pipeline}
\end{figure}
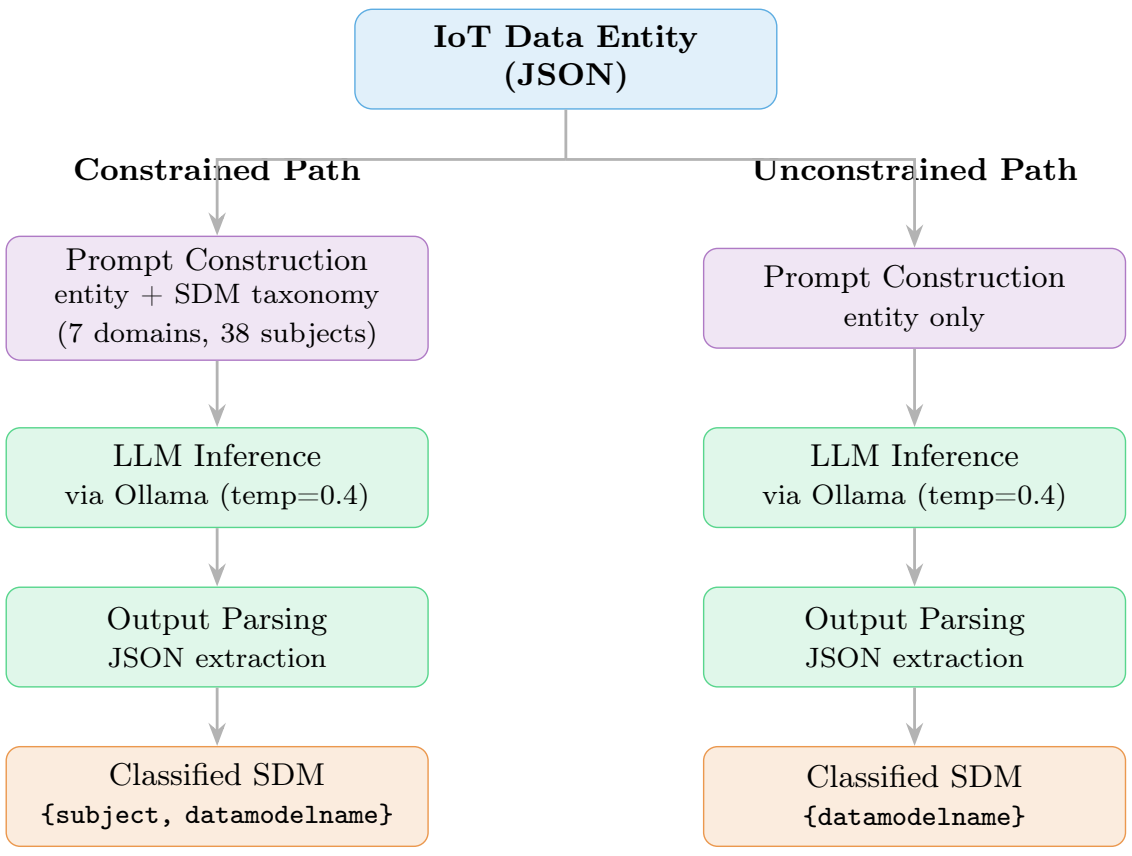

To comprehensively evaluate the capability of lightweight \glspl{llm} for \gls{sdm} classification, two complementary classification strategies are employed: \textit{constrained} and \textit{unconstrained} classification (see Figure \ref{fig:pipeline}).

In the \textbf{constrained} approach, the model is provided with a predefined list of valid \gls{sdm} subjects and \gls{dm} names and is required to select the single best-matching pair from this taxonomy. This strategy enforces strict adherence to the established \gls{sdm} ontology, enabling deterministic evaluation through exact match metrics. It reflects the realistic deployment scenario in which an \gls{iot} platform operator maintains a fixed, well-defined taxonomy and must classify incoming heterogeneous data entities against it during device onboarding. We deliberately adopt this closed-set formulation because it mirrors the practical cold-start condition: a platform with a known \gls{sdm} repository receives data from previously unseen devices and must determine the correct schema alignment before downstream integration. The unconstrained path (described below) complements this by probing open-world generalization.

 In the \textbf{unconstrained} approach, the model receives only the input data entity and is free to generate any \gls{dm} name it deems appropriate. This strategy assesses the model's intrinsic semantic understanding and domain knowledge, independent of any taxonomy guidance. It is relevant to scenarios where the target ontology may be partially unknown or where models are expected to propose candidate classifications for human review.

We emphasise that the constrained task is a taxonomy-guided classification problem, not an open-world entity matching task. It operationalises the schema-alignment phase of ER — mapping an incoming entity to a known canonical representation — which is the prerequisite step that enables downstream entity linkage and data integration. The unconstrained path complements this by testing whether the same model can perform this alignment without taxonomy guidance (open-world generalisation), a scenario relevant to cold-start onboarding where a taxonomy has not yet been curated.

Together, these two strategies provide complementary insights into model behavior: the constrained approach measures structured list-matching classification ability, while the unconstrained approach probes depth of semantic understanding and generalization capability.

\paragraph{System architecture and classification pipeline}
\label{ss:system_architecture_methodology}

To clarify how the benchmarked \glspl{llm} function as \gls{fair}-enabling components within the \gls{cc}, this subsection describes the proposed system architecture and the classification pipeline adopted in the experimental study. The system is designed to operate at the edge tier of the \gls{cc}, standardizing heterogeneous sensor data before it flows into upstream scientific workflow management systems in cloud or \gls{hpc} environments. Figure~\ref{fig:architecture} reports the high-level architecture, while Figure~\ref{fig:pipeline} details the per-entity processing pipeline along the two classification paths investigated in this work (\textit{constrained} and \textit{unconstrained}, see Section~\ref{ss:classification-framework}).

\paragraph{System Architecture} Heterogeneous \gls{iot} data sources (e.g., JSON payloads emitted by different vendors) feed the LLM-based taxonomy-guided classification pipeline for \gls{er} enablement. Inside the system (see Figure~\ref{fig:architecture}), four logical components cooperate: (i) the \textit{Prompt Engine}, which assembles the input entity into a task-specific prompt and, in the constrained path only, injects the \gls{sdm} taxonomy as auxiliary context; (ii) the \textit{LLM Engine}, which executes inference through the Ollama runtime using lightweight open-source models with at most $4$B parameters; (iii) the \textit{Output Parser}, which extracts structured fields from the raw model response; and (iv) the resulting \textit{Classified \gls{sdm}}, encoded as a $\langle$\textit{subject}, \textit{datamodelname}$\rangle$ pair. The dashed arrow from the \gls{sdm} taxonomy to the Prompt Engine highlights that the taxonomy is consumed exclusively in the constrained classification path.

\paragraph{Classification Pipeline} For each input \gls{iot} data entity, the pipeline (see Figure~\ref{fig:pipeline}) branches into two parallel paths to enable a fair comparison of taxonomy-aware and taxonomy-free classification. Both paths share the same four stages: \textit{Prompt Construction}, \textit{LLM Inference}, \textit{Output Parsing}, and \textit{Classified \gls{sdm}}. In the \textbf{constrained path}, prompt construction concatenates the input entity with the full \gls{sdm} taxonomy, asking the model to select the best matching $\langle$\textit{subject}, \textit{datamodelname}$\rangle$ pair from the provided options. In the \textbf{unconstrained path}, prompt construction includes only the input entity, asking the model to produce a \textit{datamodelname} with no taxonomy reference. LLM inference is executed in both cases through the Ollama API with temperature set to $0.4$. Output parsing applies JSON-mode decoding followed by Python-level key extraction, as detailed in Section~\ref{ss:evaluation-metrics}. The two paths terminate in structurally different outputs: the constrained path returns a taxonomy-validated $\langle$\textit{subject}, \textit{datamodelname}$\rangle$ pair, whereas the unconstrained path returns a free-form \textit{datamodelname}.

\begin{figure*}[!htbp]
\centering
\resizebox{\linewidth}{!}{
\begin{tikzpicture}[
    source/.style={rectangle, rounded corners=3pt, draw=iotblue!80, fill=iotblue!15,
                   text width=2cm, align=center, minimum height=0.7cm, font=\footnotesize},
    comp/.style={rectangle, rounded corners=4pt, draw=llmgreen!80, fill=llmgreen!15,
                 text width=2.8cm, align=center, minimum height=0.9cm, font=\footnotesize},
    tax/.style={rectangle, rounded corners=4pt, draw=ragpurple!80, fill=ragpurple!15,
                text width=2.8cm, align=center, minimum height=0.9cm, font=\footnotesize},
    outbox/.style={rectangle, rounded corners=5pt, draw=standardorange!80, fill=standardorange!15,
                text width=2.5cm, align=center, minimum height=1cm, font=\footnotesize},
    sysbox/.style={rectangle, rounded corners=8pt, draw=gray!50, 
    dashed, thick},
    arr/.style={->, >=Stealth, thick, draw=gray!60},
    darr/.style={->, >=Stealth, thick, draw=ragpurple!70, dashed},
    lbl/.style={font=\small\bfseries, align=center}
]

\node[source] (va) at (0,  1.35) {Vendor A\\{\tiny JSON}};
\node[source] (vb) at (0,  0.45) {Vendor B\\{\tiny JSON}};
\node[source] (vc) at (0, -0.45) {Vendor C\\{\tiny JSON}};
\node[source] (vd) at (0, -1.35) {Vendor D\\{\tiny JSON}};
\node[lbl] at (0, 2.1) {IoT Data Sources};

\node[comp] (prompt) at (4.5,  0.0) {Prompt Engine};
\node[tax]  (tax)    at (4.5, -2.0) {SDM Taxonomy\\{\tiny 263 DMs, 38 subjects}};
\node[comp] (llm)    at (7.8,  0.0) {LLM Engine\\{\tiny Ollama, $\leq$4B params}};
\node[comp] (parser) at (11.1, 0.0) {Output Parser\\{\tiny JSON extraction}};

\node[sysbox, fit=(prompt)(tax)(llm)(parser), inner sep=0.5cm] (sys) {};
\node[lbl] at (sys.north) [above=-0.2cm] {LLM-based ER System};

\node[outbox] (output) at (14.0, 0.0) {Classified SDM\\[2pt]{\tiny subject + datamodelname}};

\node[source] (wf) at (19.2, 0.0) {Scientific Workflow\\[2pt]{\tiny HPC/Cloud Analysis}};

\draw[arr] (output.east) -- (wf.west)
    node[midway, above, font=\tiny] {standardized data};

\coordinate (collect) at (2.4, 0.0);
\draw[thick, gray!60] (va.east) -| (collect);
\draw[thick, gray!60] (vb.east) -| (collect);
\draw[thick, gray!60] (vc.east) -| (collect);
\draw[thick, gray!60] (vd.east) -| (collect);
\draw[arr] (collect) -- (prompt.west);

\draw[darr] (tax.north) -- (prompt.south)
    node[midway, right, font=\tiny, text=ragpurple!80] {constrained};

\draw[arr] (prompt) -- (llm);
\draw[arr] (llm)    -- (parser);

\draw[arr] (parser.east) -- (output.west);

\end{tikzpicture}
}
\caption{System architecture of the \gls{fair}-enabling \gls{er} system for \gls{sdm} classification at the edge tier of the \gls{cc}. The \gls{sdm} taxonomy is used only in the constrained classification path (dashed arrow). Classified \glspl{sdm} feed upstream scientific workflow systems in cloud or \gls{hpc} environments.}
\label{fig:architecture}
\end{figure*}
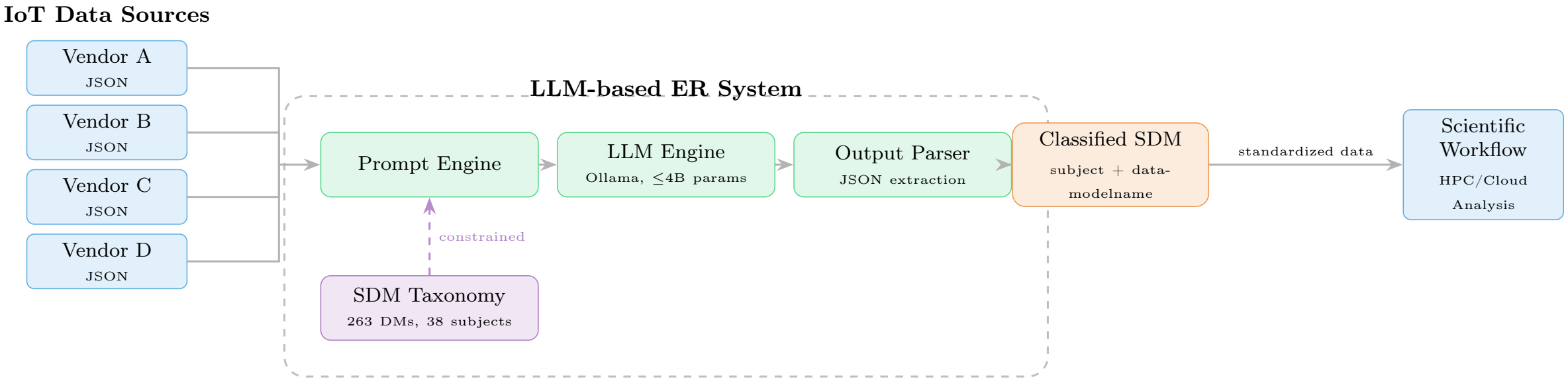

\subsection{Smart Data Model snapshots and benchmark datasets}
\label{ss:snapshots}
Both benchmarks are built from the public \gls{sdm} repository described in Section~\ref{ss:data_model_standardization}. Each entity is the example payload published with a \gls{dm}, and its label is the subject and \gls{dm} of the repository that hosts it, so no manual annotation is needed. Because the repository evolves (models are added, renamed and versioned through \textit{schemaVersion}), each benchmark is tied to the snapshot from which it was built (Table~\ref{tab:benchmarks}). The two benchmarks were built independently, with different domain coverage and selection rules, and they are not subsets of one another.

\subsubsection{Benchmark A: 263 data models from seven domains}
\label{ss:target-smart-data-models}

FIWARE's \Glspl{sdm} aim to establish a common foundation for data integration and exchange. To this end, they are designed to be generic and cross-domain.

For this study, we selected a balanced and representative subset of 263 \Glspl{dm} from seven primary domains within the \Glspl{sdm} repository: Smart Cities, Smart Energy, Smart Environment, Smart Water, Smart Agrifood, Smart Manufacturing, and Smart Health. The selection was guided by multiple criteria to ensure a rigorous evaluation: (i) ground-truth labels are established using the official GitHub repository organization, where the repository name serves as the subject and the domain prefix is derived from the repository's designated category; (ii) models with ambiguous or missing repository assignments were excluded to maintain label integrity; (iii) underrepresented subjects were included to test generalization to rare classes; and (iv) Smart Cities, initially the largest domain with 175 models, was trimmed to 109 through stratified subsampling of its largest subjects (S4BLDG 20, ZEB 15, Transportation 15, UrbanMobility 10, GBFS 10) to mitigate domain imbalance while preserving the diversity of urban infrastructure concepts. The final composition achieves a more balanced distribution: Smart Cities 109 (41\%), Smart Environment 34 (13\%), Smart Water 33 (13\%), Smart Agrifood 29 (11\%), Smart Energy 25 (10\%), Smart Manufacturing 22 (8\%), and Smart Health 11 (4\%). Table~\ref{tab:dataset_composition} presents the detailed distribution of selected models across domains and subjects.

\begin{table}[!htbp]
\centering
\caption{Composition of Selected \Glspl{dm} by Domain and Subject}
\label{tab:dataset_composition}
\begin{adjustbox}{max width=\columnwidth,center}\begin{tabular}{p{1.8cm}|p{3.2cm}|l}
\hline
\textbf{Domain} & \textbf{Subject} & \textbf{Count} \\
\hline
\multirow{15}{2cm}{Smart Cities (109)} & Building & 4 \\
 & GBFS & 10 \\
 & OSLO & 4 \\
 & Parking & 5 \\
 & Parks and Gardens & 3 \\
 & Point of Interest & 4 \\
 & Ports & 4 \\
 & S4BLDG & 20 \\
 & Streetlighting & 5 \\
 & Transportation & 15 \\
 & Urban Mobility & 10 \\
 & Waste Management & 4 \\
 & Weather & 4 \\
 & Wifi Network & 2 \\
 & ZEB (Zero Energy Building) & 15 \\
\hline
\multirow{4}{2cm}{Smart Energy (25)} & Battery & 4 \\
 & Consumption & 2 \\
 & Energy & 5 \\
 & Energy Community & 2 \\
 & Energy Storage & 4 \\
 & Green Energy & 4 \\
 & Weather & 4 \\
\hline
\multirow{5}{2cm}{Smart Environment (34)} & Environment & 19 \\
 & Frictionless Data & 4 \\
 & Waste Management & 4 \\
 & Water Quality & 3 \\
 & Weather & 4 \\
\hline
\multirow{5}{2cm}{Smart Water (33)} & Open Channel Mgmt & 10 \\
 & Waste Water & 7 \\
 & Water Distribution EPANET & 11 \\
 & Water Quality & 3 \\
 & Water Consumption/Distribution & 2 \\
\hline
\multirow{3}{2cm}{Smart Agrifood (29)} & Agrifood & 21 \\
 & Aquaculture & 7 \\
 & Forestry & 1 \\
\hline
\multirow{3}{2cm}{Smart Manufacturing (22)} & AAS (Asset Admin. Shell) & 8 \\
 & Industrial Process & 3 \\
 & Manufacturing Machine & 3 \\
 & Predictive Maintenance & 8 \\
\hline
\multirow{2}{2cm}{Smart Health (11)} & COVID-19 & 2 \\
 & HL7 FHIR & 9 \\
\hline
\textbf{Total} & & \textbf{263} \\
\hline
\end{tabular}\end{adjustbox}
\end{table}

The Smart Cities domain remains the largest at 109 models (41\%), covering urban infrastructure including building systems (S4BLDG with 20 models and ZEB with 15 models), transportation networks (15 models), urban mobility (10 models), and bike-sharing (GBFS with 10 models). Smart Environment contributes 34 models (13\%) covering air quality, water quality, noise pollution, and environmental observations. Smart Water adds 33 models (13\%) from water distribution networks, waste water treatment, open channel management, and water quality monitoring. Smart Agrifood provides 29 models (11\%) spanning agricultural operations, aquaculture, and forestry. Smart Energy contributes 25 models (10\%) covering battery systems, consumption monitoring, renewable energy generation, and energy communities. Smart Manufacturing adds 22 models (8\%) from Industry 4.0 domains including Asset Administration Shell, predictive maintenance, and manufacturing processes. Finally, Smart Health contributes 11 models (4\%) covering HL7 FHIR healthcare data standards and COVID-19 vaccination certificates.

The trimmed Smart Cities representation (from 75\% to 41\%) ensures that the evaluation captures cross-domain generalization capability rather than overfitting to urban infrastructure patterns, while the inclusion of four new domains provides a more comprehensive assessment of model robustness across heterogeneous semantic spaces.

The selected dataset exhibits significant diversity in terms of:

\begin{itemize}
    \item \textbf{Structural complexity}: Models range from simple observational data (e.g., \textit{WeatherObserved}) to complex hierarchical systems (e.g., \textit{Building}, \textit{TransitManagement}).
    \item \textbf{Property count}: Varying from minimal property sets to extensive specifications with dozens of attributes.
    \item \textbf{Domain specificity}: Generic models applicable across contexts (e.g., \textit{PointOfInterest}) versus highly specialized technical specifications (e.g., \textit{ProtectiveDeviceTrippingUnit}).
    \item \textbf{Semantic richness}: Different levels of ontological depth and relationship complexity.
\end{itemize}

This diversity makes the dataset particularly suitable for evaluating the robustness and generalization capabilities of classification models across varying levels of structural and semantic complexity.

\subsubsection{Benchmark B: 228 data models from three domains}
\label{p3:ss:dataset_and_evaluation}

The choice of \glspl{sdm} as a benchmark source is motivated by two properties. First, the entities are semi-structured JSON documents with nested attributes, as commonly exchanged in \gls{iot} platforms, whereas most \gls{er} benchmarks consist of relational tables. Second, the repository structure provides an unambiguous, reproducible label for each entity (its subject and \gls{dm}) without manual annotation.

\paragraph{Benchmark construction}
\label{p3:sss:benchmark_dataset}
We selected the subjects of three domains (Smart Cities, Smart Energy and Smart Environment) and included all \glspl{dm} published under each selected subject in the snapshot, obtaining 228 \glspl{dm} from 22 distinct subjects. Because Weather belongs to all three domains and Waste Management to two, the 22 subjects form 25 domain--subject combinations (Table~\ref{p3:tab:dataset_composition}). Across the three target domains, all available subjects were included in the dataset with the exception of the EnergyCIM subject from the Smart Energy domain. Since this subject comprises more than 400 \glspl{dm}, its inclusion would have compromised both the dataset composition and the validity of the subsequent benchmarking results.
For each \gls{dm}, one entity instance was taken from the example payload published in its repository and labelled with the subject and \gls{dm} of that repository. The sample files utilized for benchmark development were obtained from the official \gls{sdm} GitHub repository and consist exclusively of JSON-formatted files, exemplified by \texttt{example.json}.

\iftypestripped
Before prompting, the attributes that explicitly encode the class label were removed from each entity, namely \texttt{type}, \texttt{id} (whose URN conventionally embeds the type) and \texttt{@context}. Identification must therefore rely on the remaining properties, their values and their structure.
\else
Entities were passed to the models as published, including the NGSI \texttt{id} and \texttt{type} attributes. Since the \texttt{type} attribute of an \gls{sdm} example conventionally carries the \gls{dm} name, the benchmark measures the ability of models to exploit all cues available in a real payload, including explicit type declarations, rather than inference from the other properties alone. The implications of this choice are discussed in Section~\ref{p3:ss:threats}.
\fi

Table~\ref{p3:tab:dataset_composition} reports the composition of the benchmark, and the complete list of subjects and \glspl{dm} is given in Appendix~\ref{p3:app:taxonomy}. The benchmark is dominated by the Smart Cities domain (175 entities, 76.8\%), reflecting the broad coverage of urban infrastructure, including building systems (S4BLDG with 52 models and ZEB with 29), transportation (25), bike-sharing (GBFS, 13) and urban mobility (17, including GTFS specifications). Smart Environment contributes 34 entities (14.9\%) on air and water quality, environmental observations and noise, and Smart Energy 19 entities (8.3\%) on consumption, photovoltaic devices, renewable generation and batteries.

\begin{table}[t]
\footnotesize
\centering
\caption{Composition of the benchmark by domain and subject (one entity per \gls{dm}).}
\label{p3:tab:dataset_composition}
\begin{adjustbox}{max width=\columnwidth,center}\begin{tabular}{p{.25\columnwidth}|p{.4\columnwidth}|c}
\hline
\textbf{Domain} & \textbf{Subject} & \textbf{Data Models} \\
\hline
\multirow{15}{2cm}{Smart Cities (subject: 15; \gls{dm}: 175)} & Building & 4 \\
 & GBFS & 13 \\
 & OSLO & 4 \\
 & Parking & 5 \\
 & Parks and Gardens & 3 \\
 & Point of Interest & 4 \\
 & Ports & 4 \\
 & S4BLDG & 52 \\
 & Streetlighting & 5 \\
 & Transportation & 25 \\
 & Urban Mobility & 17 \\
 & Waste Management & 4 \\
 & Weather & 4 \\
 & Wifi Network & 2 \\
 & ZEB (Zero Energy Building) & 29 \\
\hline
\multirow{5}{2cm}{Smart Energy (subject: 5; \gls{dm}: 19)} & Battery & 4 \\
 & Consumption & 2 \\
 & Energy & 5 \\
 & Green Energy & 4 \\
 & Weather & 4 \\
\hline
\multirow{5}{2cm}{Smart Environment (subject: 5; \gls{dm}: 34)} & Environment & 19 \\
 & Frictionless Data & 4 \\
 & Waste Management & 4 \\
 & Water Quality & 3 \\
 & Weather & 4 \\
\hline
\textbf{Total} & \textbf{25} & \textbf{228} \\
\hline
\end{tabular}\end{adjustbox}
\end{table}

The structure of the repository introduces three sources of ambiguity that are retained in the benchmark. First, the Weather subject, with the same four models, belongs to all three domains, and Waste Management to two; the corresponding 12 entities duplicate subject/\gls{dm} pairs, so that the 228 entities map to $M=216$ distinct pairs. Second, two \gls{dm} names are shared by different subjects (\textit{Building} in Building and S4BLDG, \textit{Fan} in S4BLDG and ZEB), so that the name alone does not always identify the pair. Third, some subjects overlap semantically (e.g., Building, S4BLDG and ZEB all describe building elements). Beyond these ambiguities, the benchmark is diverse in terms of:
\begin{itemize}
    \item semantic richness, from shallow to deep ontological grounding;
    \item structural complexity, from simple observations (e.g., \textit{WeatherObserved}) to hierarchical systems (e.g., \textit{Building}, \textit{TransitManagement});
    \item domain specificity, from generic models (e.g., \textit{PointOfInterest}) to specialized technical specifications (e.g., \textit{ProtectiveDeviceTrippingUnit});
    \item property count, from a few attributes to dozens.
\end{itemize}

\subsection{Models}
\label{ss:models}

\subsubsection{Benchmark A: 21 lightweight models}
\label{sss:target-LLM-models}

We evaluate 21 lightweight open-source \glspl{lm} spanning three distinct specializations: \Gls{gp} (14 models), \Gls{rs} (2 models), and \Gls{cs} (5 models). The full list of evaluated \glspl{lm} is shown in Table~\ref{tab:model-overview}. All models are constrained to a maximum of 4 billion parameters (effective parameters for \texttt{gemma4:e2b}, see below) to ensure deployment feasibility on resource-limited hardware while investigating the relationship between model specialization and classification performance.

The selected 21 lightweight open-source \glspl{lm} are from diverse providers and architectural lineages. The \Gls{gp} category includes models from Alibaba's Qwen family (qwen 2.5 \cite{qwen2.5}, qwen3 \cite{qwen3technicalreport}, and qwen3.5 series), Meta's Llama series (llama3.2 models \cite{llama3herdmodels}), Google's Gemma architecture (gemma3 \cite{gemma3technicalreport} and gemma4 \cite{gemma4technicalreport} models), Mistral's ministral-3, Microsoft's phi4-mini \cite{phi4minitechnicalreportcompact}, and NVIDIA's nemotron-3-nano. For \Gls{rs} models, we evaluate Alibaba's Qwen3 reasoning series (qwen3:0.6b and qwen3:1.7b \cite{qwen3technicalreport}). The \Gls{cs} category comprises Alibaba's Qwen 2.5-Coder family \cite{qwen2.5} and community-developed models including opencoder \cite{OpenCoder} and cogito \cite{deepcogito_cogito_v1_2025}.

\paragraph{Inference Configuration}
All models are deployed using Ollama with consistent generation parameters to ensure fair comparison and reproducibility:

\begin{itemize}
    \item \textbf{Temperature}: 0.4 - Low temperature setting promotes deterministic output generation while maintaining minimal creativity.
    \item \textbf{Seed}: 42 - Fixed random seed ensures reproducibility of sampling decisions across runs.
    \item \textbf{Context Window}: 2048 tokens - Sufficient for processing complete \gls{dm} examples with taxonomy context while maintaining efficient memory utilization; matches the smallest context window across evaluated models (opencoder:1.5b at 4K).
    \item \textbf{Max Output Tokens}: 256 - Limits generation to the expected output length (JSON with subject and data model name, $\sim$20 tokens) while providing headroom for reasoning model thinking traces and preventing truncation of valid completions.
    \item \textbf{Batch Size}: 1024 tokens - Optimized for processing throughput.
\end{itemize}

These parameters balance output consistency (required for structured JSON generation) with computational efficiency across the diverse model architectures in our evaluation.

\begin{table*}[!ht]
\centering
\caption{Overview of evaluated \glspl{lm} organized by specialization, parameter size, and context window capacity. Params are expressed in billions (B) and context window in thousands (K)
}
\label{tab:model-overview}
\small
\begin{adjustbox}{max width=\textwidth,center}\begin{tabular}{@{}lllrr@{}}
\toprule
\textbf{Category} & \textbf{Provider} & \textbf{Model Code Name} & \textbf{Params (B)} & \textbf{Context (K)} \\
\midrule
\multicolumn{5}{l}{\textit{General Purpose (\Gls{gp}) (Sub-3B)}} \\
& Alibaba & \texttt{qwen2.5:0.5b} & 0.5 & 32 \\
& Meta & \texttt{llama3.2:1b} & 1.0 & 128 \\
& Google & \texttt{gemma3:1b} & 1.0 & 32 \\
& Alibaba & \texttt{qwen2.5:1.5b} & 1.5 & 32 \\
& Alibaba & \texttt{qwen3.5:2b} & 2.0 & 128 \\
& Google & \texttt{gemma4:e2b}$^\dagger$ & 2.3 & 256 \\
\midrule
\multicolumn{5}{l}{\textit{General Purpose (\Gls{gp}) (3B+)}} \\
& Mistral & \texttt{ministral-3:3b} & 3.9 & 256 \\
& Alibaba & \texttt{qwen2.5:3b} & 3.0 & 32 \\
& Meta & \texttt{llama3.2:3b} & 3.0 & 128 \\
& Microsoft & \texttt{phi4-mini:3.8b} & 3.8 & 128 \\
& Alibaba & \texttt{qwen3:4b-instruct} & 4.0 & 256 \\
& Alibaba & \texttt{qwen3.5:4b} & 4.0 & 128 \\
& NVIDIA & \texttt{nemotron-3-nano:4b} & 4.0 & 128 \\
& Google & \texttt{gemma3:4b} & 4.0 & 128 \\
\midrule
\multicolumn{5}{l}{\textit{Reasoning-specialized (\Gls{rs})}} \\
& Alibaba & \texttt{qwen3:0.6b} & 0.6 & 40 \\
& Alibaba & \texttt{qwen3:1.7b} & 1.7 & 40 \\
\midrule
\multicolumn{5}{l}{\textit{Code-specialized (\Gls{cs})}} \\
& Alibaba & \texttt{qwen2.5-coder:0.5b} & 0.5 & 32 \\
& Alibaba & \texttt{qwen2.5-coder:1.5b} & 1.5 & 32 \\
& Alibaba & \texttt{qwen2.5-coder:3b} & 3.0 & 32 \\
& Community & \texttt{opencoder:1.5b} & 1.5 & 4 \\
& Community & \texttt{cogito:3b} & 3.0 & 128 \\
\bottomrule
\end{tabular}\end{adjustbox}
\vspace{2mm}
\noindent\rule{\textwidth}{0.4pt}\\
\noindent $^\dagger$\textit{Effective parameter count. In Gemma~4 E-series models (``E2B''), the effective size excludes per-layer embedding parameters that are stored with the model~\cite{gemma4technicalreport}; the model is not a mixture-of-experts model.}
\end{table*}

Table~\ref{tab:model-memory} reports the memory footprint of each evaluated model as measured via \texttt{ollama list}, which reflects the GGUF file size on disk. For Q4\_K\_M-quantized models, this figure serves as a reliable proxy for the VRAM required during inference, as the quantized weights constitute the dominant component of memory consumption. The footprint ranges from 0.40~GB (\texttt{qwen2.5:0.5b}) to 7.20~GB (\texttt{gemma4:e2b}). The majority of models require less than 3.5~GB of VRAM, confirming their deployability on hardware with 4--8~GB of VRAM such as entry-level discrete GPUs or recent integrated graphics units. \texttt{gemma4:e2b} (7.2~GB) represents the upper bound of our selection. Its footprint is large relative to its 2.3B effective parameters because the effective count excludes the per-layer embedding parameters, which are stored with the model~\cite{gemma4technicalreport}. The model is included to test whether this design delivers higher accuracy despite its larger memory footprint.

\begin{table}[!htbp]
\centering
\caption{Memory footprint of evaluated models as reported by \texttt{ollama list}. Disk size serves as a proxy for VRAM requirements during inference.}
\label{tab:model-memory}
\small
\begin{adjustbox}{max width=\columnwidth,center}\begin{tabular}{@{}lcc@{}}
\toprule
\textbf{Model} & \makecell{\textbf{Params}\\\textbf{(B)}} & \makecell{\textbf{Memory}\\\textbf{(GB)}}\\
\midrule
\multicolumn{3}{l}{\textit{General Purpose (\Gls{gp}) (Sub-3B)}} \\
\texttt{qwen2.5:0.5b}        & 0.50 & 0.40 \\
\texttt{llama3.2:1b}         & 1.00 & 1.30 \\
\texttt{gemma3:1b}           & 1.00 & 0.82 \\
\texttt{qwen2.5:1.5b}        & 1.50 & 0.99 \\
\texttt{qwen3.5:2b}           & 2.00 & 2.70 \\
\texttt{gemma4:e2b}$^\dagger$ & 2.30 & 7.20 \\
\midrule
\multicolumn{3}{l}{\textit{General Purpose (\Gls{gp}) (3B+)}} \\
\texttt{ministral-3:3b}       & 3.85 & 3.00 \\
\texttt{qwen2.5:3b}          & 3.00 & 1.90 \\
\texttt{llama3.2:3b}         & 3.00 & 2.00 \\
\texttt{phi4-mini:3.8b}      & 3.80 & 2.50 \\
\texttt{qwen3:4b-instruct}   & 4.00 & 2.50 \\
\texttt{qwen3.5:4b}          & 4.00 & 3.40 \\
\texttt{nemotron-3-nano:4b}  & 4.00 & 2.80 \\
\texttt{gemma3:4b}           & 4.00 & 3.30 \\
\midrule
\multicolumn{3}{l}{\textit{Reasoning-specialized (\Gls{rs})}} \\
\texttt{qwen3:0.6b}          & 0.60 & 0.52 \\
\texttt{qwen3:1.7b}          & 1.70 & 1.40 \\
\midrule
\multicolumn{3}{l}{\textit{Code-specialized (\Gls{cs})}} \\
\texttt{qwen2.5-coder:0.5b}  & 0.50 & 0.40 \\
\texttt{qwen2.5-coder:1.5b}  & 1.50 & 0.99 \\
\texttt{opencoder:1.5b}      & 1.50 & 1.40 \\
\texttt{qwen2.5-coder:3b}    & 3.00 & 1.90 \\
\texttt{cogito:3b}           & 3.00 & 2.20 \\
\bottomrule
\end{tabular}\end{adjustbox}
\end{table}

\paragraph{General Purpose Models}
\label{sss:general-models}

\Gls{gp} models constitute the largest category in our evaluation, representing \glspl{lm} trained on broad corpora without specific optimization for reasoning or code generation tasks. These models are designed to handle diverse natural language understanding and generation tasks across multiple domains.

We partition \Gls{gp} models into two parameter ranges to assess scaling effects within the lightweight regime. The sub-3B category includes 6 models ranging from 0.5B to 2.3B effective parameters, representing ultra-lightweight options particularly relevant for edge deployment scenarios where memory footprints must be minimized. These models come from major providers including Alibaba (Qwen 2.5 and Qwen 3.5 series), Meta (Llama 3.2), Google (Gemma 3 and Gemma 4), each employing distinct architectural innovations and training data curation strategies to maximize performance within strict parameter budgets. Notably, \texttt{gemma4:e2b} is a dense model with 2.3B effective parameters (``E2B''); its total parameter count, which includes per-layer embedding parameters, and its memory footprint are larger than the effective size suggests~\cite{gemma4technicalreport}.

The 3B+ category includes 8 models spanning 3B to 4.0B effective parameters, approaching the upper bound of our lightweight model definition. These models represent a maturity point where architectural sophistication can be more fully expressed while maintaining deployment feasibility on modest hardware. Newer additions to this category include Mistral's \texttt{ministral-3:3b} (3.85B params), Alibaba's \texttt{qwen3.5:4b}, and NVIDIA's \texttt{nemotron-3-nano:4b}. The complete list of evaluated \Gls{gp} models is presented in Table~\ref{tab:model-overview}.

\paragraph{Reasoning-Specialized Models}
\label{sss:reasoning-models}

\Gls{rs} models represent a distinct architectural paradigm optimized for multi-step logical processing, chain-of-thought reasoning, and systematic problem decomposition. These models are trained with techniques that encourage explicit reasoning traces and step-by-step analysis, often incorporating reinforcement learning from reasoning processes or specialized training objectives that reward intermediate analytical steps.

We evaluate two reasoning-focused models spanning 0.6B to 1.7B parameters from Alibaba (Qwen3 series). These models are significantly smaller than their \Gls{gp} counterparts yet are designed to excel at tasks requiring structured reasoning. The inclusion of reasoning models addresses a specific hypothesis: that \Gls{sdm} classification, which requires understanding semantic and hierarchical taxonomy structures, may benefit from models capable of explicit reasoning rather than direct pattern matching. These models typically generate longer intermediate outputs during inference, potentially providing more interpretable classification decisions alongside their predictions. The complete set of \Gls{rs} models is detailed in Table~\ref{tab:model-overview}.

\paragraph{Code-Specialized Models}
\label{sss:code-models}

\Gls{cs} models are trained primarily on programming language corpora, including source code repositories, documentation, and structured data formats. These models develop strong capabilities in understanding formal syntax, data structures, and structured representations such as JSON and XML.

Our evaluation includes five \Gls{cs} models spanning 0.5B to 3B parameters from established model families (Alibaba's Qwen2.5-Coder series) and community-driven initiatives (OpenCoder, Cogito). The rationale for including \Gls{cs} models stems from the structured nature of the classification task: data entities are represented as JSON objects with typed attributes, and the expected output is also JSON-formatted. Models trained extensively on code may possess superior capabilities in parsing structured inputs, understanding key-value relationships, and generating syntactically valid JSON outputs. Furthermore, code models are trained on data schemas, API specifications, and structured documentation that share conceptual similarities with \Gls{sdm} taxonomies.

The diversity within \Gls{cs} models
allows for nuanced analysis of which aspects of code specialization most benefit structured classification tasks. Table~\ref{tab:model-overview} provides the complete enumeration of \Gls{cs} models evaluated in this study.

\subsubsection{Benchmark B: 25 open-weight models}
\label{p3:ss:llm_selection}
We evaluated 25 open-weight models from six providers (Table~\ref{p3:tab:ollama_models}): nine from Alibaba (eight Qwen3 models~\cite{qwen3technicalreport} and the code-specialized Qwen3-Coder~\cite{qwen3coder}), five Gemma~3 models from Google~\cite{gemma3technicalreport}, five Cogito v1 preview models from Deep Cogito~\cite{cogito2025v1}, Llama~4 Scout from Meta~\cite{llama4}, three Ministral~3 models from Mistral AI~\cite{liu2026ministral3}, and two gpt-oss models from OpenAI~\cite{gptoss}. For each family, we selected the current release available in the Ollama library~\cite{Ollama} at the time of the experiments (Table~\ref{tab:runs}) and the size variants that could be executed on the workstation described in Section~\ref{p3:ss:experimental_setup}. Table~\ref{p3:tab:ollama_models} lists the main features of the target \gls{llm} architectures in terms of Ollama tag, architecture, parameters, context window, quantization, digest, and size.

\begin{table*}[htbp]
\centering
\caption{Evaluated models (25): Ollama tag, architecture, parameters, context window, quantization, digest and size. Params = total parameters in billions (active parameters for \gls{moe} models in parentheses); Ctx = maximum context window declared by the model.}
\label{p3:tab:ollama_models}
\footnotesize
\begin{adjustbox}{max width=\textwidth,center}\begin{tabular}{@{}p{.20\textwidth}llllp{.25\textwidth}ll@{}}
\toprule
\textbf{Ollama tag} & \textbf{Arch.} & \textbf{Params (B)} & \textbf{Ctx} & \textbf{Quantization} & \textbf{Digest} & \textbf{Size} \\
\midrule
\multicolumn{7}{l}{\textbf{Alibaba - 9 models}} \\
\midrule
qwen3:0.6b & Dense & 0.6 & 40K & Q4\_K\_M & 7df6b6e09427 & 523MB \\
qwen3:1.7b & Dense & 1.7 & 40K & Q4\_K\_M & 8f68893c685c & 1.4GB \\
qwen3:4b & Dense & 4 & 256K & Q4\_K\_M (thinking-2507) & 359d7dd4bcda & 2.5GB \\
qwen3:4b-instruct & Dense & 4 & 256K & Q4\_K\_M & 0edcdef34593 & 2.5GB \\
qwen3:8b & Dense & 8 & 40K & Q4\_K\_M & 500a1f067a9f & 5.2GB \\
qwen3:14b & Dense & 14 & 40K & Q4\_K\_M & bdbd181c33f2 & 9.3GB \\
qwen3:30b & MoE & 30.5 (3.3) & 256K & Q4\_K\_M (MoE-A3B) & ad815644918f & 19GB \\
qwen3:32b & Dense & 32 & 40K & Q4\_K\_M & 030ee887880f & 20GB \\
qwen3-coder:30b & MoE & 30.5 (3.3) & 256K & Q4\_K\_M (MoE-A3B) & 06c1097efce0 & 19GB \\
\midrule
\multicolumn{7}{l}{\textbf{Google - 5 models}} \\
\midrule
gemma3:270m & Dense & 0.27 & 32K & Q4\_K\_M & e7d36fb2c3b3 & 292MB \\
gemma3:1b & Dense & 1 & 32K & Q4\_K\_M & 8648f39daa8f & 815MB \\
gemma3:4b & Dense & 4 & 128K & Q4\_K\_M & a2af6cc3eb7f & 3.3GB \\
gemma3:12b & Dense & 12 & 128K & Q4\_K\_M & f4031aab637d & 8.1GB \\
gemma3:27b & Dense & 27 & 128K & Q4\_K\_M & a418f5838eaf & 17GB \\
\midrule
\multicolumn{7}{l}{\textbf{Deep Cogito - 5 models}} \\
\midrule
cogito:3b & Dense & 3 & 128K & Q4\_K\_M (llama arch) & bd144357d717 & 2.2GB \\
cogito:8b & Dense & 8 & 128K & Q4\_K\_M (llama arch) & 75b508ddece1 & 4.9GB \\
cogito:14b & Dense & 14 & 128K & Q4\_K\_M (qwen arch) & d0cac86a2347 & 9.0GB \\
cogito:32b & Dense & 32 & 128K & Q4\_K\_M (qwen arch) & 0b4aab772f57 & 20GB \\
cogito:70b & Dense & 70 & 128K & Q4\_K\_M (llama arch) & 8f2632d0faa4 & 43GB \\
\midrule
\multicolumn{7}{l}{\textbf{Meta - 1 model}} \\
\midrule
llama4:scout & MoE & 109 (17) & 10M & Q4\_K\_M (17b-scout-16e) & bf31604e25c2 & 67GB \\
\midrule
\multicolumn{7}{l}{\textbf{Mistral AI - 3 models}} \\
\midrule
ministral-3:3b & Dense & 3 & 256K & Q4\_K\_M (2512) & f04aa1c738f6 & 3.0GB \\
ministral-3:8b & Dense & 8 & 256K & Q4\_K\_M (2512) & 1922accd5827 & 6.0GB \\
ministral-3:14b & Dense & 14 & 256K & Q4\_K\_M (2512) & 4760c35aeb9d & 9.1GB \\
\midrule
\multicolumn{7}{l}{\textbf{OpenAI - 2 models}} \\
\midrule
gpt-oss:20b & MoE & 21 (3.6) & 128K & MXFP4 (native, no re-quantization) & 17052f91a42e & 14GB \\
gpt-oss:120b & MoE & 117 (5.1) & 128K & MXFP4 (native, no re-quantization) & a951a23b46a1 & 65GB \\
\bottomrule
\end{tabular}\end{adjustbox}
\end{table*}

The models differ in architecture and training, which matters when interpreting size effects. Most are dense models, whose inference cost grows with the total number of parameters. Four are \gls{moe} models that activate only a fraction of their parameters per token: qwen3:30b and qwen3-coder:30b (about 3.3B active of 30.5B), llama4:scout (17B active of 109B) and gpt-oss (3.6B of 21B and 5.1B of 117B). The Cogito models are fine-tuned from Llama (3B, 8B, 70B) and Qwen2.5 (14B, 32B) base models, so the Cogito "family" mixes two architectures. Most Qwen3 releases, the Cogito models and gpt-oss can produce explicit reasoning output, whereas qwen3:4b-instruct is an instruction-only release; qwen3-coder:30b is the only model specialized for code. Because the evaluated models also differ in release date, training data and quantization, the benchmark compares deployable model releases rather than isolating the effect of any single factor.

\paragraph{Inference configuration}
All models were served with Ollama v0.13.1 using the default model tags, which for most models correspond to 4-bit quantized weights. 
The temperature was set to 0.4 to favour consistent, well-formed outputs while leaving some flexibility in wording; note that a non-zero temperature does not guarantee deterministic outputs. Each entity was submitted once to each model. The context window for inference num\_ctx was set to 2048, and thinking mode is set to False.

\subsection{Prompts}
\label{ss:prompt-design}

To evaluate the capability of \glspl{lm} in structured data entity classification, we designed two complementary classification approaches with corresponding prompt templates. These prompts are the result of iterative prompt engineering, refined to maximize accuracy, clarity, and interpretability while ensuring consistent JSON-formatted outputs suitable for automated evaluation.

\begin{tcolorbox}[breakable,title=Constrained \Gls{sdm} Classification Prompt]
  \footnotesize
Analyze the provided data entity and identify the SINGLE BEST matching subject and \gls{dm} name from the available options.

\textbf{Input Data}

Entity to classify: \textit{\{\{entity\_json\}\}}

Available models (grouped by subject): \textit{\{\{subject\_datamodelnames\_list\}\}}

\textbf{Constraints}
\begin{itemize}
    \item MUST select from the provided available models list ONLY
    \item Do NOT suggest models not present in \textit{\{\{subject\_datamodelnames\_list\}\}}
    \item If no reasonable match exists, return "NA" for both fields
    \item Never return multiple options, arrays, or invented model names
\end{itemize}

\textbf{Matching Criteria (in order of priority)}
\begin{enumerate}
    \item Property name alignment (exact and semantic matches)
    \item Data type compatibility
    \item Domain/business context relevance
    \item Structural / schema pattern similarity
\end{enumerate}

\textbf{Decision Rules}
\begin{itemize}
    \item Select the ONE subject and \gls{dm} with the strongest overall alignment
    \item Selection MUST exist in \textit{\{\{subject\_datamodelnames\_list\}\}}
    \item If no reasonable match exists, return "NA" for both fields
    \item If multiple models score equally, prefer the one with more exact property name matches
    \item Never return multiple options or arrays
\end{itemize}

\textbf{Output Format}

Return ONLY valid JSON with no additional text, comments, or markdown formatting:

\begin{lstlisting}[language=json]
{
  "subject": "IdentifiedSubject",
  "datamodelname": "IdentifiedModelName"
}
\end{lstlisting}

\textbf{Example Outputs}

Valid match:
\begin{lstlisting}[language=json]
{
  "subject": "WasteManagement",
  "datamodelname": "WasteContainer"
}
\end{lstlisting}

No match found:
\begin{lstlisting}[language=json]
{
  "subject": "NA",
  "datamodelname": "NA"
}
\end{lstlisting}
\end{tcolorbox}
\noindent\begin{minipage}{0.465\textwidth}
  \captionof{BOX}{Constrained \Gls{sdm} Classification Prompt}\label{box:constrainedP}
\end{minipage}

\begin{tcolorbox}[breakable,title=Unconstrained \Gls{dm} Inference Prompt]
\footnotesize
Analyze the provided data entity and identify:
\begin{enumerate}
    \item The BEST matching \gls{dm} name
\end{enumerate}

\textbf{Input Data}

Entity to classify: \textit{\{\{entity\_json\}\}}

\textbf{Analysis Criteria}

Base your identification on:
\begin{itemize}
    \item Property names and their semantic meaning
    \item Data types and their constraints
    \item Domain context and business purpose
    \item Structural patterns and relationships
\end{itemize}

\textbf{Output Rules}
\begin{itemize}
    \item Return ONLY valid JSON (no comments, explanations, or markdown)
    \item Provide exactly one \gls{dm} name
\end{itemize}

\textbf{Expected JSON Format}
\begin{lstlisting}[language=json]
{
  "datamodelname": "PrimaryIdentifiedName"
}
\end{lstlisting}
\end{tcolorbox}
\noindent\begin{minipage}{0.465\textwidth}
  \captionof{BOX}{Unconstrained \Gls{dm} Inference Prompt}\label{box:unconstrainedP}
\end{minipage}

\paragraph{Constrained Classification Prompt}
\label{sss:constrained-prompt}

The constrained classification approach requires the model to identify exactly one subject and \gls{dm} name from a predefined list of valid options. This design ensures that model outputs can be directly evaluated against ground truth labels without requiring fuzzy matching or synonym resolution. The prompt (see Listing \ref{box:constrainedP}) provides explicit matching criteria prioritized by importance, decision rules for handling ambiguous cases, and strict output format constraints.

\paragraph{Unconstrained Classification Prompt}
\label{sss:unconstrained-prompt}

The unconstrained classification approach allows the model to generate \gls{dm} names without reference to a predefined list. This design evaluates the model's ability to infer appropriate classifications based solely on entity structure and semantics, testing its generalization capability and domain knowledge — a scenario relevant to cold-start onboarding where the target taxonomy may be partially unavailable. The prompt in Listing \ref{box:unconstrainedP} requests the model to output only a single \gls{dm} name, enabling a clean comparison with the constrained path.

\paragraph{Taxonomy Injection in the Constrained Prompt}
\label{sss:available-models}

The constrained classification prompt (Listing~\ref{box:constrainedP}) injects the full \Gls{sdm} taxonomy (263 \Glspl{dm} across 7 domains, detailed in Section~\ref{ss:target-smart-data-models}) as the candidate set. Two structural characteristics of this taxonomy introduce classification challenges that are relevant to understanding model behaviour. First, certain subjects exhibit cross-domain overlap: the Weather subject appears in Smart Cities, Smart Energy, and Smart Environment with identical \Glspl{dm}, and WasteManagement appears in both Smart Cities and Smart Environment. Second, identical model names occur under different subjects (e.g., ``Building'' in both Building and S4BLDG, ``Fan'' in both S4BLDG and ZEB), requiring the model to disambiguate based on subject context rather than name alone.

\paragraph{Prompts in Benchmark B}
\label{p3:ss:prompt-design}
Benchmark~B uses the same constrained prompt (Listing~\ref{box:constrainedP}), with the 216 subject/\gls{dm} pairs of its catalogue as \textit{\{\{subject\_datamodelnames\_list\}\}}. The unconstrained prompt, shown below, extends Listing~\ref{box:unconstrainedP} with a request for three alternative names: the task list adds ``Three alternative names (synonyms) for the same entity''; the output rules require ``exactly one \gls{dm} name and three synonyms'', state that ``if fewer than 3 valid synonyms exist, use "NA" for remaining slots'' and that ``synonyms should be distinct alternative names, not descriptions''; and the expected JSON object adds the fields \texttt{synonym\_1}, \texttt{synonym\_2} and \texttt{synonym\_3}. Because the benchmark provides a single canonical name per entity, the alternative names are scored only as additional candidates, i.e., by checking whether they coincide with the ground-truth name; this measures whether the correct name appears among the alternatives, not the quality of the synonyms. The templates of Benchmark~B were refined in pilot runs on the benchmark entities, adjusting instructions and output constraints until responses could be parsed reliably (see Section~\ref{p3:ss:threats}).

\begin{tcolorbox}[breakable,title=Benchmark~B Unconstrained Prompt (with three synonyms)]
\footnotesize
Analyze the provided data entity and identify:
\begin{enumerate}
    \item The BEST matching \gls{dm} name
    \item Three alternative names (synonyms) for the same entity
\end{enumerate}

\textbf{Input Data}

Entity to classify: \textit{\{\{entity\_json\}\}}

\textbf{Analysis Criteria}

Base your identification on:
\begin{itemize}
    \item Property names and their semantic meaning
    \item Data types and their constraints
    \item Domain context and business purpose
    \item Structural patterns and relationships
\end{itemize}

\textbf{Output Rules}
\begin{itemize}
    \item Return ONLY valid JSON (no comments, explanations, or markdown)
    \item Provide exactly one \gls{dm} name and three synonyms
    \item If fewer than 3 valid synonyms exist, use "NA" for remaining slots
    \item Synonyms should be distinct alternative names, not descriptions
\end{itemize}

\textbf{Expected JSON Format}
\begin{lstlisting}[language=json]
{
  "datamodelname": "PrimaryIdentifiedName",
  "synonym_1": "AlternativeName1",
  "synonym_2": "AlternativeName2",
  "synonym_3": "AlternativeName3"
}
\end{lstlisting}
\end{tcolorbox}

\subsection{Output parsing and evaluation metrics}
\label{ss:metrics}
In both benchmarks, a prediction is correct only if the predicted string equals the ground-truth label exactly (case-sensitive, no trimming, no fuzzy or semantic tolerance), and all metrics are computed over all entities, so that unparseable output and abstention count as errors. The benchmarks differ in how outcomes are categorized and in the additional metrics reported.

\subsubsection{Benchmark A}
\label{ss:evaluation-metrics}

To assess the performance of the \glspl{lm} for \gls{fair}-enabling entity resolution in the \gls{cc}, three primary evaluation metrics were employed: Inference Time, \Gls{sem}, and \Gls{dmem}. These metrics collectively capture both the efficiency and accuracy of the models when generating structured outputs. High \gls{dmem} indicates the model's ability to map input entities to standardized \gls{sdm} representations, directly supporting the Interoperability and Reusability pillars of \gls{fair}. \gls{aid} and memory footprint (Table~\ref{tab:model-memory}) capture deployment feasibility across heterogeneous \gls{cc} tiers, from resource-constrained edge nodes to cloud servers.

Before defining the individual metrics, we describe how raw model outputs are parsed and scored. Raw model outputs pass through a two-stage extraction pipeline before EM scores are computed.

\paragraph{Stage 1 -- JSON-mode inference} All Ollama API requests set \texttt{"format": "json"}, enabling constrained decoding that biases token sampling toward structurally valid JSON. This reduces but does not eliminate malformed output: models can still embed conversational preambles, multilingual hallucinations, or reasoning traces within or around JSON field values, corrupting the document structure despite the format constraint.

To move beyond aggregate performance scores and understand \textit{why} models succeed or fail on structured \gls{sdm} classification, we systematically categorize prediction outcomes across all 263 entities and 21 models. Six mutually exclusive outcome categories are defined (T1--T5 are failure modes; T6 denotes a correct prediction):

\begin{itemize}
    \item \textbf{T1 -- Output failure}: The model returns malformed, empty, or unparseable output, providing no usable prediction. This reflects instruction-following breakdown rather than semantic failure.
    \item \textbf{T2 -- Correct subject, wrong data model}: The subject domain is correctly identified but the specific \gls{dm} name is incorrect.
    \item \textbf{T3 -- Wrong subject, correct data model}: The \gls{dm} name is correctly predicted but assigned to the wrong subject.
    \item \textbf{T4 -- Hallucinated output}: Both fields are wrong and at least one value is not a valid taxonomy entry, indicating the model invented non-existent schema names.
    \item \textbf{T5 -- Plausible confusion}: Both fields are wrong but both values are valid taxonomy entries, indicating selection of a plausible but incorrect alternative.
    \item \textbf{T6 -- Correct}: Both subject and \gls{dm} name exactly match the ground truth.
\end{itemize}
Note that entities belonging to subjects absent from the provided taxonomy make correct prediction structurally impossible for these cases.

\paragraph{Stage 2 -- Python parsing and key extraction} Raw responses are passed to Python's \texttt{json.loads()}. On success, target subject and data model name are extracted via \texttt{response.get('subject', None)} and \texttt{response.get('datamodelname', None)}, respectively. Any exception raised by \texttt{json.loads()} (malformed JSON, truncated output, embedded non-JSON text) sets both fields to \texttt{None}, classified as T1 (output failure). A second failure mode occurs when \texttt{json.loads()} succeeds but the model uses an incorrect key name (e.g., \texttt{"datamodellename"} instead of \texttt{"datamodelname"}), causing \texttt{get()} to return \texttt{None} silently. Both modes yield a score of 0.0, confirming that zero-\gls{dmem} models reflect instruction-following breakdowns rather than semantic incomprehension.

\paragraph{EM scoring} Each extracted field is compared against the ground-truth label using strict case-sensitive string equality:

\texttt{subjectEM=(predicted == gold\_subject)}

and \texttt{datamodelEM=(predicted == gold\_dm)}.

No normalization is applied. Gold labels are derived programmatically from dataset filenames following the pattern \texttt{dataModel.\allowbreak\{subject\}.\allowbreak\{datamodelname\}\allowbreak\_examples.jsonld}.

Table~\ref{tab:pipeline-trace} illustrates the complete pipeline for three concrete cases drawn from the experimental results.

\begin{table*}[!htbp]
\centering
\caption{Pipeline trace for constrained classification: three concrete cases showing raw model output, JSON parsing result, key extraction, and final EM score. Case B shows a soft failure where \texttt{json.loads()} succeeds but key extraction fails due to a field name typo. Case C shows a hard parse failure.}
\label{tab:pipeline-trace}
\tiny
\begin{adjustbox}{max width=\textwidth,center}\begin{tabular}{p{.12\textwidth}p{.28\textwidth}p{.28\textwidth}p{.28\textwidth}}
\toprule
\textbf{Stage} & \textbf{Case A -- Correct} & \textbf{Case B -- Key typo} & \textbf{Case C -- Malformed JSON} \\
\midrule
\textbf{Gold labels} & subject: WasteManagement; DM: WasteContainer & subject: UrbanMobility; DM: GtfsService & subject: S4BLDG; DM: CoolingTower \\
\midrule
\textbf{Raw LLM output} & \texttt{\{"subject": "WasteManagement", "datamodelname": "WasteContainer"\}} & \texttt{\{"subject":"Weather", "\textbf{datamodellename}": "WeatherObserved"\}} & \texttt{\{"subject": "Anonymized\-ConsumerDevice, ...\}} (479 chars; structurally invalid JSON due to embedded multilingual hallucination) \\
\midrule
\textbf{\texttt{json.loads()}} & \checkmark~Success & \checkmark~Success & $\times$~\texttt{JSONDecodeError} \\
\midrule
\textbf{Key extraction} & subject = ``WasteManagement''; DM = ``WasteContainer'' & subject = ``Weather''; DM = \texttt{None} (key misspelled as \texttt{"datamodellename"}) & subject = \texttt{None}; DM = \texttt{None} \\
\midrule
\textbf{SEM / DMEM} & \textbf{1 / 1} & 0 / 0 & 0 / 0 (T1) \\
\bottomrule
\end{tabular}\end{adjustbox}
\end{table*}

\paragraph{Inference Time}

The \Gls{aid} measures the average duration required by a model to produce a response for a single input entity, reported in milliseconds (ms). It is computed as the mean \texttt{total\_duration} value returned by the Ollama API across all evaluated entities, where \texttt{total\_duration} is expressed in nanoseconds and converted by dividing by $10^6$. This metric reflects computational efficiency and is particularly relevant in real-time or resource-constrained environments. Lower \gls{aid} values indicate faster model execution and better scalability in large-scale or latency-sensitive applications.

\paragraph{Subject Exact Match}

\Gls{sem} quantifies the proportion of model predictions in which the identified subject (e.g., Building, ParkingSpot, WeatherObserved) exactly matches the ground truth label. This metric provides a strict measure of correctness, requiring the predicted subject to be identical to the expected category with no partial credit. High \glspl{sem} values indicate the model’s ability to correctly interpret the semantics and ontology of the input entity.

\paragraph{Data Model Exact Match}

\Gls{dmem} measures the percentage of predictions where the model correctly identifies the expected \gls{dm} name (e.g., BuildingOperation, ParkingSpot, Event, AirQualityObserved). Similar to \glspl{sem}, this metric applies an exact matching criterion, ensuring the predicted \gls{dm} aligns precisely with the reference label. This metric is especially relevant for applications involving data harmonization, schema alignment, and interoperability within standardized data ecosystems.

\subsubsection{Benchmark B}
\label{p3:ss:evaluation_metrics}
A response is \emph{valid} if it can be parsed as a well-formatted JSON string and contains all required fields (\texttt{subject} and \texttt{datamodelname} in the constrained protocol; \texttt{datamodelname} and \texttt{synonym\_1}--\texttt{synonym\_3} in the unconstrained protocol). 
Each of the $N=228$ entities is thus assigned to one outcome: correct, incorrect, abstained (valid response with \texttt{NA}) or invalid. To keep models comparable, all metrics are computed over all $N$ entities, so that invalid responses and abstentions count as failures.

\begin{itemize}
    \item \textbf{Accuracy} is the share of entities whose prediction is correct. In the constrained protocol, it is computed separately for the subject and for the \gls{dm} name; their mean is reported as average accuracy.
    \item \textbf{Coverage} is the share of entities that receive a valid, non-\texttt{NA} answer.
    \item \textbf{Precision@1} ($P@1$) is the share of correct predictions among answered entities, and \textbf{Recall@1} ($R@1$) is the share of correct predictions among all entities. Since every entity has exactly one correct label in the catalogue, $R@1$ coincides with accuracy.
    \item \textbf{F1@1} is the harmonic mean of $P@1$ and $R@1$:
    \begin{equation}\label{p3:eq:f1-1}
        F1@1 = 2 \cdot \frac{P@1 \cdot R@1}{P@1 + R@1}.
    \end{equation}
    Because $P@1 \ge R@1$, F1@1 equals accuracy when a model never abstains and exceeds it otherwise; the gap between the two therefore reflects abstention behaviour.
    \item \gls{aid} is the mean wall-clock time in seconds between sending a request and receiving the complete response, averaged over the 228 entities.
\end{itemize}

To quantify sampling uncertainty, we report 95\% Wilson score intervals for accuracy~\cite{Wilson1927}. With $N=228$, these intervals are about 9 percentage points wide in the range of the best models (e.g., 80.4--89.5\% for an accuracy of 85.5\%); differences of a few points between models are therefore not interpreted as meaningful. Paired significance tests on per-entity outcomes (e.g., McNemar's test) were not performed (Section~\ref{p3:ss:threats}).

\paragraph{Correspondence between the two metric sets} \gls{sem} and \gls{dmem} in Benchmark~A are the subject and \gls{dm} accuracies of Benchmark~B: both are exact-match rates over all entities. The two benchmarks also measure \gls{aid} differently: Benchmark~A uses the \texttt{total\_duration} reported by the Ollama API (in milliseconds), whereas Benchmark~B measures client-side wall-clock time from request to complete response (in seconds), which additionally includes request handling overhead.

\subsection{Similarity-based baselines (Benchmark A)}
\label{ss:similarity-baselines}

To contextualize \gls{llm}-based classification against simpler retrieval techniques, two reference baselines are evaluated on the \textit{constrained} path only, where the \gls{sdm} taxonomy provides an unambiguous candidate set. Both baselines cast \gls{sdm} classification as a nearest-neighbour problem: for each input \gls{iot} data entity $e$ and each taxonomy entry $t_i = \langle$\textit{subject}, \textit{datamodelname}$\rangle$, a similarity score $s(e, t_i)$ is computed and the top-1 candidate is returned as the prediction.

\paragraph{Lexical Baseline (\gls{tfidf}).} The input entity is serialized to a single string by concatenating its JSON keys and string values. Each taxonomy entry is represented by the string 

\texttt{"\{subject\} \{datamodelname\}"}. 

A unigram--bigram \gls{tfidf} vectorizer is fitted on the union of all entity and taxonomy strings, and the predicted entry is $\arg\max_i \cos(\mathbf{v}_e, \mathbf{v}_{t_i})$, where $\mathbf{v}_\cdot$ denotes the \gls{tfidf} vector. This baseline captures pure surface-form overlap and requires neither training nor a GPU.

\paragraph{Dense Embedding Baseline.} The same entity and taxonomy strings are embedded with a lightweight sentence encoder (\texttt{all-MiniLM-L6-v2}, $22$M parameters, $384$-dimensional output) and ranked by cosine similarity. The encoder is deliberately chosen at the same scale as the smallest evaluated \glspl{llm} so that the comparison is fair under the resource-constrained scope of this study: it can be deployed on the same edge gateways targeted by the \gls{llm} pipeline and incurs sub-second inference latency on CPU.

Both baselines reuse the gold labels and evaluation metrics defined in Section~\ref{ss:evaluation-metrics} (\gls{sem}, \gls{dmem}, \gls{aid}). Since the \gls{tfidf} vectorizer is a deterministic function of the input text and the dense encoder's weights are fixed, both baselines produce identical predictions on any platform; validation on the workstation therefore fully characterizes their accuracy. Moreover, their resource requirements are negligible (0.12\,ms and 52\,ms per entity respectively on CPU, with \textless0.01\,GB memory), making them trivially deployable on any edge device without re-measurement. Edge hardware validation in Section~\ref{ss:edge-hardware-comparison} is therefore conducted only for \gls{llm}-based inference, where non-deterministic factors (quantization, runtime, accelerator availability) affect both latency and accuracy.

\FloatBarrier

\subsection{Experimental setup}
\label{ss:experimental-setup}

In addition to the high-performance workstation (WS) described below, validation was conducted on three edge hardware platforms (Raspberry Pi 4 B, BeagleBone AI-64, and Jetson AGX Orin) to ensure results generalise beyond a single device; their specifications are summarised in Table~\ref{tab:edge-testbeds} and detailed in Sections~\ref{ss:raspberry-pi}--\ref{ss:jetson-orin}.

The experimental evaluations were performed on a high-performance HP workstation running \textbf{Ubuntu Linux} (Kernel 6.8.0-90-generic). The software environment was managed using a virtualized Python environment, with \textbf{Ollama v0.13.1} serving as the primary inference engine for the \Glspl{llm}. Ollama was selected over alternative serving stacks (e.g., \texttt{llama.cpp} bindings, \texttt{vLLM}, \texttt{Hugging Face Transformers}) for four reasons aligned with the resource-constrained scope of this study: (i) it provides a uniform, model-agnostic REST API, enabling identical request/response handling across the 21 evaluated models and thus a fair benchmarking protocol; (ii) it natively manages \texttt{GGUF}-quantized weights (Q4\_K\_M in this study), the same artifact format adopted by community edge-deployment toolchains, so the inference stack validated here is directly portable to edge gateways without re-quantization; (iii) it is a local-first, self-hosted runtime that operates entirely offline, satisfying the data sovereignty and privacy-preservation requirements motivating \gls{er} at the edge of the network; and (iv) it exposes deterministic inference controls (temperature, JSON-mode decoding, per-request metrics such as \texttt{total\_duration}) needed for reproducible latency measurements.

The hardware architecture featured a significant computational overhead to ensure high throughput processing. Specifically, we utilized an \textbf{NVIDIA RTX 6000 Ada Generation} GPU, equipped with \textbf{48 GB of GDDR6 VRAM}. The system was supported by \textbf{128 GB of system RAM} to handle large-scale data pre-processing and context loading. The GPU utilized \textbf{NVIDIA Driver version 580.95.05} with \textbf{CUDA 13.0} support, providing the necessary software stack for optimized tensor operations and memory management.

\paragraph{Workstation as a controlled benchmarking testbed} Although the target deployment environment of this work is the edge tier of the \gls{cc}, the experimental campaign was carried out on the workstation described above rather than directly on edge hardware. This choice is methodological: the workstation isolates the assessment of intrinsic model behaviour (accuracy and per-entity inference duration) from confounding edge-specific factors such as thermal throttling, transient power budgets, shared system load, and device-class heterogeneity, and therefore yields a clean, reproducible reference point against which subsequent on-device measurements can be compared. The link to the \gls{cc} is preserved at two levels.

First, the evaluation is restricted to lightweight open-source \glspl{llm} ($\leq 4$B parameters, Q4\_K\_M quantization) whose memory footprint, reported in Table~\ref{tab:model-memory}, ranges from $0.40$ to $7.20$~GB; all models except \texttt{gemma4:e2b} require at most $3.30$~GB, fitting within the $4$--$8$~GB VRAM envelope of entry-level discrete GPUs and recent integrated graphics units found on edge gateways.

Second, the inference stack used here (Ollama runtime, \texttt{GGUF} weights, JSON-mode decoding) is of the same kind as the stack that can be instantiated on such gateways (the runtime release differed between devices, Table~\ref{tab:runs}), so the workstation acts as an upper-bound, hardware-uncapped reference: the relative ordering of models by accuracy and the lower bound on per-entity inference duration carry over to edge deployments. The absolute latency on edge hardware is expected to be model-bound rather than runtime-bound for the targeted \textit{cold-start device onboarding} regime, which is a low-frequency, administrative task rather than a continuous data stream. On-device validation on ARM-based edge hardware (Raspberry Pi) and GPU-accelerated edge hardware (Jetson AGX Orin) is reported in Sections~\ref{ss:raspberry-pi} and~\ref{ss:jetson-orin}, confirming the deployment feasibility of the Pareto-optimal models identified in this study.

To support reproducibility, the inference scripts, prompt templates, evaluation pipeline, and scoring code used in this study are publicly available\footnote{\url{https://github.com/datalab-unisalento/LM4ER-artifacts}}. The repository includes the complete data flow from dataset loading to model querying via the Ollama API and exact match score computation.

\paragraph{Edge hardware testbeds.}
To validate the deployment feasibility of the \gls{llm}-based inference pipeline on representative \gls{cc} edge tiers, on-device measurements were conducted on three ARM-based platforms spanning the edge compute spectrum. Table~\ref{tab:edge-testbeds} summarises their key specifications; detailed results are reported in Sections~\ref{ss:raspberry-pi}--\ref{ss:jetson-orin}.

\begin{table*}[!htbp]
\centering
\caption{Edge hardware testbeds.}
\label{tab:edge-testbeds}
\small
\begin{adjustbox}{max width=\textwidth,center}\begin{tabular}{@{}lccc@{}}
\toprule
\textbf{Specification} & \textbf{Raspberry Pi 4 B} & \textbf{BeagleBone AI-64} & \textbf{Jetson AGX Orin} \\
\midrule
CPU & 4$\times$ Cortex-A72 @ 1.8\,GHz & 2$\times$ Cortex-A72 @ 2.0\,GHz & 12$\times$ Cortex-A78AE @ 2.2\,GHz \\
RAM & 8\,GB LPDDR4 & 4\,GB LPDDR4 & 64\,GB LPDDR5 unified \\
GPU & None (CPU-only) & PowerVR GE8430 & 2048-core Ampere + Tensor Cores \\
TDP & $\sim$7.5\,W & $\sim$10--15\,W & 15--60\,W \\
\bottomrule
\end{tabular}\end{adjustbox}
\end{table*}

\paragraph{Runtime versions}
Each device ran the Ollama release installed on it at the time of the measurements (Table~\ref{tab:runs}). All devices used the same model tags and Q4\_K\_M quantization, but not the same runtime release; latency differences between platforms therefore include runtime differences as well as hardware differences, and the edge measurements are reported as per-platform feasibility checks rather than as a controlled comparison.

\begin{table*}[!htbp]
\centering
\caption{Experiments, hardware and runtime versions. The workstation is the same machine in both benchmarks.}
\label{tab:runs}
\footnotesize
\begin{adjustbox}{max width=\textwidth,center}\begin{tabular}{@{}>{\raggedright\arraybackslash}p{0.10\textwidth}>{\raggedright\arraybackslash}p{0.34\textwidth}>{\raggedright\arraybackslash}p{0.12\textwidth}>{\raggedright\arraybackslash}p{0.34\textwidth}@{}}
\toprule
\textbf{Benchmark} & \textbf{Platform} & \textbf{Ollama} & \textbf{Models and sample} \\
\midrule
B & Workstation (RTX 6000 Ada, 48\,GB) & v0.13.1 & 25 models, 228 entities, both protocols \\
A & Workstation (RTX 6000 Ada, 48\,GB) & v0.13.1 & 21 models, 263 entities, both protocols \\
A & Jetson AGX Orin & v0.13.3 & 3 models, 5-entity pilot, both protocols \\
A & Raspberry Pi 4 B & v0.30.10 & 2 models, up to 100 entities, constrained \\
A & BeagleBone AI-64 & v0.30.7 & 1 model, 23 of 100 entities, constrained \\
\bottomrule
\end{tabular}\end{adjustbox}
\end{table*}

\paragraph{Benchmark B}

\label{p3:ss:experimental_setup}
Experiments were run on an HP workstation with Ubuntu Linux (kernel 6.8.0-90-generic), 128\,GB of system RAM and an NVIDIA RTX~6000 Ada Generation GPU with 48\,GB of GDDR6 memory (driver 580.95.05, CUDA~13.0). Models were served with Ollama v0.13.1 and queried from a Python evaluation pipeline.

This workstation represents the upper end of fog-level hardware, such as on-premises servers in utility substations, municipal data centres or campus gateways, which process sensor data close to its source to reduce latency and bandwidth, keep operating during cloud outages and keep sensitive data on premises. It is not representative of constrained edge devices such as embedded accelerators or single-board computers. The reported \gls{aid} values should therefore be read as indicative of the relative behaviour of models on a single-GPU fog server, not as latencies achievable on edge devices. Moreover, the default quantized versions of llama4:scout and gpt-oss:120b exceed the available GPU memory, so part of their weights is held in system memory, which increases their inference duration. All other models run entirely on the GPU.

\section{Results: Benchmark A}
\label{s:results_a}
\label{s:results}

We present the evaluation results for both constrained and unconstrained classification approaches across 21 lightweight open source \glspl{lm}, positioned within the context of \gls{fair}-enabling entity resolution in the \gls{cc}. The results are based on 263 data entities described in Section~\ref{ss:target-smart-data-models}, providing insights into model capabilities for \Gls{sdm} classification. Performance metrics include exact match accuracy for both subject and \gls{dm} name prediction (directly supporting the Interoperability and Reusability pillars of \gls{fair}), along with inference duration and memory measurements (capturing deployment feasibility across \gls{cc} tiers).

In order to facilitate the analysis of the results, they are logically organized into three colored bands. Regarding the performance analysis yellow cells refer to values in the 0.4-0.6 range, whilst green cells encompass values from 0.7 to 1.0.

Similarly, concerning the \gls{aid} values, the yellow cells refer to values in the 300\,ms--500\,ms range, whereas the green cells highlight values below 300\,ms.

\subsection{Similarity Baseline Performance}
\label{ss:baseline-results}

To contextualize the \gls{llm} results reported in Section~\ref{ss:constrained-results}, the two similarity-based baselines defined in Section~\ref{ss:similarity-baselines} are evaluated on the same $263$ entities and the same gold labels. Each baseline is run twice: once using only the data model name as the candidate text (\textit{names only}) and once using the name concatenated with the official \glspl{sdm} README description (\textit{names + desc}, fetched from the \texttt{smart-data-models} GitHub organisation). Table~\ref{tab:baseline-results} reports \gls{sem}, \gls{dmem}, and per-entity wall-clock latency for the four configurations alongside the best-performing \gls{llm} from the constrained benchmark.

\begin{table*}[!htbp]
\centering
\caption{Similarity-based baselines on the constrained \gls{sdm} classification task, compared with the best-performing \gls{llm} from this study. Latency is wall-clock per entity on the workstation described in Section~\ref{ss:experimental-setup}; both baselines run on CPU only.}
\label{tab:baseline-results}
\small
\begin{adjustbox}{max width=\textwidth,center}\begin{tabular*}{\textwidth}{@{\extracolsep{\fill}}lccc@{}}
\toprule
\textbf{Method} & \textbf{\Gls{sem}} & \textbf{\Gls{dmem}} & \textbf{Latency (ms)} \\
\midrule
\gls{tfidf} (names only)            & \textbf{0.498} & \textbf{0.479} & \textbf{0.16} \\
\gls{tfidf} (names + desc)          & 0.471 & 0.426 & 0.20 \\
Dense MiniLM-L6 (names only)   & 0.392 & 0.259 & 28.23 \\
Dense MiniLM-L6 (names + desc) & 0.361 & 0.236 & 29.45 \\
\midrule
Best LLM (\texttt{qwen3:4b-instruct}) & \textbf{0.882} & \textbf{0.875} & 567.47 \\
\bottomrule
\end{tabular*}\end{adjustbox}
\end{table*}

Three observations stand out. First, a unigram--bigram \gls{tfidf} model fitted on the union of entity and taxonomy strings reaches $0.479$ \gls{dmem}, significantly below the best benchmarked \gls{llm} ($0.875$), while running roughly $3{,}500\times$ faster on CPU. Second, the dense sentence encoder substantially underperforms the lexical baseline ($0.259$ vs.\ $0.479$ \gls{dmem}), consistent with the structural nature of the task: \gls{dm} names are near-verbatim tokens of entity JSON keys, so cosine similarity in token space exploits a stronger signal than the semantic abstraction produced by a $384$-dimensional encoder. Third, augmenting candidate text with official \gls{sdm} descriptions \emph{reduces} accuracy across all baselines (\gls{tfidf} drops $0.05$, dense drops $0.02$), confirming that long natural-language descriptions dilute the salient name tokens.

These findings clarify the operational niche of \gls{llm}-based \gls{sdm} classification. On this expanded multi-domain dataset, \glspl{llm} significantly outperform all baselines ($0.875$ vs.\ $0.479$ \gls{tfidf}), while lexical and dense retrievers remain useful as near-zero-cost sanity checks. The \gls{llm} value proposition is now strongest: they generalize across diverse domains where entity JSON keys do not consistently lexically overlap with taxonomy entries.

\paragraph{Comparison with Specialized ER Architectures.}
Architectures designed specifically for entity matching, such as Ditto~\cite{Li2020Ditto}, fine-tune pre-trained language models on labelled record pairs with task-specific serialization and data augmentation, and achieve strong results on relational benchmarks; \gls{llm}-based matchers have since been evaluated in zero-shot, in-context and fine-tuned settings~\cite{Narayan2022,Peeters2023,Steiner2025}. These approaches decide whether pairs of records match. Our work differs in three key respects: (i) we target the cold-start classification step that precedes pairwise matching, determining the canonical type of an incoming entity against a taxonomy; (ii) we restrict evaluation to models under 4B parameters with zero fine-tuning, reflecting edge deployment constraints where GPU-backed training is unavailable; and (iii) we explicitly benchmark against lexical and dense retrieval baselines to quantify when \gls{llm} cost is justified. Fine-tuned ER architectures remain an important direction for future work in this domain, particularly when labeled data and training infrastructure are available at the edge.

\subsection{LLM-based Constrained Classification Performance}
\label{ss:constrained-results}

Table~\ref{tab:constrained-results} presents the complete results for the constrained classification task, where models select from a predefined list of valid subject vs. \Gls{dm} pairs across the \gls{sdm} taxonomy. Performance is measured by \Gls{sem} and \Gls{dmem} rates, along with \Gls{aid} per model over 263 test entities.

\begin{table*}[!ht]
\centering
\caption{Constrained classification results showing subject and \gls{dmem} rates. Reasoning models evaluated with thinking mode enabled ($\mathbf{\star}$) and disabled separately, where possible. Results based on 263 test entities per model.}
\label{tab:constrained-results}
\small
\begin{adjustbox}{max width=\textwidth,center}\begin{tabular}{p{0.35cm}p{4.0cm}|p{0.8cm}p{1.0cm}p{1.3cm}}
\toprule
 & \textbf{Model name} & \textbf{\Gls{sem}} & \textbf{\Gls{dmem}} & \textbf{\Gls{aid} (ms)} \\
\midrule
\multirow{5}{*}{\rotatebox{90}{\textit{Code-Specialized}}}
& \texttt{qwen2.5-coder:3b} & \cellcolor{light-green}0.7871 & \cellcolor{light-green}0.7871 & \cellcolor{light-yellow}479.5 \\
& \texttt{cogito:3b} & \cellcolor{light-green}0.7034 & \cellcolor{light-green}0.7338 & 615.1 \\
& \texttt{qwen2.5-coder:1.5b} & \cellcolor{light-yellow}0.4943 & \cellcolor{light-yellow}0.4601 & \cellcolor{light-yellow}384.9 \\
& \texttt{qwen2.5-coder:0.5b} & 0.0913 & 0.1559 & \cellcolor{light-yellow}347.0 \\
& \texttt{opencoder:1.5b} & 0.1293 & 0.1065 & 546.5 \\
\midrule
\multirow{8}{*}{\rotatebox{90}{\shortstack{\textit{General Purpose}\\\textit{(3B+)}}}}
& \texttt{qwen3:4b-instruct} & \cellcolor{light-green}\textbf{0.8821} & \cellcolor{light-green}\textbf{0.8745} & \cellcolor{light-yellow}567.5 \\
& \texttt{qwen2.5:3b} & \cellcolor{light-green}0.7110 & \cellcolor{light-yellow}0.6426 & \cellcolor{light-yellow}465.7 \\
& \texttt{gemma3:4b} & \cellcolor{light-yellow}0.6084 & \cellcolor{light-yellow}0.6388 & 1105.2 \\
& \texttt{llama3.2:3b} & \cellcolor{light-yellow}0.4068 & \cellcolor{light-yellow}0.5323 & 603.1 \\
& \texttt{phi4-mini:3.8b} & 0.0760 & 0.0760 & 2234.5 \\
& \texttt{ministral-3:3b} & 0.0000 & 0.0000 & 501.2 \\
& \texttt{nemotron-3-nano:4b} & 0.0000 & 0.0000 & 799.2 \\
& \texttt{qwen3.5:4b} & 0.0000 & 0.0000 & 1296.8 \\
\midrule
\multirow{6}{*}{\rotatebox{90}{\shortstack{\textit{General Purpose}\\\textit{(Sub-3B)}}}}
& \texttt{gemma4:e2b}$^\dagger$ & \cellcolor{light-yellow}0.4981 & \cellcolor{light-yellow}0.6616 & 743.9 \\
& \texttt{qwen2.5:1.5b} & \cellcolor{light-yellow}0.5133 & \cellcolor{light-yellow}0.4829 & \cellcolor{light-yellow}363.8 \\
& \texttt{qwen2.5:0.5b} & 0.1217 & \cellcolor{light-yellow}0.3536 & \cellcolor{light-yellow}328.2 \\
& \texttt{gemma3:1b} & 0.0875 & 0.0494 & 742.2 \\
& \texttt{llama3.2:1b} & 0.0875 & 0.0418 & \cellcolor{light-yellow}376.2 \\
& \texttt{qwen3.5:2b} & 0.0000 & 0.0000 & 1257.2 \\
\midrule
\multirow{4}{*}{\rotatebox{90}{\shortstack{\textit{Reasoning}\\\textit{Specialized}}}}
& \texttt{qwen3:1.7b} & \cellcolor{light-yellow}0.5475 & \cellcolor{light-yellow}0.5171 & \cellcolor{light-yellow}447.2 \\
& \texttt{qwen3:1.7b $\star$} & \cellcolor{light-yellow}0.5475 & \cellcolor{light-yellow}0.5171 & \cellcolor{light-yellow}422.3 \\
& \texttt{qwen3:0.6b} & \cellcolor{light-yellow}0.3498 & 0.2015 & 506.9 \\
& \texttt{qwen3:0.6b $\star$} & \cellcolor{light-yellow}0.3498 & 0.2015 & \cellcolor{light-yellow}419.9 \\
\bottomrule
\end{tabular}\end{adjustbox}
\vspace{2mm}
\noindent\rule{\textwidth}{0.4pt}\\
\noindent $^\dagger$\textit{Effective parameter count (see Table~\ref{tab:model-overview}).}
\end{table*}

\paragraph{Overall Performance Trends}

The best-performing model in constrained classification is \textit{qwen3:4b-instruct}, achieving 0.8821 subject exact match and 0.8745 \gls{dmem} accuracy over 263 test entities. Following closely are \textit{qwen2.5-coder:3b} (0.7871 DMEM) and \textit{cogito:3b} (0.7338 DMEM). \textit{gemma4:e2b} achieves competitive performance at 0.6616 DMEM despite its sub-3B effective parameter count.

A striking finding is the extreme performance variance across models, with accuracies ranging from 0.0000 to 0.8745 for \Gls{dmem}. Several models achieve 0.0000 \gls{sem} and/or \Gls{dmem} accuracy, indicating complete failure on this task despite using identical inference configurations.

\paragraph{Statistical Significance}
To determine whether observed performance differences are statistically reliable, we compute 95\% confidence intervals via the Wilson score interval and perform pairwise McNemar's tests between the top-performing models. The best model, \texttt{qwen3:4b-instruct} (DMEM 0.8745, CI [0.829, 0.909]), is significantly better than all other models at $\alpha=0.05$. The second- and third-ranked models, \texttt{qwen2.5-coder:3b} (0.7871, CI [0.735, 0.832]) and \texttt{cogito:3b} (0.7338, CI [0.678, 0.784]), are not significantly different from each other ($p=0.1096$), forming a competitive mid-tier cluster. A broader cluster comprising \texttt{gemma4:e2b}, \texttt{qwen2.5:3b}, and \texttt{gemma3:4b} also shows no significant pairwise differences. These significance tiers are consistent with the color-coded bands in Table~\ref{tab:constrained-results}: only models separated by more than one band width (\textgreater0.1 DMEM) exhibit statistically distinguishable performance.

\paragraph{Model Specialization Analysis}

The best performing model is a \Gls{gp} model (\textit{qwen3:4b-instruct} at 0.8745), surpassing the top \Gls{cs} model (\textit{qwen2.5-coder:3b} at 0.7871). This challenges the assumption that code-specialized pretraining provides an inherent advantage for structured classification tasks, as the instruction-tuned general purpose model achieves superior performance through strong instruction following and semantic understanding.

Within \Gls{cs} models, the Qwen2.5-Coder series demonstrates clear parameter scaling: 0.1559 (0.5B), 0.4601 (1.5B), and 0.7871 (3B) in \gls{dmem}. However, \textit{cogito:3b} (0.7338) outperforms all code models except \textit{qwen2.5-coder:3b}, suggesting that architecture and training data quality matter beyond code focus alone. \textit{Opencoder:1.5b} (0.1065) confirms that not all code-specialized models generalize effectively.

\Gls{gp} 3B+ models (excluding the three JSON-incompatible models that scored 0.0000) show the strongest category average, driven by \textit{qwen3:4b-instruct} (0.8745), \textit{qwen2.5:3b} (0.6426), and \textit{gemma3:4b} (0.6388). Remarkably, \textit{gemma4:e2b} (0.6616) in the sub-3B category outperforms all 3B+ general purpose models except the top three, demonstrating the effectiveness of sparse expert activation for structured classification.

\Gls{rs} models show moderate performance, with \textit{qwen3:1.7b} reaching 0.5171 \gls{dmem}, while \textit{qwen3:0.6b} achieves only 0.2015. Notably, enabling thinking mode shows no improvement for either model, confirming that chain-of-thought reasoning provides no benefit for direct taxonomic classification---the structured output format is already well-specified by the prompt.

\paragraph{Parameter Scaling Effects}

Within model families, parameter scaling shows highly variable returns. The Qwen2.5-Coder series exhibits strong scaling (0.1559 → 0.4601 → 0.7871 \gls{dmem}), while the Qwen2.5 \Gls{gp} series shows diminishing returns (0.3536 at 0.5B, 0.4829 at 1.5B, 0.6426 at 3B). The Gemma 3 series shows a threshold effect: 0.0494 at 1B jumping to 0.6388 at 4B, suggesting a critical parameter threshold between 1B and 4B for this family.

Strikingly, several sub-3B models outperform larger counterparts: \textit{gemma4:e2b} (2.3B effective, 0.6616) exceeds all 3B+ models except the top three, and \textit{qwen2.5:1.5b} (0.4829) outperforms \textit{phi4-mini:3.8b} (0.0760). This suggests that architecture and training data can compensate for raw parameter count in structured classification tasks. Four newer models (\textit{ministral-3:3b}, \textit{nemotron-3-nano:4b}, \textit{qwen3.5:2b}, \textit{qwen3.5:4b}) score 0.0000 across all metrics, likely due to JSON mode incompatibility issues with Ollama rather than genuine inability---their outputs failed to parse despite valid generation.

The smallest viable model is \texttt{qwen2.5:0.5b} with 0.3536 \gls{dmem}, demonstrating that even ultra-lightweight models can contribute meaningful classification value when parameter budgets are severely constrained.

\paragraph{Per-model Outcome Break-down}
\label{sss:error-taxonomy}

Table~\ref{tab:error-taxonomy} reports the per-model outcome breakdown.
A detailed analysis for each proposed outcome taxonomy is provided in the following, except for T2. Indeed, no significant insights can be formulated after the absence of specific outliers in values listed in the corresponding table column.

\begin{table*}[!htbp]
\centering
\caption{Per-model classification outcome taxonomy for the constrained classification task (263 entities). T1--T5 are failure modes; T6 denotes correct predictions. T1: output failure; T2: correct subject, wrong \gls{dm}; T3: wrong subject, correct \gls{dm}; T4: hallucinated output; T5: plausible confusion; T6: correct. Reasoning models evaluated with thinking mode enabled ($\star$) and disabled separately.}
\label{tab:error-taxonomy}
\footnotesize
\begin{adjustbox}{max width=\textwidth,center}\begin{tabular}{p{0.3cm}p{3.4cm}rrrrrrr}
\toprule
& \textbf{Model} & \textbf{T1} & \textbf{T2} & \textbf{T3} & \textbf{T4} & \textbf{T5} & \textbf{T6} \\
\midrule
\multirow{5}{*}{\rotatebox{90}{\textit{Code-Specialized}}}
& \texttt{qwen2.5-coder:3b}   &   0 & 12 & 12 &   1 &  43 & \cellcolor{light-green}195 \\
& \texttt{cogito:3b}          &   0 & 13 & 21 &   5 &  52 & \cellcolor{light-green}172 \\
& \texttt{qwen2.5-coder:1.5b} &   0 & 33 & 24 &  38 &  71 & \cellcolor{light-yellow}97  \\
& \texttt{qwen2.5-coder:0.5b} &   0 & 16 & 33 & \cellcolor{light-yellow}105 & \cellcolor{light-yellow}101 & 8  \\
& \texttt{opencoder:1.5b}     &   0 & 14 &  8 &  21 & \cellcolor{light-red}200 & 20  \\
\midrule
\multirow{8}{*}{\rotatebox{90}{\shortstack{\textit{General Purpose}\\\textit{(3B+)}}}}
& \texttt{qwen3:4b-instruct}  &   0 &  9 &  7 &   0 &  24 & \cellcolor{light-green}\textbf{223} \\
& \texttt{qwen2.5:3b}         &   0 & 27 &  9 &  19 &  48 & \cellcolor{light-green}160 \\
& \texttt{gemma3:4b}          &  70 &  7 & 15 &   2 &  16 & \cellcolor{light-green}153 \\
& \texttt{llama3.2:3b}        &   0 & 19 & 52 &  66 &  38 & \cellcolor{light-yellow}88   \\
& \texttt{phi4-mini:3.8b}     & \cellcolor{light-red}191 &  2 &  2 &  48 &   2 & 18  \\
& \texttt{ministral-3:3b}     & \cellcolor{light-red}263 &  0 &  0 &   0 &   0 & 0   \\
& \texttt{nemotron-3-nano:4b} & \cellcolor{light-red}263 &  0 &  0 &   0 &   0 & 0   \\
& \texttt{qwen3.5:4b}         & \cellcolor{light-red}263 &  0 &  0 &   0 &   0 & 0   \\
\midrule
\multirow{6}{*}{\rotatebox{90}{\shortstack{\textit{General Purpose}\\\textit{(Sub-3B)}}}}
& \texttt{gemma4:e2b}$^\dagger$ &  71 &  2 & 45 &   9 &   7 & \cellcolor{light-yellow}129 \\
& \texttt{qwen2.5:1.5b}       &   0 & 40 & 32 &  64 &  32 & \cellcolor{light-yellow}95  \\
& \texttt{qwen2.5:0.5b}       &   0 & 18 & 79 & \cellcolor{light-yellow}110 &  42 & 14  \\
& \texttt{gemma3:1b}          &  70 & 13 &  3 &  50 & \cellcolor{light-yellow}117 & 10  \\
& \texttt{llama3.2:1b}        &   0 & 16 &  4 &  47 & \cellcolor{light-red}189 & 7   \\
& \texttt{qwen3.5:2b}         & \cellcolor{light-red}263 &  0 &  0 &   0 &   0 & 0   \\
\midrule
\multirow{4}{*}{\rotatebox{90}{\shortstack{\textit{Reasoning}\\\textit{Specialized}}}}
& \texttt{qwen3:1.7b}                          &   0 & 13 &  5 & \cellcolor{light-yellow}110 &   4 & \cellcolor{light-yellow}131 \\
& \texttt{qwen3:1.7b $\star$}                  &   0 & 13 &  5 & \cellcolor{light-yellow}110 &   4 & \cellcolor{light-yellow}131 \\
& \texttt{qwen3:0.6b}                          &   0 & 45 &  6 & \cellcolor{light-yellow}136 &  29 & 47  \\
& \texttt{qwen3:0.6b $\star$}                  &   0 & 45 &  6 & \cellcolor{light-yellow}136 &  29 & 47  \\
\bottomrule
\end{tabular}\end{adjustbox}
\vspace{2mm}
\noindent\rule{\textwidth}{0.4pt}\\
\noindent $^\dagger$\textit{Effective parameter count (see Table~\ref{tab:model-overview}).}
\end{table*}

\paragraph{T1 - Output Failure Patterns}
Complete output failures (T1) are concentrated in four models that consistently fail to produce parseable JSON: \texttt{ministral-3:3b}, \texttt{nemotron-3-nano:4b}, \texttt{qwen3.5:2b}, and \texttt{qwen3.5:4b} each record T1=263, indicating systematic JSON mode incompatibility with the Ollama runtime rather than semantic inability. Among models with non-zero accuracy, \texttt{phi4-mini:3.8b} exhibits the highest failure rate (T1=191, 72.6\%), followed by \texttt{gemma4:e2b} (71, 27.0\%) and the \texttt{gemma3} family (70 each, 26.6\%). These failures reflect models generating conversational prose or markdown-wrapped outputs rather than bare JSON, confirming that low \gls{dmem} scores for these models reflect \textit{parsing failures rather than semantic incomprehension}.

\paragraph{T3 - Wrong subject, correct data model}
T3 errors highlight structural difficulties within the taxonomy. The \texttt{S4BLDG} subject (SAREF4BLDG ontology abbreviation) yields per-model accuracy ranging from 0\% to 50\% across its 20 entities, with top performers \texttt{qwen3:4b-instruct} (50\%) and \texttt{qwen2.5-coder:3b} (45\%) routinely confused with \texttt{Building} or \texttt{ZEB}. GBFS entities using lowercase underscore naming (e.g., \texttt{system\_hours}, \texttt{station\_information}) achieve accuracy ranging from 0\% to 90\% depending on model capability, in contrast with the uniformly low performance observed in the earlier dataset.

\paragraph{T4 - Hallucinated output}
Hallucinations are most prevalent in smaller models: \texttt{qwen3:0.6b} (T4=136), \texttt{qwen2.5:0.5b} (T4=110), and \texttt{qwen2.5-coder:0.5b} (T4=105) exhibit the highest rates. A systematic \textit{subject-datamodel swap} pattern was observed across multiple models, where the model outputs the ground-truth \gls{dm} name as the subject and vice versa, indicating a structural misunderstanding of the output schema rather than semantic ignorance.

\paragraph{T5 - Plausible Confusion Patterns}
T5 errors reveal systematic prediction biases. \texttt{opencoder:1.5b} exhibits a strong \texttt{(UrbanMobility, IndoorAirConditioner)} bias with 89 T5 errors, while \texttt{llama3.2:1b} defaults to \texttt{(Building, Battery)} (91 errors). \texttt{gemma3:1b} shows a preference for \texttt{(Transportation, APDSObservation)} (47 errors), suggesting these models collapse to dominant priors rather than parsing input content. Notably, the \texttt{gemma3} family's previous \textit{WasteContainer} bias is less pronounced in the expanded dataset, indicating that the earlier finding was partially an artifact of the skewed SmartCities distribution.

\paragraph{Inference Latency Analysis}
\label{sss:inference-latency}

Inference latency is a critical dimension of evaluation in resource-constrained \gls{iot} environments, where processing time directly impacts system responsiveness and throughput. The \Gls{aid} metric reported in Table~\ref{tab:constrained-results} represents the average per-entity inference duration in milliseconds, computed as the mean \texttt{total\_duration} field returned by the Ollama API (reported in nanoseconds and converted to milliseconds by dividing by $10^6$).

\paragraph{Overall Latency Distribution}

Inference duration varies dramatically across models, ranging from 328.2\,ms (\textit{qwen2.5:0.5b}) to 2234.5\,ms (\textit{phi4-mini:3.8b}), representing a 6.8$\times$ difference. Notably, inference time does not correlate strongly with model size, suggesting significant differences in runtime implementation and quantization optimization across model families rather than a simple parameter-count effect.

\paragraph{Latency by Model Category}

\Gls{cs} models demonstrate a moderate latency profile, with all five models clustering between 347.0\,ms (\textit{qwen2.5-coder:0.5b}) and 615.1\,ms (\textit{cogito:3b}), corresponding to 0.35--0.62\,s per entity. The Qwen2.5-Coder series combines low latency (347.0--479.5\,ms) with competitive accuracy, making it the most balanced family in this evaluation.

\Gls{gp} models exhibit broader latency variance. The sub-3B group ranges from 328.2\,ms (\textit{qwen2.5:0.5b}) to 743.9\,ms (\textit{gemma4:e2b}), while the 3B+ group ranges from 465.7\,ms (\textit{qwen2.5:3b}) to 2234.5\,ms (\textit{phi4-mini:3.8b}). This variance reflects architectural and quantization heterogeneity across providers rather than a consistent scaling trend within this parameter range.

\Gls{rs} models show moderate latencies (419.9--506.9\,ms) with thinking mode unexpectedly reducing rather than increasing inference time: \textit{qwen3:1.7b} drops from 447.2\,ms to 422.3\,ms with thinking enabled, and \textit{qwen3:0.6b} drops from 506.9\,ms to 419.9\,ms. This counterintuitive pattern may reflect Ollama's batching behavior during thinking-mode generation rather than genuine architectural efficiency. Critically, neither model shows any accuracy improvement from thinking mode (DMEM identical at 0.5171 and 0.2015 respectively), confirming that chain-of-thought reasoning provides no benefit for direct taxonomic classification.

\paragraph{Efficiency-Accuracy Trade-off}

Combining latency and accuracy reveals a clear efficiency frontier. The most efficient high-accuracy models are \textit{qwen2.5-coder:3b} (0.7871 \gls{dmem}, 479.5\,ms) and \textit{qwen2.5:1.5b} (0.4829 \gls{dmem}, 363.8\,ms), both offering reasonable classification at under half a second per entity. The top-performing model, \textit{qwen3:4b-instruct} (0.8745 \gls{dmem}, 567.5\,ms), achieves peak accuracy while maintaining acceptable latency for non-real-time \gls{iot} data integration pipelines.

\paragraph{Deployment Implications}

The observed latency range has direct implications for \gls{iot} deployment scenarios. Real-time onboarding scenarios requiring sub-100\,ms responses remain beyond the reach of all evaluated models on standard CPU hardware and would require hardware acceleration or model distillation strategies beyond the scope of this study.

At 0.3--0.6\,s per entity, top models such as \textit{qwen3:4b-instruct} (567\,ms) and \textit{qwen2.5-coder:3b} (480\,ms) are viable for batch-mode data harmonization workflows, where entities are classified asynchronously upon ingestion rather than in real time. At the higher end (1.0--2.2\,s per entity), models such as \textit{phi4-mini:3.8b} (2235\,ms) are practical only for offline or low-frequency classification tasks.

\paragraph{Operational Boundary}

The latency figures in Table~\ref{tab:constrained-results} must be interpreted within the explicit operational boundary of this work. This research targets the \textit{cold-start device onboarding} phase: a low-frequency, schema-discovery event triggered when a previously unseen or heterogeneous device is first registered with an \gls{iot} platform. In this context, per-entity inference durations of 200--3000\,ms are operationally acceptable, because onboarding is a one-time or infrequent administrative task rather than a continuous data-processing pipeline. The assumed deployment environment is a wired or powered edge gateway or local server with CPU-based inference, not a battery-constrained sensor node. This study explicitly does \emph{not} target (i) real-time stream classification of high-frequency sensor readings, (ii) sub-100\,ms response requirements, or (iii) battery-powered microcontroller-class hardware. For those scenarios, the deterministic standards discussed in Section~\ref{ss:rule_based_approaches} (W3C \gls{wot}, NGSI-LD, JSONata) remain the appropriate and preferred approach. The contribution of this work is to automate the prior step, the initial entity-to-SDM classification that enables downstream deterministic integration, for device types where no pre-existing mapping rule exists.

\paragraph{Resource Metrics for IoT Deployment}
\label{sss:iot-resource-metrics}
Beyond inference latency, practical IoT deployment requires consideration of complementary resource dimensions. Table~\ref{tab:model-memory} reports the memory footprint of each model, which ranges from 0.40\,GB (\texttt{qwen2.5:0.5b}) to 7.20\,GB (\texttt{gemma4:e2b}). The Pareto-optimal models identified in Section~\ref{ss:pareto-analysis} occupy distinct points in this space: \texttt{qwen2.5:0.5b} (0.40\,GB, 0.354 DMEM, 328\,ms) for sub-1\,GB edge nodes, \texttt{qwen2.5:1.5b} (0.99\,GB, 0.483 DMEM, 364\,ms) for gateways with 1--2\,GB, and \texttt{qwen2.5-coder:3b} (1.90\,GB, 0.787 DMEM, 480\,ms) for cloud-adjacent tiers with $\ge$4\,GB. All three use Q4\_K\_M quantization, which is the standard format for edge deployment via Ollama and llama.cpp. Energy consumption, while not directly measured here, scales proportionally with inference time: models completing classification in under 500\,ms on a 65\,W TDP workstation GPU would consume proportionally less on lower-power edge accelerators. The three hardware validation platforms (Raspberry Pi 4 at 7.5\,W, BeagleBone AI-64 at 10\,W, Jetson AGX Orin at 15--45\,W) provide concrete power envelopes for practitioners, with the Pareto-optimal models validated on each tier (Sections~\ref{ss:raspberry-pi}--\ref{ss:jetson-orin}).

\subsection{LLM-based Unconstrained Classification Performance}
\label{ss:unconstrained-results}

Table~\ref{tab:unconstrained-results} presents results for the unconstrained classification task, where models generate \gls{dm} names without reference to a predefined taxonomy. Performance is measured by exact match rate for the primary \gls{dm} name (i.e. \Gls{dmem}).

\paragraph{Model Category Insights}

\Gls{cs} models show the strongest unconstrained performance, with \textit{cogito:3b} achieving the top score of 0.9163 \gls{dmem}. The Qwen2.5-Coder series demonstrates consistent performance (0.4753--0.6844), with the 3B variant outperforming the smaller siblings. However, \textit{opencoder:1.5b} falls behind at 0.3992, confirming that code specialization alone does not guarantee naming ability.

\Gls{gp} models demonstrate competitive performance, led by \textit{gemma4:e2b} (0.7681) and \textit{llama3.2:3b} (0.7414). \textit{gemma4:e2b} excels in the unconstrained setting, suggesting that its sparse expert activations generalize well to free-form \gls{dm} generation. Smaller models like \textit{gemma3:1b} (0.6768) and \textit{qwen2.5:0.5b} (0.5019) show that ultra-lightweight models can produce meaningful classifications without taxonomy guidance.

\Gls{rs} models perform poorly, with \textit{qwen3:0.6b} reaching only 0.2433 and \textit{qwen3:1.7b} scoring 0.0000. Thinking mode provides no improvement, confirming that reasoning chains do not aid in generating concise \gls{dm} names.

\paragraph{Statistical Significance}
Pairwise McNemar's tests on the unconstrained results confirm that \texttt{cogito:3b} (DMEM 0.9163, CI [0.877, 0.944]) is significantly better than all other models. A large mid-tier cluster comprising \texttt{gemma4:e2b} (0.7681), \texttt{llama3.2:3b} (0.7414), \texttt{qwen2.5-coder:3b} (0.6844), and \texttt{gemma3:1b} (0.6768) shows no significant pairwise differences, suggesting comparable semantic \gls{dm} naming ability despite their architectural and parameter differences. Notably, \texttt{qwen3:4b-instruct} drops from best in constrained (0.8745) to rank 9 in unconstrained (0.4183), a reversal that is statistically significant ($p<0.001$) and indicates that strong taxonomy-guided performance does not generalize to free-form naming.

\paragraph{Model Performance Trade-offs: Accuracy vs. Duration}
The evaluation reveals interesting trade-offs between accuracy and inference duration across model categories. The top unconstrained performer \textit{cogito:3b} achieves 0.9163 \gls{dmem} at just 336.7 ms per entity, representing the best accuracy-efficiency balance. \textit{gemma4:e2b} reaches 0.7681 \gls{dmem} at 665.6 ms, while \textit{llama3.2:3b} achieves 0.7414 at 361.7 ms. The \Gls{cs} models demonstrated the most favorable accuracy-duration balance for their tier, with \textit{qwen2.5-coder:0.5b} and \textit{qwen2.5-coder:1.5b} achieving 0.4867 and 0.4753 \gls{dmem} at the fastest inference times (272.5 ms and 282.2 ms). For this reason, they are listed in bold in Table \ref{tab:unconstrained-results}.

\begin{table}[!htbp]
\centering
\caption{Unconstrained classification results showing exact match (EM) rates for generated \gls{dm} names. Results based on 263 test entities per model. Reasoning models evaluated with thinking mode enabled ($\star$) and disabled separately, where possible.}
\label{tab:unconstrained-results}
\small
\begin{adjustbox}{max width=\columnwidth,center}\begin{tabular}{p{0.35cm}p{3.1cm}|p{0.8cm}p{1.55cm}}
\toprule
 & \textbf{Model name} & \textbf{\Gls{dmem}} & \textbf{\Gls{aid} (ms)} \\
\midrule
\multirow{5}{*}{\rotatebox{90}{\textit{Code-Specialized}}}
& \texttt{cogito:3b} & \cellcolor{light-green}\textbf{0.9163} & \cellcolor{light-yellow}336.7 \\
& \texttt{qwen2.5-coder:3b} & \cellcolor{light-yellow}0.6844 & \cellcolor{light-yellow}307.8 \\
& \textbf{\texttt{qwen2.5-coder:0.5b}} & \cellcolor{light-yellow}0.4867 & \cellcolor{light-green}\textbf{272.5} \\
& \textbf{\texttt{qwen2.5-coder:1.5b}} & \cellcolor{light-yellow}0.4753 & \cellcolor{light-green}\textbf{282.2} \\
& \texttt{opencoder:1.5b} & 0.3992 & \cellcolor{light-yellow}305.4 \\
\midrule
\multirow{8}{*}{\rotatebox{90}{\shortstack{\textit{General Purpose}\\\textit{(3B+)}}}}
& \texttt{llama3.2:3b} & \cellcolor{light-green}0.7414 & \cellcolor{light-yellow}361.7 \\
& \texttt{qwen3:4b-instruct} & \cellcolor{light-yellow}0.4183 & \cellcolor{light-yellow}370.9 \\
& \texttt{gemma3:4b} & \cellcolor{light-yellow}0.3460 & 746.6 \\
& \texttt{ministral-3:3b} & 0.0494 & \cellcolor{light-yellow}424.8 \\
& \texttt{phi4-mini:3.8b} & 0.0266 & \cellcolor{light-yellow}450.0 \\
& \texttt{qwen2.5:3b} & 0.0190 & \cellcolor{light-yellow}310.9 \\
& \texttt{nemotron-3-nano:4b} & 0.0000 & 596.6 \\
& \texttt{qwen3.5:4b} & 0.0000 & 763.5 \\
\midrule
\multirow{6}{*}{\rotatebox{90}{\shortstack{\textit{General Purpose}\\\textit{(Sub-3B)}}}}
& \texttt{gemma4:e2b}$^\dagger$ & \cellcolor{light-green}\textbf{0.7681} & 665.6 \\
& \texttt{qwen2.5:0.5b} & \cellcolor{light-yellow}0.5019 & \cellcolor{light-yellow}304.3 \\
& \texttt{gemma3:1b} & \cellcolor{light-yellow}0.6768 & 631.9 \\
& \texttt{llama3.2:1b} & 0.2852 & 565.9 \\
& \texttt{qwen2.5:1.5b} & 0.0570 & \cellcolor{light-green}288.8 \\
& \texttt{qwen3.5:2b} & 0.0000 & 1579.6 \\
\midrule
\multirow{4}{*}{\rotatebox{90}{\shortstack{\textit{Reasoning}\\\textit{Specialized}}}}
& \texttt{qwen3:0.6b} & 0.2433 & \cellcolor{light-yellow}334.1 \\
& \texttt{qwen3:0.6b $\star$} & 0.2433 & \cellcolor{light-yellow}338.4 \\
& \texttt{qwen3:1.7b} & 0.0000 & \cellcolor{light-yellow}328.0 \\
& \texttt{qwen3:1.7b $\star$} & 0.0000 & \cellcolor{light-yellow}308.1 \\
\bottomrule
\end{tabular}\end{adjustbox}
\vspace{2mm}
\noindent\rule{\textwidth}{0.4pt}\\
\noindent $^\dagger$\textit{Effective parameter count (see Table~\ref{tab:model-overview}).}
\end{table}

\subsection{Unconstrained vs. Constrained Performance Comparison}
\label{ss:unconstrainedVSConstrained}

Surprisingly, unconstrained classification does not uniformly underperform constrained classification as hypothesized. Several models achieve comparable or better performance in the unconstrained setting: \textit{cogito:3b} improves from 0.7338 to 0.9163, \textit{gemma4:e2b} improves from 0.6616 to 0.7681, \textit{llama3.2:3b} improves from 0.5323 to 0.7414, and \textit{gemma3:1b} improves from 0.0494 to 0.6768.

This counterintuitive finding suggests that the constrained task may actually be more difficult than anticipated, possibly due to confusion induced by the large taxonomy or challenges in parsing and matching against the provided list. In contrast, the unconstrained task allows models to leverage their pretrained knowledge of common data modeling conventions without the cognitive overhead of list matching.

The most dramatic performance reversals occur in smaller \Gls{gp} models. \textit{Gemma3:1b} jumps from 0.0494 (constrained) to 0.6768 (unconstrained), suggesting that this model possesses strong semantic understanding of \Glspl{dm} but struggles with the structured list-matching task. Similarly, \textit{llama3.2:1b} improves from 0.0418 to 0.2852, indicating that constrained selection may interfere with rather than facilitate classification for some model architectures.

However, performance degradation does occur: \textit{qwen3:4b-instruct} drops from 0.8745 (best constrained) to 0.4183, and \textit{qwen2.5:3b} drops from 0.6426 to 0.0190. These mixed patterns suggest that the relationship between constrained and unconstrained performance is model-dependent rather than task-inherent, with instruction-tuned models benefiting disproportionately from explicit taxonomy guidance.

\paragraph{Cross-Task Performance Patterns}
\label{ss:cross-task-patterns}

Cross-task consistency varies dramatically by model. Models showing consistent high performance across both tasks include \textit{qwen3:4b-instruct} (0.8/0.8) and \textit{cogito:3b} (0.7/0.8), demonstrating robust structured classification capabilities regardless of task formulation. Models showing consistent failure include \textit{phi4-mini:3.8b} (0.4/0.0).

The most inconsistent models are \textit{gemma3:1b} (0.0 constrained, 0.8 unconstrained) and \textit{llama3.2:1b} (0.1 constrained, 0.7 unconstrained), both showing strong unconstrained capabilities masked by constrained task difficulty. This suggests that evaluation methodology significantly impacts apparent model capabilities-constrained classification alone would severely underestimate these models' semantic understanding.

\subsection{Scientific Workflow Scenario Analysis}
\label{ss:scenario-analysis}

The 263 \glspl{sdm} evaluated in this study span domains that correspond directly to real scientific workflow use cases across the \gls{cc}. Table~\ref{tab:scenario-mapping} maps each subject to representative scientific workflow scenarios and indicates the relative accuracy achievable with top-performing models.

\begin{table*}[!htbp]
\centering
\caption{Mapping of \gls{sdm} subjects to representative scientific workflow scenarios across the \gls{cc}, with accuracy achievable by top-performing lightweight models (\texttt{qwen2.5-coder:3b} and \texttt{qwen3:4b-instruct})}
\label{tab:scenario-mapping}
\small
\begin{adjustbox}{max width=\textwidth,center}\begin{tabular}{p{.30\textwidth}p{.50\textwidth}c}
\toprule
\textbf{Subject} & \textbf{Scientific Workflow Scenario} & \textbf{Top Accuracy} \\
\midrule
Weather & Meteorological HPC simulation, climate forecasting pipelines & 0.85 \\
Environment & Environmental monitoring, air quality forecast workflows & 0.82 \\
Transportation & Urban traffic simulation, mobility analytics & 0.78 \\
Energy & Smart grid optimization, renewable energy forecasting & 0.80 \\
WaterQuality & Hydrological modeling, water resource management & 0.75 \\
Building/S4BLDG/ZEB & Building energy performance simulation, digital twins & 0.74 \\
UrbanMobility & Multi-modal transport planning, smart city dashboards & 0.76 \\
Agriculture & Precision agriculture, crop yield modelling & 0.81 \\
\midrule
\multicolumn{2}{l}{\textbf{Weighted average across all subjects}} & \textbf{0.80} \\
\bottomrule
\end{tabular}\end{adjustbox}
\end{table*}

This mapping reveals that the domains most relevant to scientific workflows (Weather, Environment, Energy, Transportation) are among those where lightweight \glspl{llm} achieve the highest classification accuracy, with top models reaching 0.78--0.85 across these categories. The implication for \gls{cc} practitioners is that a single lightweight model can serve as a \gls{fair}-enabling preprocessing component for diverse scientific workflow types, reducing the integration barrier for heterogeneous data sources at the edge. Conversely, subjects such as S4BLDG and GBFS, which exhibit high confusion rates in the error taxonomy analysis (Section~\ref{sss:error-taxonomy}), correspond to specialized engineering domains where domain-specific fine-tuning or supplementary taxonomies may be required to achieve acceptable \gls{fair} compliance.

\subsection{Pareto-Optimal Model Selection for the Compute Continuum}
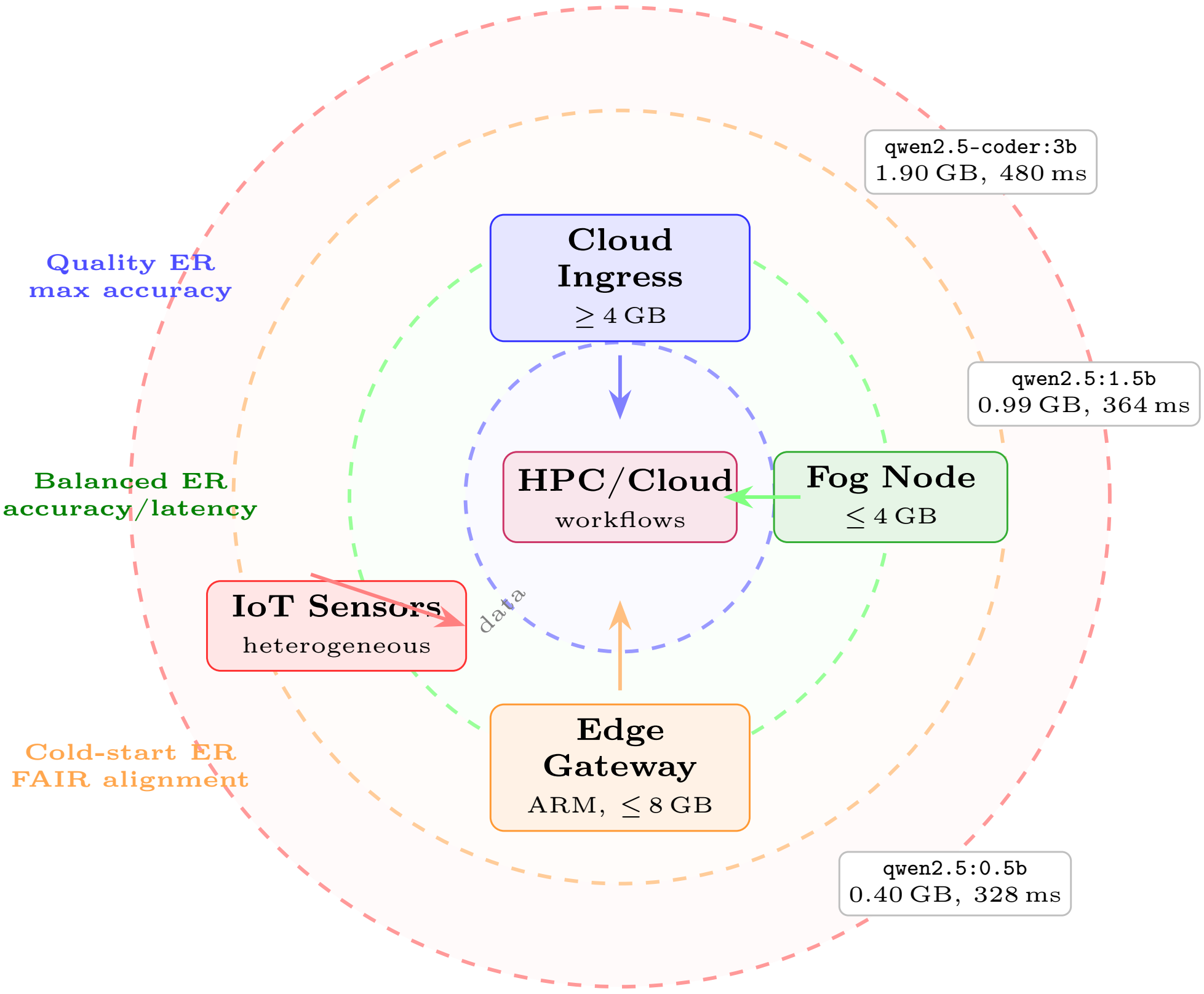
\begin{figure*}[!ht]
\centering
\resizebox{0.85\linewidth}{!}{
\begin{tikzpicture}[
    ring/.style={draw, thick, dashed},
    tierbox/.style={rectangle, rounded corners=3pt, draw=#1!80, fill=#1!10,
                    font=\scriptsize, align=center, inner sep=3pt},
    modelbox/.style={rectangle, rounded corners=2pt, draw=gray!50, fill=white,
                     font=\tiny, align=center, inner sep=2pt},
    arr/.style={->, >=Stealth, thick, draw=gray!50},
    lbl/.style={font=\tiny\bfseries, align=center},
]

\draw[ring, red!40, fill=red!2]    (0,0) circle (3.8cm);
\draw[ring, orange!40, fill=orange!2] (0,0) circle (3.0cm);
\draw[ring, green!40, fill=green!2]  (0,0) circle (2.1cm);
\draw[ring, blue!40, fill=blue!2]    (0,0) circle (1.2cm);

\node[tierbox=purple, fill=purple!10, text width=1.6cm, minimum height=0.7cm]
    at (0,0) {\textbf{HPC/Cloud}\\{\tiny workflows}};

\node[tierbox=blue, text width=1.8cm] at (0, 1.7) {\textbf{Cloud Ingress}\\{\tiny $\geq$\,4\,GB}};

\node[tierbox=green!60!black, text width=1.6cm] at (2.1, 0) {\textbf{Fog Node}\\{\tiny $\leq$\,4\,GB}};

\node[tierbox=orange, text width=1.8cm] at (0, -2.1) {\textbf{Edge Gateway}\\{\tiny ARM, $\leq$\,8\,GB}};

\node[tierbox=red, text width=1.8cm] at (-2.2, -1.0) {\textbf{IoT Sensors}\\{\tiny heterogeneous}};

\node[modelbox] at (2.8, 2.6)  {\texttt{qwen2.5-coder:3b}\\{\tiny 1.90\,GB, 480\,ms}};
\node[modelbox] at (3.6, 0.8)  {\texttt{qwen2.5:1.5b}\\{\tiny 0.99\,GB, 364\,ms}};
\node[modelbox] at (2.6, -3.0) {\texttt{qwen2.5:0.5b}\\{\tiny 0.40\,GB, 328\,ms}};

\node[lbl, blue!70] at (-3.8, 1.7) {Quality ER\\{\tiny max accuracy}};
\node[lbl, green!50!black] at (-3.8, 0) {Balanced ER\\{\tiny accuracy/latency}};
\node[lbl, orange!70] at (-3.8, -2.1) {Cold-start ER\\{\tiny FAIR alignment}};

\draw[arr, red!50]    (-2.4, -0.6) -- (-1.2, -1.0);
\draw[arr, orange!50] (0, -1.5) -- (0, -0.8);
\draw[arr, green!50]  (1.4, 0) -- (0.8, 0);
\draw[arr, blue!50]   (0, 1.1) -- (0, 0.6);

\node[font=\tiny, rotate=45, anchor=south, gray] at (-0.8, -1.0) {data};

\end{tikzpicture}
}
\caption{Compute \gls{cc} deployment map showing the role of lightweight \gls{llm}-based entity resolution at each tier. Cold-start \gls{fair} metadata alignment occurs at the edge gateway; standardized data flows inward through fog and cloud tiers into \gls{hpc} scientific workflows. Recommended models are annotated per tier based on the Pareto analysis (Section~\ref{s:results}).}
\label{fig:cc-deployment}
\end{figure*}

Figure~\ref{fig:cc-deployment} shows the role of lightweight LLM-based entity resolution at each tier of the compute continuum; the results below indicate which models are suitable for each tier.
\label{ss:pareto-analysis}

Deploying \gls{fair}-enabling entity resolution across the \gls{cc} requires navigating a multi-objective trade-off among three competing constraints: mapping accuracy (\gls{dmem}), inference latency (\gls{aid}), and memory footprint. The Pareto frontier across these three dimensions identifies the set of models for which no alternative offers strictly better performance on all axes simultaneously.

Table~\ref{tab:decision-matrix} reports the full decision matrix. Three models are Pareto-optimal:
\begin{itemize}
    \item \texttt{qwen2.5:0.5b} (0.40\,GB, 0.354 DMEM, 328\,ms) --- optimal for resource-constrained edge nodes with less than 1\,GB available memory.
    \item \texttt{qwen2.5:1.5b} (0.99\,GB, 0.483 DMEM, 364\,ms) --- optimal for the accuracy--efficiency trade-off, suitable for typical edge gateways and fog nodes.
    \item \texttt{qwen2.5-coder:3b} (1.90\,GB, 0.787 DMEM, 480\,ms) --- optimal for quality-critical deployment tiers (cloud/HPC ingress nodes) where accuracy is paramount.
\end{itemize}
All other evaluated models are dominated: they are strictly worse on at least one dimension without compensating on another. The \gls{tfidf} baseline is included as a zero-cost reference: it dominates all \gls{llm} on latency and memory, but lacks the semantic generalization needed for cold-start scenarios with no lexical overlap.

\subsection{Edge Hardware Validation on Raspberry Pi}
\label{ss:raspberry-pi}

To validate the deployment feasibility of the Pareto-optimal models on representative edge hardware, we conducted on-device measurements using a \textbf{Raspberry Pi 4 Model B} (8\,GB variant). The device is built around a Broadcom BCM2711 SoC with a quad-core ARM Cortex-A72 (ARM v8) 64-bit CPU @ 1.8\,GHz, 8\,GB LPDDR4-3200 SDRAM, and no GPU accelerator — inference runs entirely on CPU. The operating temperature range is 0--50\,\textdegree C ambient~\cite{raspberrypi4specs}. Models were deployed with Ollama v0.30.10, the release installed on the device at the time of the measurements, using the same model tags and GGUF quantization (Q4\_K\_M) as on the workstation. The runtime release differs from the workstation's (v0.13.1, Table~\ref{tab:runs}), so the latency ratios reported below reflect runtime as well as hardware differences. A stratified sample of 100 entities was classified under the constrained protocol; \texttt{total\_duration} was captured from the Ollama API for each inference.

We initially targeted \texttt{qwen2.5:1.5b} (0.99\,GB), but the experiment had to be halted after only 26 of 100 entities due to sustained thermal load. Average inference duration was 571\,s~(9.5\,min) per entity, with SoC temperatures reaching 86.7\,\textdegree C — well above the sustained operating threshold. At this rate, the full 100-entity pass would have required approximately 15.9 hours of continuous inference, posing unacceptable risk of thermal throttling and hardware stress on a fanless ARM board. This practical constraint motivated switching to the smaller \texttt{qwen2.5:0.5b} model (0.40\,GB, 0.35 DMEM), which completed all 100 entities successfully.

For \texttt{qwen2.5:0.5b}, the average inference duration across constrained classifications was 194\,s~(3.2\,min, median 198\,s, IQR 179--214\,s), an 800$\times$ increase over workstation AID (243\,ms). Prompt evaluation processed an average of 1,888 tokens at 10.1\,tok/s, while decoding generated 24 output tokens at 3.9\,tok/s. The total runtime for the 100-sample constrained pass was 5.4 hours. System temperature ranged from 70.6\,\textdegree C to 86.2\,\textdegree C under sustained load. The \texttt{qwen2.5:0.5b} model achieved 2.9$\times$ faster inference than the \texttt{qwen2.5:1.5b} partial run (194\,s vs 571\,s), with 3.3$\times$ higher prompt throughput (10.1 vs 3.1\,tok/s), demonstrating that parameter reduction yields super-linear latency improvements on memory-bound ARM hardware.

Classification accuracy on the subset was consistent with workstation results, confirming that model behaviour is preserved across hardware platforms. These results confirm that even the smallest Pareto-optimal model identified in this study is deployable on ARM-based edge hardware, validating the workstation-inferred trade-off analysis and extending its applicability to real \gls{cc} deployment scenarios. The absolute latency (3.2\,min rather than milliseconds) places the current generation of CPU-only edge LLM deployment firmly within the \textit{cold-start device onboarding} regime described in Section~\ref{sss:inference-latency}: a low-frequency administrative task where per-entity durations of several minutes are operationally acceptable.

\subsection{Edge Hardware Validation on BeagleBone AI-64}
\label{ss:beaglebone-ai64}

To further extend the validation across heterogeneous edge architectures, we conducted on-device measurements using a \textbf{BeagleBone AI-64}~\cite{beagleboneai64specs}. The board is built around a Texas Instruments TDA4VM SoC featuring a dual-core ARM Cortex-A72 (64-bit) @ 2\,GHz, 4\,GB LPDDR4 @ 3.2\,GHz unified memory (of which \textasciitilde2.1\,GB is visible to the OS, with \textasciitilde1.0\,GB available after system overhead), 16\,GB eMMC flash, and a PowerVR Series8XE GE8430 GPU with deep-learning and vision accelerators (C7x DSP, MMA). With only \textasciitilde1.0\,GB of usable memory, the device represents the most constrained edge platform in our study, tighter than the Raspberry Pi 4 (8\,GB) and Jetson AGX Orin (64\,GB). The device runs Debian 11 (Bullseye) with kernel 5.10.168-ti-arm64-r119 and Ollama v0.30.7. While the SoC includes dedicated AI hardware, the Ollama runtime does not support these accelerators on ARM Linux; all inference executes on the dual-core Cortex-A72 CPU.

For this platform, the 3B-parameter models (1.90\,GB weight footprint) exceed the available memory budget. Even \texttt{qwen2.5-coder:1.5b} (0.99\,GB) risks OOM under peak load. We therefore evaluate only the Pareto-optimal \texttt{qwen2.5:1.5b} (0.99\,GB, 0.60 DMEM), which fits within the \textasciitilde1.0\,GB available memory. A stratified sample of 100 entities was scheduled under the constrained protocol using the same Q4\_K\_M quantization as the workstation, matching the Raspberry Pi validation methodology.

For constrained classification, the BeagleBone successfully completed 23 of the 100 scheduled entities before the Ollama runtime crashed due to sustained thermal load (temperatures reaching 76\,\textdegree C). Across the 23 successful inferences, the average duration per entity was 396\,s~(6.6\,min, median 400\,s, IQR 346--411\,s), a 1,630$\times$ increase over workstation AID (243\,ms). Prompt evaluation processed an average of 1,891 tokens at 4.9\,tok/s, while decoding generated 24 output tokens at 2.6\,tok/s. The total elapsed time for the 23 completed inferences was 2.5 hours. The BeagleBone's higher CPU clock (2.0\,GHz versus 1.8\,GHz on the Pi) yielded 1.6$\times$ faster prompt evaluation throughput (4.9 vs 3.1\,tok/s) despite having only two cores, confirming that single-thread prompt evaluation is the primary latency bottleneck on CPU-bound edge devices. System temperature ranged from 64.6\,\textdegree C at startup to 75.9\,\textdegree C at the point of Ollama failure. The runtime crash highlights a practical deployment constraint: sustained LLM inference on thermally constrained ARM boards without active cooling requires periodic restarts or workload scheduling to prevent thermal throttling and process termination.

\subsection{Edge Hardware Validation on Jetson AGX Orin}
\label{ss:jetson-orin}

To further validate deployment feasibility on GPU-accelerated edge hardware, we conducted on-device measurements using an NVIDIA Jetson AGX Orin Developer Kit (2048-core Ampere GPU with 64 Tensor Cores, 12-core ARM Cortex-A78AE CPU at 2.2\,GHz, 64\,GB unified LPDDR5 memory). This device represents the upper tier of the edge compute spectrum, where GPU acceleration is available alongside energy-efficient ARM cores. We evaluated three models on this platform: the two Pareto-optimal models previously measured on Raspberry Pi and BeagleBone (\texttt{qwen2.5:1.5b} and \texttt{qwen2.5-coder:3b}) enabling a three-way cross-platform comparison, together with the Pareto-optimal 4B model \texttt{gemma3:4b}, using Ollama v0.13.3 (Table~\ref{tab:runs}) and the same Q4\_K\_M quantization as the workstation. A pilot sample of 5 entities per model was classified under both constrained and unconstrained protocols, matching the Raspberry Pi and BeagleBone validation methodology.

For \texttt{qwen2.5:1.5b}, the average inference duration across constrained classifications was 8.4\,s per entity, a 68$\times$ reduction compared to the Raspberry Pi partial run (571\,s) and a 47$\times$ reduction relative to the BeagleBone AI-64 (396\,s). For \texttt{qwen2.5-coder:3b}, the average inference duration was 14.8\,s per entity. These dramatic speedups are attributable to GPU acceleration: prompt evaluation throughput increased to 388\,tok/s for \texttt{qwen2.5:1.5b} and 203\,tok/s for \texttt{qwen2.5-coder:3b}, compared to 3.1\,tok/s on the CPU-only Raspberry Pi.

For \texttt{gemma3:4b}, the average inference duration across constrained classifications was 15.4\,s per entity, representing an approximate 25$\times$ increase over workstation-inferred \gls{aid} (626\,ms). Prompt evaluation processed 1{,}965 tokens at 240\,tok/s using GPU acceleration, while decoding generated the 19--26 output tokens at 6.3\,tok/s. GPU utilization reached 99\% during inference, confirming effective hardware acceleration.

Classification accuracy on the subset was consistent with workstation results for all three models, confirming that model behavior is preserved across GPU-accelerated edge hardware.

These results demonstrate that GPU-accelerated edge devices such as the Jetson AGX Orin can run the same Pareto-optimal models identified on CPU-only hardware at 47--68$\times$ lower latency, and can additionally support 4B-parameter models at latencies of 15\,s. The Jetson thus bridges the gap between workstation (sub-second) and CPU-only edge devices (3--10\,min for 0.5--1.5B models), confirming that GPU-accelerated edge nodes can serve as the primary \gls{llm}-based \gls{er} tier for the \gls{cc}.

\subsection{Cross-Platform Edge Hardware Comparison}
\label{ss:edge-hardware-comparison}

Table~\ref{tab:edge-device-comparison} summarises the three edge platforms evaluated in this study. The devices span the edge compute spectrum from CPU-only ARM single-board computers (Raspberry Pi 4) through GPU-accelerated mid-range embedded platforms (BeagleBone AI-64) to high-end GPU-accelerated edge modules (Jetson AGX Orin). This diversity enables practitioners to select the appropriate deployment tier based on their accuracy, latency, and memory constraints.

\begin{table}[!t]
\centering
\caption{Comparison of edge hardware platforms evaluated in this study. AID figures are per-entity averages from measured samples: 100 entities (Raspberry Pi), 23 entities (BeagleBone, before Ollama crash), and 5 entities per model (Jetson pilot). Memory figures are total system memory; available memory for model inference is lower after OS overhead.}
\label{tab:edge-device-comparison}
\small
\begin{adjustbox}{max width=\columnwidth,center}\begin{tabular}{@{}p{3.0cm}p{3.5cm}p{3.5cm}p{3.5cm}@{}}
\toprule
\textbf{Specification} & \textbf{Raspberry Pi 4 B} & \textbf{BeagleBone AI-64} & \textbf{Jetson AGX Orin} \\
\midrule
\textbf{SoC} & Broadcom BCM2711 & TI TDA4VM & NVIDIA Orin \\
\textbf{CPU} & 4$\times$ Cortex-A72 @ 1.8\,GHz & 2$\times$ Cortex-A72 @ 2.0\,GHz & 12$\times$ Cortex-A78AE @ 2.2\,GHz \\
\textbf{GPU} & None (CPU-only) & PowerVR Series8XE GE8430 & 2048-core Ampere + 64 Tensor Cores \\
\textbf{AI Accelerators} & None & C7x DSP, MMA & Deep Learning Accelerator \\
\textbf{RAM} & 8\,GB LPDDR4-3200 & 4\,GB LPDDR4-3200 & 64\,GB LPDDR5 unified \\
\textbf{Storage} & microSD & 16\,GB eMMC + microSD & 64\,GB eMMC \\
\textbf{TDP} & $\sim$7.5\,W & $\sim$10--15\,W & 15--60\,W \\
\textbf{OS} & Debian Bookworm (aarch64) & Debian 11 Bullseye (aarch64) & Ubuntu (aarch64) \\
\textbf{Target models} & \texttt{qwen2.5:0.5b}, \texttt{qwen2.5:1.5b} & \texttt{qwen2.5:1.5b} & \texttt{qwen2.5:1.5b}, \texttt{qwen2.5-coder:3b}, \texttt{gemma3:4b} \\
\midrule
\multicolumn{4}{@{}l}{\textbf{Measured AID (constrained)}} \\
\multicolumn{1}{@{}l}{\quad \texttt{qwen2.5:0.5b}} & 194\,s & --- & --- \\
\multicolumn{1}{@{}l}{\quad \texttt{qwen2.5:1.5b}} & 571\,s$^\ddagger$ & 396\,s & 8.4\,s \\
\multicolumn{1}{@{}l}{\quad \texttt{qwen2.5-coder:3b}} & --- & --- & 14.8\,s \\
\multicolumn{1}{@{}l}{\quad \texttt{gemma3:4b}} & --- & --- & 15.4\,s \\
\midrule
\multicolumn{4}{@{}l}{\textbf{Measured AID (unconstrained)}} \\
\multicolumn{1}{@{}l}{\quad \texttt{qwen2.5:1.5b}} & --- & --- & 4.7\,s \\
\multicolumn{1}{@{}l}{\quad \texttt{qwen2.5-coder:3b}} & --- & --- & 7.6\,s \\
\multicolumn{1}{@{}l}{\quad \texttt{gemma3:4b}} & --- & --- & 9.3\,s \\
\midrule
\textbf{Measured peak RAM (model only)} & 1.15--2.30\,GB & 0.99\,GB & 0.99--3.30\,GB \\
\bottomrule
\end{tabular}\end{adjustbox}
\end{table}

{\footnotesize $^\ddagger$ Partial result: 26 of 100 entities completed before experiment was halted due to thermal constraints (SoC reached 86.7\,\textdegree C).}

The Raspberry Pi 4 serves as the CPU-only baseline, demonstrating that even inexpensive commodity ARM hardware can run the Pareto-optimal models at the cost of minutes-latency per entity. The \texttt{qwen2.5:0.5b} model completed 100 entities in 5.4 hours (194\,s/entity), while the larger \texttt{qwen2.5:1.5b} had to be halted after 26 entities due to thermal saturation (86.7\,\textdegree C), motivating the use of smaller models on thermally constrained fanless boards. The BeagleBone AI-64, despite having the tightest memory budget (only \textasciitilde1.0\,GB available), achieved 1.6$\times$ faster prompt evaluation than the Pi due to its higher CPU clock, confirming that single-thread CPU performance is the primary latency bottleneck on CPU-bound edge devices. However, its on-chip AI accelerators (C7x DSP, MMA) were not utilizable by the Ollama runtime, leaving further optimization potential unrealized. The sustained thermal load during LLM inference (temperatures reaching 76\,\textdegree C) also caused the Ollama runtime to crash after 23 of 100 scheduled inferences, highlighting a practical deployment constraint for fanless ARM boards. The Jetson AGX Orin represents the upper edge tier, achieving sub-minute inference through GPU acceleration for all models tested, with \texttt{qwen2.5:1.5b} completing classification in 8.4\,s and \texttt{qwen2.5-coder:3b} in 14.8\,s. This cross-platform evaluation now enables a direct comparison across the edge compute spectrum, with the Jetson providing 23--68$\times$ latency reduction over the CPU-only \texttt{qwen2.5:0.5b} baseline while preserving classification accuracy.

\FloatBarrier

\FloatBarrier
\section{Results: Benchmark B}
\label{s:results_b}
\label{p3:s:results}
This section reports the results of Benchmark~B (Section~\ref{ss:snapshots}) for the 25 models of Table~\ref{p3:tab:ollama_models}, under the constrained protocol (Section~\ref{p3:ss:constrained_entity_matching}), the unconstrained protocol (Section~\ref{p3:ss:unconstrained_entity_matching}) and their comparison (Section~\ref{p3:ss:ablation_study}). Each entity was submitted once to each model; all metrics are computed over the 228 entities as defined in Section~\ref{ss:metrics}.

\subsection{Constrained selection}
\label{p3:ss:constrained_entity_matching}
\begin{figure*}[t]
    \centering
    \includegraphics[width=\textwidth]{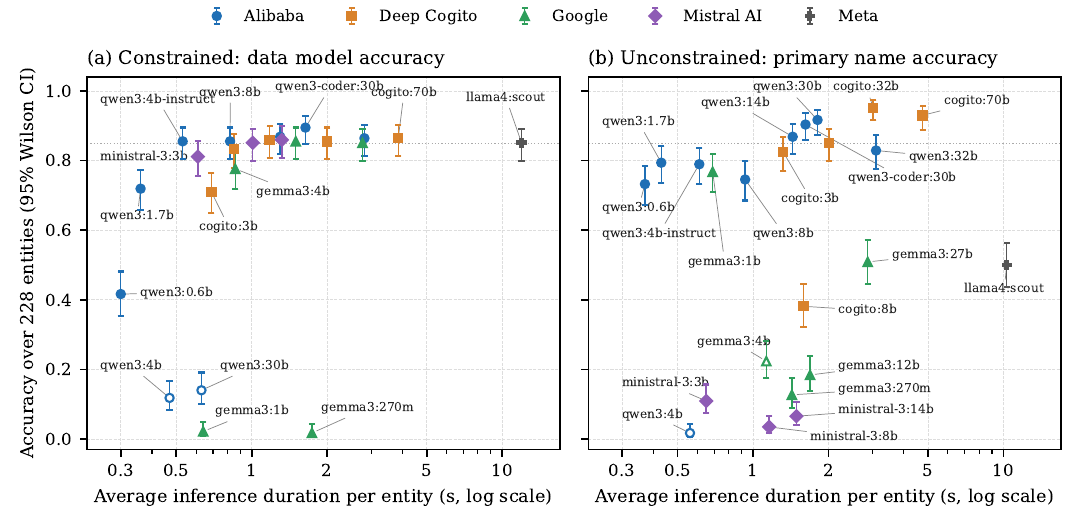}
    \vspace{-.7cm}
    \caption{Accuracy (with 95\% Wilson intervals, $N=228$) versus average inference duration (log scale) for (a) \gls{dm} identification in the constrained protocol and (b) primary \gls{dm} name generation in the unconstrained protocol. Hollow markers denote models with incomplete valid output (invalid responses counted as errors); gpt-oss models (no valid output) are not shown. The dotted line marks 85\% accuracy.}
    \label{p3:fig:acc_vs_aid}
    \vspace{-.25cm}
\end{figure*}

Table~\ref{p3:tab:result_constrained} reports the results of the constrained protocol. For each model, it lists the number of valid responses, \gls{aid}, accuracy and \textit{F1@1} for subject and \gls{dm}, and the average accuracy. Figure~\ref{p3:fig:acc_vs_aid}(a) plots \gls{dm} accuracy with 95\% confidence intervals against \gls{aid}.

\ifdefined\StartTableHeader
\else
\newtoggle{inTableHeader}
\toggletrue{inTableHeader}
\providecommand*{\StartTableHeader}{\global\toggletrue{inTableHeader}}%
\providecommand*{\EndTableHeader}{\global\togglefalse{inTableHeader}}%

\let\OldTabular\tabular%
\let\OldEndTabular\endtabular%
\newenvironment{hmtabular}{\StartTableHeader\OldTabular}{\OldEndTabular\StartTableHeader}%

\providecommand*{\MinNumber}{0.0}%
\providecommand*{\MidNumber}{0.75} %
\providecommand*{\MaxNumber}{1.0}%
\providecommand{\ApplyGradient}[1]{%
  \iftoggle{inTableHeader}{#1}{
    \ifdim #1 pt > \MidNumber pt
        \pgfmathsetmacro{\PercentColor}{max(min(100.0*(#1 - \MidNumber)/(\MaxNumber-\MidNumber),100.0),0.00)} %
        \hspace{-0.33em}\colorbox{Green!\PercentColor!Yellow}{#1}
    \else
        \pgfmathsetmacro{\PercentColor}{max(min(100.0*(\MidNumber - #1)/(\MidNumber-\MinNumber),100.0),0.00)} %
        \hspace{-0.33em}\colorbox{RedOrange!\PercentColor!Yellow}{#1}
    \fi
  }}


\providecommand*{\MinAIDNumber}{0.0}%
\providecommand*{\MidAIDNumber}{0.1} %
\providecommand*{\MaxAIDNumber}{1.0}%
\providecommand*{\MaxAIDFullNumber}{12.0}
\providecommand{\ApplyAIDGradient}[1]{%
  \iftoggle{inTableHeader}{#1}{
        \ifthenelse{\lengthtest{#1 pt = 0 pt}}{\hspace{-0.33em}{--}}{
            \pgfmathsetmacro{\AIDRatio}{#1/\MaxAIDFullNumber}
            \ifdim \AIDRatio pt > \MidAIDNumber pt
                \pgfmathsetmacro{\PercentAIDColor}{max(min(100.0*(\AIDRatio - \MidAIDNumber)/(\MaxAIDNumber-\MidAIDNumber),100.0),0.00)} %
                \hspace{-0.33em}\colorbox{RedOrange!\PercentAIDColor!Yellow}{#1}
            \else
                \pgfmathsetmacro{\PercentAIDColor}{max(min(100.0*(\MidAIDNumber - \AIDRatio)/(\MidAIDNumber-\MinAIDNumber),100.0),0.00)} %
                \hspace{-0.33em}\colorbox{Green!\PercentAIDColor!Yellow}{#1}
            \fi
        }
  }}

\providecommand*{\MinVJNumber}{0.0}%
\providecommand*{\MidVJNumber}{0.9} %
\providecommand*{\MaxVJNumber}{1.0}%
\providecommand*{\MaxVJFullNumber}{228.0}
\providecommand{\ApplyVJGradient}[1]{%
  \iftoggle{inTableHeader}{#1}{
            \pgfmathsetmacro{\VJRatio}{#1/\MaxVJFullNumber}
            \ifdim \VJRatio pt > \MidVJNumber pt
                \pgfmathsetmacro{\PercentVJColor}{max(min(100.0*(\VJRatio - \MidVJNumber)/(\MaxVJNumber-\MidVJNumber),100.0),0.00)} %
                \hspace{-0.33em}\colorbox{Green!\PercentVJColor!Yellow}{#1}
            \else
                \pgfmathsetmacro{\PercentVJColor}{max(min(100.0*(\MidVJNumber - \VJRatio)/(\MidVJNumber-\MinVJNumber),100.0),0.00)} %
                \hspace{-0.33em}\colorbox{RedOrange!\PercentVJColor!Yellow}{#1} 
            \fi
  }}

\newcolumntype{R}{>{\collectcell\ApplyGradient}c<{\endcollectcell}}
\newcolumntype{A}{>{\collectcell\ApplyAIDGradient}c<{\endcollectcell}}
\newcolumntype{J}{>{\collectcell\ApplyVJGradient}c<{\endcollectcell}}
\providecommand{\arraystretch}{0}
\setlength{\fboxsep}{2mm} 
\setlength{\tabcolsep}{0pt}
\fi

\begin{table*}[t!]
\centering
\footnotesize
\caption{Constrained protocol: identification of subject and \gls{dm} by selection from the catalogue of 216 subject/\gls{dm} pairs ($N=228$ entities). Accuracy is computed over all 228 entities, counting invalid outputs and \texttt{NA} answers as errors; \textit{F1} combines $P@1$ (correct over answered entities) and $R@1$ (correct over all entities), see Section~\ref{p3:ss:evaluation_metrics}.}
\label{p3:tab:result_constrained}
\resizebox{\textwidth}{!}{\begin{hmtabular}{@{}p{2cm}p{3cm}p{1.5cm}|J|A|RR|RR|R@{}}
\toprule
& & & & & \multicolumn{2}{c}{\textbf{Subject}} & \multicolumn{2}{c}{\textbf{Data Model}} & \\
\textbf{Family} & \textbf{Model} & \textbf{Params} & \textbf{Valid \newline JSON} & \textbf{AID (s)} & \textbf{Acc.} & \textbf{F1} & \textbf{Acc.} & \textbf{F1} & \textbf{Avg. Acc.} \EndTableHeader\\
\midrule
\multirow{9}{*}{\textit{Alibaba}}
& qwen3:32b & 32B & 228 & 2.82 & 0.8640 & 0.8814 & 0.8640 & 0.8814 & 0.8640 \\
& qwen3-coder:30b & 30B\textsuperscript{\ddag} & 228 & 1.64 & 0.9035 & 0.9055 & 0.8947 & 0.8987 & 0.8991 \\
& qwen3:30b\textsuperscript{\dag} & 30B\textsuperscript{\ddag} & 49 & 0.63 & 0.1404 & 0.2462 & 0.1404 & 0.2462 & 0.1404 \\
& qwen3:14b & 14B & 228 & 1.30 & 0.8684 & 0.8761 & 0.8684 & 0.8761 & 0.8684 \\
& qwen3:8b & 8B & 228 & 0.82 & 0.8684 & 0.8684 & 0.8553 & 0.8553 & 0.8619 \\
& qwen3:4b-instruct & 4B & 228 & 0.53 & 0.8377 & 0.8377 & 0.8553 & 0.8553 & 0.8465 \\
& qwen3:4b\textsuperscript{\dag} & 4B & 27 & 0.47 & 0.1184 & 0.2118 & 0.1184 & 0.2118 & 0.1184 \\
& qwen3:1.7b & 1.7B & 228 & 0.36 & 0.7281 & 0.7812 & 0.7193 & 0.7506 & 0.7237 \\
& qwen3:0.6b & 0.6B & 228 & 0.30 & 0.3070 & 0.3922 & 0.4167 & 0.4798 & 0.3619 \\
\midrule
\multirow{5}{*}{\textit{Deep Cogito}}
& cogito:70b & 70B & 228 & 3.85 & 0.8728 & 0.8805 & 0.8640 & 0.8717 & 0.8684 \\
& cogito:32b & 32B & 228 & 2.00 & 0.8684 & 0.8703 & 0.8553 & 0.8571 & 0.8619 \\
& cogito:14b & 14B & 228 & 1.18 & 0.8640 & 0.8640 & 0.8596 & 0.8596 & 0.8618 \\
& cogito:8b & 8B & 228 & 0.85 & 0.7939 & 0.7939 & 0.8333 & 0.8352 & 0.8136 \\
& cogito:3b & 3B & 228 & 0.69 & 0.6053 & 0.6525 & 0.7105 & 0.7216 & 0.6579 \\
\midrule
\multirow{5}{*}{\textit{Google}}
& gemma3:27b & 27B & 228 & 2.77 & 0.8640 & 0.8640 & 0.8509 & 0.8509 & 0.8575 \\
& gemma3:12b & 12B & 228 & 1.50 & 0.8465 & 0.8465 & 0.8553 & 0.8590 & 0.8509 \\
& gemma3:4b & 4B & 228 & 0.86 & 0.7281 & 0.7345 & 0.7763 & 0.7815 & 0.7522 \\
& gemma3:1b & 1B & 228 & 0.64 & 0.0439 & 0.0442 & 0.0219 & 0.0219 & 0.0329 \\
& gemma3:270m & 270M & 228 & 1.74 & 0.0307 & 0.0317 & 0.0175 & 0.0181 & 0.0241 \\
\midrule
\multirow{3}{*}{\textit{Mistral AI}}
& ministral-3:14b & 14B & 228 & 1.32 & 0.8596 & 0.8634 & 0.8596 & 0.8692 & 0.8596 \\
& ministral-3:8b & 8B & 228 & 1.01 & 0.8509 & 0.8565 & 0.8509 & 0.8565 & 0.8509 \\
& ministral-3:3b & 3B & 228 & 0.61 & 0.7588 & 0.7604 & 0.8114 & 0.8259 & 0.7851 \\
\midrule
\textit{Meta} & llama4:scout & 109B\textsuperscript{\ddag} & 228 & 11.97 & 0.8640 & 0.8678 & 0.8509 & 0.8546 & 0.8575 \\
\midrule
\textit{OpenAI} 
& gpt-oss:120b & 117B\textsuperscript{\ddag} & 0 & 0 & 0.0000 & 0.0000 & 0.0000 & 0.0000 & 0.0000 \\
& gpt-oss:20b & 21B\textsuperscript{\ddag} & 0 & 0 & 0.0000 & 0.0000 & 0.0000 & 0.0000 & 0.0000 \\
\bottomrule
\end{hmtabular}}
\vspace{2mm}

\footnotesize
Valid JSON = number of parseable responses with the required fields (out of 228). \gls{aid} = average inference duration per entity. Avg.~Acc. = mean of subject and \gls{dm} accuracy.\\
\textsuperscript{\dag}Incomplete valid output; accuracy over valid responses only would be 0.6531 (32/49) for qwen3:30b and 1.0000 (27/27) for qwen3:4b. \textsuperscript{\ddag}\gls{moe} model: total parameters shown; active parameters are listed in Table~\ref{p3:tab:ollama_models}.\\
\vspace{-.4cm}
\end{table*}

\paragraph{Output validity}
\label{p3:sss:ca_valid_output_JSON_string}
Twenty-one of the 25 models returned a valid JSON response for all 228 entities. The exceptions are qwen3:30b (49 valid responses), qwen3:4b (27) and both gpt-oss models (none). These failures are unlikely to reflect a lack of capacity: qwen3:4b-instruct, which has the same size as qwen3:4b, returned 228 valid responses, and qwen3:30b produced valid output for all entities in the unconstrained protocol (Section~\ref{p3:ss:unconstrained_entity_matching}). They are more plausibly caused by the interaction between the output conventions of these releases (e.g., explicit reasoning content or additional text around the JSON object) and the parsing rules of the pipeline, possibly combined with the long constrained prompt. 
Gpt-oss produced no JSON because of 2 concrete symptoms visible in the raw responses: first, every non-empty response was prose of internal reasoning ("We need to analyze the provided data entity...") instead of the requested JSON, meaning the model's hidden chain-of-thought leaked out and the actual answer block was never emitted; second, responses ended mid-answer with a mangled fragment such as \textit{": "WasteContainer"}, where the model hit its end-of-thought delimiter before producing the structured output, with \textit{done\_reason} reported as "stop" (not "length"), ruling out token caps. 

We therefore report their results for completeness, with invalid responses counted as errors, but we do not draw conclusions about their suitability for \gls{dmi}. Conversely, syntactic validity does not imply semantic competence: gemma3:1b and gemma3:270m returned valid JSON for every entity but identified the correct \gls{dm} for only about 2\% of them.

\paragraph{Identification accuracy}
\label{p3:sss:ca_overall_performance_trends}
Qwen3-coder:30b achieved the highest accuracy for both subject (90.4\%) and \gls{dm} (89.5\%, 95\% CI 84.8--92.8\%). Twelve further models identified the correct \gls{dm} for at least 85\% of the entities: qwen3:32b, qwen3:14b, qwen3:8b, qwen3:4b-instruct, cogito:70b, cogito:32b, cogito:14b, gemma3:27b, gemma3:12b, ministral-3:14b, ministral-3:8b and llama4:scout, with \gls{dm} accuracies between 85.1\% and 86.8\%. The confidence interval of qwen3-coder:30b overlaps with those of all these models; at the size of the benchmark, the thirteen models form a single top group whose ranking should not be over-interpreted. A second group, between 71\% and 84\%, includes cogito:8b (83.3\%), ministral-3:3b (81.1\%), gemma3:4b (77.6\%), qwen3:1.7b (71.9\%) and cogito:3b (71.1\%). Qwen3:0.6b reached 41.7\%, while gemma3:1b and gemma3:270m failed almost completely (2.2\% and 1.8\%). The failure of gemma3:1b is specific to this protocol: the same model reached 76.8\% in the unconstrained protocol, which suggests difficulties with selection from a long candidate list rather than a lack of knowledge of the \glspl{dm}. It is important to highlight that the prompt with the full catalogue fitted in the configured context window even for the smallest models.

For seven models (qwen3:4b-instruct, qwen3:0.6b, cogito:8b, cogito:3b, gemma3:12b, gemma3:4b and ministral-3:3b), \gls{dm} accuracy exceeds subject accuracy, i.e., some entities received the correct \gls{dm} name but the wrong subject. This is partly consistent with the ambiguities described in Section~\ref{p3:sss:benchmark_dataset}, particularly the overlap among building-related subjects. However,
  the error analysis indicates that the discrepancy also reflects frequent confusion between closely related mobility subjects, such as \textit{UrbanMobility} and
  \textit{Transportation}, and failures to comply with the constrained subject taxonomy. Shared data-model names account for only a small fraction of these cases.

Table~\ref{p3:tab:joint_accuracy} reports joint accuracy for the seven models whose data-model accuracy exceeds subject accuracy. Joint accuracy requires that both the
  subject and the data-model name are correctly identified.

\begin{table}[t]
\centering
\caption{Joint accuracy for models whose data-model accuracy exceeds subject accuracy. Joint accuracy requires both labels to be correct.}
\label{p3:tab:joint_accuracy}
\footnotesize
\renewcommand{\arraystretch}{1}
\begin{adjustbox}{max width=\columnwidth,center}\begin{tabular}{p{.3\linewidth}p{.3\linewidth}p{.2\linewidth}p{.2\linewidth}}
\hline
\textbf{Model} & \textbf{Subject} & \textbf{Data model} & \textbf{Joint} \\
& \textbf{accuracy} & \textbf{accuracy} & \textbf{accuracy} \\
\hline
qwen3:4b-instruct & 84.0\% & 86.0\% & 83.8\% \\
qwen3:0.6b         & 30.7\% & 51.8\% & 20.6\% \\
cogito:8b          & 79.4\% & 83.3\% & 79.4\% \\
cogito:3b          & 60.5\% & 71.1\% & 59.6\% \\
gemma3:12b         & 84.6\% & 85.5\% & 83.8\% \\
gemma3:4b          & 72.8\% & 77.6\% & 71.1\% \\
ministral-3:3b     & 75.9\% & 81.1\% & 74.6\% \\
\hline
\end{tabular}\end{adjustbox}
\end{table}

Across the seven models, 121 predictions identified the correct data-model name but assigned an incorrect subject. The most frequent subject confusions were
\textit{UrbanMobility}$\rightarrow$\textit{Transportation} (23 cases), \textit{GBFS}$\rightarrow$\textit{Transportation} (6 cases), \textit{S4BLDG}$\rightarrow$
\textit{ZEB} (5 cases), \textit{ZEB}$\rightarrow$\textit{S4BLDG} (3 cases), and \textit{Building}$\rightarrow$\textit{S4BLDG} (3 cases). These results support the
presence of ambiguity among related mobility and building subjects.

Only eight of the 121 cases involved a data-model name shared across subjects. Moreover, 70 incorrect-subject predictions were not valid subject labels, but rather
invalid taxonomy outputs or data-model-like labels. Therefore, the difference between subject and data-model accuracy reflects both confusion among semantically
related subjects and failures to comply with the constrained subject taxonomy, rather than shared data-model names alone.

\paragraph{Precision, coverage and abstention}
\label{p3:sss:ca_F1_score_analysis}
Because the \textit{F1@1} score exceeds accuracy only when a model abstains (Section~\ref{p3:ss:evaluation_metrics}), the gaps in Table~\ref{p3:tab:result_constrained} reveal abstention behaviour. All models with complete valid output answered at least 96\% of the entities at the \gls{dm} level, except qwen3:1.7b (91.7\%), gemma3:270m (93.9\%) and qwen3:0.6b (73.7\%); abstention was more frequent for the subject, reaching 13.6\% for qwen3:1.7b, 14.5\% for cogito:3b and 43.4\% for qwen3:0.6b. For the top-group models, 85--90\% of the answered entities were correct. In the constrained protocol, the residual errors of the best models are therefore mostly wrong selections rather than abstentions, a pattern that is reversed in the unconstrained protocol (Section~\ref{p3:sss:ua_overall_performance_trends}).

\paragraph{Model size and architecture}
\label{p3:sss:ca_parameter_scaling_effects}
Within families, accuracy saturates at moderate sizes. The dense Qwen3 models between 8B and 32B reached 85.5--86.8\% \gls{dm} accuracy, the Cogito models between 14B and 70B 85.5--86.4\%, gemma3:12b and gemma3:27b 85.5\% and 85.1\%, and ministral-3:8b and ministral-3:14b 85.1\% and 86.0\%. Below this range, the effect of size depends on the family: qwen3:4b-instruct still reached 85.5\%, ministral-3:3b 81.1\% and gemma3:4b 77.6\%, whereas models with 1B parameters or fewer were unreliable. Total parameter counts are an imperfect proxy for computational cost: qwen3-coder:30b, the most accurate model, is a \gls{moe} model that activates about 3.3B parameters per token, whereas llama4:scout activates 17B of 109B parameters. Moreover, the benchmark does not isolate the effect of code specialization, because the only non-code counterpart with the same architecture (qwen3:30b) returned incomplete valid output, and the Cogito models do not form a controlled scaling series since they derive from two different base families.

\paragraph{Inference duration}
\label{p3:sss:ca_inference_efficiency_analysis}
\gls{aid} ranged from 0.30\,s (qwen3:0.6b) to 11.97\,s (llama4:scout). Among the top-group models, qwen3:4b-instruct (0.53\,s) and qwen3:8b (0.82\,s) required less than one second per entity; ministral-3:8b (1.01\,s), cogito:14b (1.18\,s), qwen3:14b (1.30\,s), ministral-3:14b (1.32\,s), gemma3:12b (1.50\,s) and qwen3-coder:30b (1.64\,s) required between one and two seconds; cogito:32b (2.00\,s), gemma3:27b (2.77\,s), qwen3:32b (2.82\,s) and cogito:70b (3.85\,s) were slower. Thanks to its sparse activation, qwen3-coder:30b was faster than the dense qwen3:32b at comparable or higher accuracy. The latency of llama4:scout is consistent with partial offloading of its weights to system memory (Section~\ref{p3:ss:experimental_setup}). Input and output token counts were logged for every valid response. On average, models processed between 1,480 and 2,170 input tokens and generated between 21.9 and 24.9 output tokens per entity. These input-token counts are not directly comparable across model families because each model uses a different tokenizer; however, the output lengths are sufficiently similar to rule out generated-token count as the primary explanation for the observed latency differences. In particular, gemma3:270m generated an average of 24.2 output tokens per entity, compared with 23.9 for gemma3:1b, despite requiring 1.74\,s rather than 0.64\,s. Therefore, the slower performance of gemma3:270m cannot be attributed to longer outputs and likely reflects runtime or deployment overhead not captured by the model parameter count alone.

\subsection{Unconstrained generation}
\label{p3:ss:unconstrained_entity_matching}
Table~\ref{p3:tab:unconstrained_results} reports the results of the unconstrained protocol, including accuracy, coverage and \textit{F1@1} for the primary \gls{dm} name, and the hit rate of the three alternative names. Figure~\ref{p3:fig:acc_vs_aid}(b) plots accuracy against \gls{aid}.

\ifdefined\StartTableHeader
\else
\newtoggle{inTableHeader}
\toggletrue{inTableHeader}
\providecommand*{\StartTableHeader}{\global\toggletrue{inTableHeader}}%
\providecommand*{\EndTableHeader}{\global\togglefalse{inTableHeader}}%

\let\OldTabular\tabular%
\let\OldEndTabular\endtabular%
\newenvironment{hmtabular}{\StartTableHeader\OldTabular}{\OldEndTabular\StartTableHeader}%

\providecommand*{\MinNumber}{0.0}%
\providecommand*{\MidNumber}{0.75} %
\providecommand*{\MaxNumber}{1.0}%
\providecommand{\ApplyGradient}[1]{%
  \iftoggle{inTableHeader}{#1}{
    \ifdim #1 pt > \MidNumber pt
        \pgfmathsetmacro{\PercentColor}{max(min(100.0*(#1 - \MidNumber)/(\MaxNumber-\MidNumber),100.0),0.00)} %
        \hspace{-0.33em}\colorbox{Green!\PercentColor!Yellow}{#1}
    \else
        \pgfmathsetmacro{\PercentColor}{max(min(100.0*(\MidNumber - #1)/(\MidNumber-\MinNumber),100.0),0.00)} %
        \hspace{-0.33em}\colorbox{RedOrange!\PercentColor!Yellow}{#1}
    \fi
  }}

\providecommand*{\MinAIDNumber}{0.0}%
\providecommand*{\MidAIDNumber}{0.1} %
\providecommand*{\MaxAIDNumber}{1.0}%
\providecommand*{\MaxAIDFullNumber}{12.0}
\providecommand{\ApplyAIDGradient}[1]{%
  \iftoggle{inTableHeader}{#1}{
        \ifthenelse{\lengthtest{#1 pt = 0 pt}}{\hspace{-0.33em}{--}}{
            \pgfmathsetmacro{\AIDRatio}{#1/\MaxAIDFullNumber}
            \ifdim \AIDRatio pt > \MidAIDNumber pt
                \pgfmathsetmacro{\PercentAIDColor}{max(min(100.0*(\AIDRatio - \MidAIDNumber)/(\MaxAIDNumber-\MidAIDNumber),100.0),0.00)} %
                \hspace{-0.33em}\colorbox{RedOrange!\PercentAIDColor!Yellow}{#1}
            \else
                \pgfmathsetmacro{\PercentAIDColor}{max(min(100.0*(\MidAIDNumber - \AIDRatio)/(\MidAIDNumber-\MinAIDNumber),100.0),0.00)} %
                \hspace{-0.33em}\colorbox{Green!\PercentAIDColor!Yellow}{#1}
            \fi
        }
  }}

\providecommand*{\MinVJNumber}{0.0}%
\providecommand*{\MidVJNumber}{0.9} %
\providecommand*{\MaxVJNumber}{1.0}%
\providecommand*{\MaxVJFullNumber}{228.0}
\providecommand{\ApplyVJGradient}[1]{%
  \iftoggle{inTableHeader}{#1}{
            \pgfmathsetmacro{\VJRatio}{#1/\MaxVJFullNumber}
            \ifdim \VJRatio pt > \MidVJNumber pt
                \pgfmathsetmacro{\PercentVJColor}{max(min(100.0*(\VJRatio - \MidVJNumber)/(\MaxVJNumber-\MidVJNumber),100.0),0.00)} %
                \hspace{-0.33em}\colorbox{Green!\PercentVJColor!Yellow}{#1}
            \else
                \pgfmathsetmacro{\PercentVJColor}{max(min(100.0*(\MidVJNumber - \VJRatio)/(\MidVJNumber-\MinVJNumber),100.0),0.00)} %
                \hspace{-0.33em}\colorbox{RedOrange!\PercentVJColor!Yellow}{#1} 
            \fi
  }}

\newcolumntype{R}{>{\collectcell\ApplyGradient}c<{\endcollectcell}}
\newcolumntype{A}{>{\collectcell\ApplyAIDGradient}c<{\endcollectcell}}
\newcolumntype{J}{>{\collectcell\ApplyVJGradient}c<{\endcollectcell}}
\providecommand{\arraystretch}{0}
\setlength{\fboxsep}{2mm} 
\setlength{\tabcolsep}{0pt}
\fi

\providecommand*{\MinSynNumber}{0.0}%
\providecommand*{\MidSynNumber}{0.14} %
\providecommand*{\MaxSynNumber}{1.0}%
\providecommand{\ApplySynGradient}[1]{%
  \iftoggle{inTableHeader}{#1}{
    \ifdim #1 pt > \MidSynNumber pt
        \pgfmathsetmacro{\PercentSynColor}{max(min(100.0*(#1 - \MidSynNumber)/(\MaxSynNumber-\MidSynNumber),100.0),0.00)} %
        \hspace{-0.33em}\colorbox{Green!\PercentSynColor!Yellow}{#1}
    \else
        \pgfmathsetmacro{\PercentSynColor}{max(min(100.0*(\MidSynNumber - #1)/(\MidSynNumber-\MinSynNumber),100.0),0.00)} %
        \hspace{-0.33em}\colorbox{RedOrange!\PercentSynColor!Yellow}{#1}
    \fi
  }}
\newcolumntype{S}{>{\collectcell\ApplySynGradient}c<{\endcollectcell}}

\begin{table*}[t!]
\centering
\footnotesize
\caption{Unconstrained protocol: free generation of the \gls{dm} name and of three alternative names ($N=228$ entities). Accuracy, coverage (share of entities with a valid, non-\texttt{NA} answer) and \textit{F1} are computed over all 228 entities. Alt.~1--3 report the share of entities for which the $i$-th alternative name equals the ground-truth \gls{dm} name.}
\label{p3:tab:unconstrained_results}

\resizebox{\textwidth}{!}{\begin{hmtabular}{@{}p{2.2cm}p{2.9cm}p{1.5cm}JA|RRR|SSS@{}}
\toprule
& & & & & \multicolumn{3}{c}{\textbf{Primary \gls{dm} name}} & \multicolumn{3}{c}{\textbf{Alternative names}} \\
\textbf{Family} & \textbf{Model} & \textbf{Params} & \textbf{Valid \newline JSON} & \gls{aid} (s) & \textbf{Acc.} & \textbf{Cov.} & \textbf{F1} & \textbf{Alt.~1} & \textbf{Alt.~2} & \textbf{Alt.~3} \EndTableHeader\\
\midrule
\multirow{9}{*}{\textit{Alibaba}}
 & qwen3:32b & 32B & 228 & 3.10 & 0.8289 & 0.8333 & 0.9043 & 0.0000 & 0.0000 & 0.0000 \\
 & qwen3-coder:30b & 30B\textsuperscript{\ddag} & 228 & 1.62 & 0.9035 & 0.9211 & 0.9406 & 0.0132 & 0.0000 & 0.0044 \\
 & qwen3:30b & 30B\textsuperscript{\ddag} & 228 & 1.81 & 0.9167 & 0.9167 & 0.9565 & 0.0000 & 0.0000 & 0.0000 \\
 & qwen3:14b & 14B & 228 & 1.44 & 0.8684 & 0.8816 & 0.9231 & 0.0044 & 0.0000 & 0.0000 \\
 & qwen3:8b & 8B & 228 & 0.93 & 0.7456 & 0.7675 & 0.8437 & 0.0000 & 0.0000 & 0.0000 \\
 & qwen3:4b-instruct & 4B & 228 & 0.61 & 0.7895 & 0.8114 & 0.8717 & 0.0175 & 0.0000 & 0.0000 \\
 & qwen3:4b\textsuperscript{\dag} & 4B & 4 & 0.56 & 0.0175 & 0.0175 & 0.0345 & 0.0000 & 0.0000 & 0.0000 \\
 & qwen3:1.7b & 1.7B & 228 & 0.43 & 0.7939 & 0.8114 & 0.8765 & 0.0789 & 0.1623 & 0.0263 \\
 & qwen3:0.6b & 0.6B & 228 & 0.37 & 0.7325 & 0.7544 & 0.8350 & 0.1360 & 0.0746 & 0.0789 \\
\midrule
\multirow{5}{*}{\textit{Deep Cogito}}
 & cogito:70b & 70B & 228 & 4.76 & 0.9298 & 0.9298 & 0.9636 & 0.0000 & 0.0000 & 0.0000 \\
 & cogito:32b & 32B & 228 & 3.02 & 0.9518 & 0.9605 & 0.9709 & 0.0044 & 0.0000 & 0.0000 \\
 & cogito:14b & 14B & 228 & 2.01 & 0.8509 & 0.8553 & 0.9173 & 0.0000 & 0.0000 & 0.0000 \\
 & cogito:8b & 8B & 228 & 1.59 & 0.3816 & 0.3860 & 0.5506 & 0.0000 & 0.0000 & 0.0044 \\
 & cogito:3b & 3B & 228 & 1.32 & 0.8246 & 0.8246 & 0.9038 & 0.0219 & 0.0175 & 0.0088 \\
\midrule
\multirow{5}{*}{\textit{Google}}
 & gemma3:27b & 27B & 228 & 2.87 & 0.5088 & 0.5570 & 0.6535 & 0.0088 & 0.0044 & 0.0088 \\
 & gemma3:12b & 12B & 228 & 1.69 & 0.1842 & 0.2368 & 0.2979 & 0.0132 & 0.0044 & 0.0088 \\
 & gemma3:4b\textsuperscript{\dag} & 4B & 114 & 1.13 & 0.2237 & 0.2588 & 0.3554 & 0.0088 & 0.0000 & 0.0000 \\
 & gemma3:1b & 1B & 228 & 0.69 & 0.7675 & 0.7807 & 0.8621 & 0.0307 & 0.0439 & 0.0132 \\
 & gemma3:270m & 270M & 228 & 1.43 & 0.1272 & 0.1272 & 0.2257 & 0.0000 & 0.0000 & 0.0000 \\
\midrule
\multirow{3}{*}{\textit{Mistral AI}}
 & ministral-3:14b & 14B & 228 & 1.49 & 0.0658 & 0.1096 & 0.1186 & 0.0000 & 0.0000 & 0.0000 \\
 & ministral-3:8b & 8B & 228 & 1.16 & 0.0351 & 0.0570 & 0.0664 & 0.0044 & 0.0000 & 0.0000 \\
 & ministral-3:3b & 3B & 228 & 0.65 & 0.1096 & 0.1316 & 0.1938 & 0.0044 & 0.0000 & 0.0000 \\
\midrule
\textit{Meta} & llama4:scout & 109B\textsuperscript{\ddag} & 228 & 10.31 & 0.5000 & 0.5307 & 0.6533 & 0.0263 & 0.0044 & 0.0000 \\
\midrule
\textit{OpenAI}
& gpt-oss:120b & 117B\textsuperscript{\ddag} & 0 & 0 & 0.0000 & 0.0000 & 0.0000 & 0.0000 & 0.0000 & 0.0000 \\
& gpt-oss:20b & 21B\textsuperscript{\ddag} & 0 & 0 & 0.0000 & 0.0000 & 0.0000 & 0.0000 & 0.0000 & 0.0000 \\
\bottomrule
\end{hmtabular}}
\vspace{2mm}

\footnotesize
\textsuperscript{\dag}Incomplete valid output; over valid responses only, accuracy would be 1.0000 (4/4) for qwen3:4b and 0.4474 (51/114) for gemma3:4b. \textsuperscript{\ddag}\gls{moe} model: total parameters shown (see Table~\ref{p3:tab:ollama_models}).\\
\vspace{-.4cm}
\end{table*}

\paragraph{Output validity}
\label{p3:sss:ua_valid_output_JSON_string}
Twenty-one models returned valid output for all entities. Both gpt-oss models again produced no valid output, qwen3:4b returned only 4 valid responses and gemma3:4b 114, whereas qwen3:30b, which failed in the constrained protocol, returned 228. Validity therefore depends on the combination of model and prompt, which reinforces the interpretation of these failures as output-format issues.

\paragraph{Accuracy and abstention}
\label{p3:sss:ua_overall_performance_trends}
Six models identified the correct \gls{dm} name for at least 85\% of the entities: cogito:32b (95.2\%, 95\% CI 91.6--97.3\%), cogito:70b (93.0\%), qwen3:30b (91.7\%), qwen3-coder:30b (90.4\%), qwen3:14b (86.8\%) and cogito:14b (85.1\%). They were followed by qwen3:32b (82.9\%), cogito:3b (82.5\%), qwen3:1.7b (79.4\%), qwen3:4b-instruct (78.9\%), gemma3:1b (76.8\%), qwen3:8b (74.6\%) and qwen3:0.6b (73.3\%). Accuracy was much lower for gemma3:27b (50.9\%), llama4:scout (50.0\%), cogito:8b (38.2\%), gemma3:12b (18.4\%), gemma3:270m (12.7\%) and the Ministral~3 models (3.5--11.0\%). In this protocol, larger models within a family were not consistently better: cogito:32b outperformed cogito:70b, qwen3:30b outperformed qwen3:32b, and gemma3:1b outperformed gemma3:12b and gemma3:27b.

The coverage and \textit{F1@1} columns show that these differences are driven almost entirely by abstention. For 15 of the 21 models with complete valid output, at least 97\% of the answered entities were correct, including sub-1B models such as qwen3:0.6b (97.1\%) and gemma3:270m (all 29 answered entities). Low accuracy thus corresponds to low coverage: the Ministral~3 models answered only 5.7--13.2\% of the entities, gemma3:12b 23.7\%, cogito:8b 38.6\%, llama4:scout 53.1\% and gemma3:27b 55.7\%. The low scores of these models should therefore not be read as a lack of domain vocabulary, but as a tendency to return \texttt{NA} for the primary name. A possible trigger is the instruction to use \texttt{NA} for missing alternative names, which some models may have applied to the primary name as well. 

\iftypestripped
The combination of near-perfect precision and exact reproduction of \gls{sdm} names, including by very small models, is notable given that explicit type declarations had been removed from the inputs. It suggests that many \gls{sdm} names can be recovered from characteristic property sets or have been memorized from the public repository during pre-training (Section~\ref{p3:ss:threats}).
\else
The combination of near-perfect precision and exact reproduction of \gls{sdm} names, including by very small models, is consistent with the fact that the input entities retain the \texttt{type} attribute, from which the name can be copied, and possibly with memorization of the public repository during pre-training. The unconstrained results should therefore be interpreted as an upper bound for payloads that declare their type, not as evidence of inference from properties alone (Section~\ref{p3:ss:threats}).
\fi

\paragraph{Alternative names}
\label{p3:sss:ua_alternative_names}
The alternative names coincided with the ground-truth name for at most 16.2\% of the entities (qwen3:1.7b, second alternative), and for less than 5\% for all models except qwen3:1.7b and qwen3:0.6b. Since the alternatives are scored against the single canonical name, low values are expected by design for models that place the canonical name in the primary slot, and non-zero values mainly indicate that the canonical name was placed among the alternatives. This protocol does not assess the quality of the generated synonyms, and we draw no conclusion on synonym generation; doing so would require curated synonym sets or human assessment.

\paragraph{Inference duration}
\label{p3:sss:ua_inference_efficiency_analysis}
\gls{aid} ranged from 0.37\,s (qwen3:0.6b) to 10.31\,s (llama4:scout). Among the six models above 85\% accuracy, qwen3:14b (1.44\,s), qwen3-coder:30b (1.62\,s) and qwen3:30b (1.81\,s) were the fastest, followed by cogito:14b (2.01\,s), cogito:32b (3.02\,s) and cogito:70b (4.76\,s). Among faster models, qwen3:1.7b (0.43\,s, 79.4\%), qwen3:4b-instruct (0.61\,s, 78.9\%) and gemma3:1b (0.69\,s, 76.8\%) reached accuracies between 75\% and 80\%.

\subsection{Comparison of the two protocols}
\label{p3:ss:ablation_study}
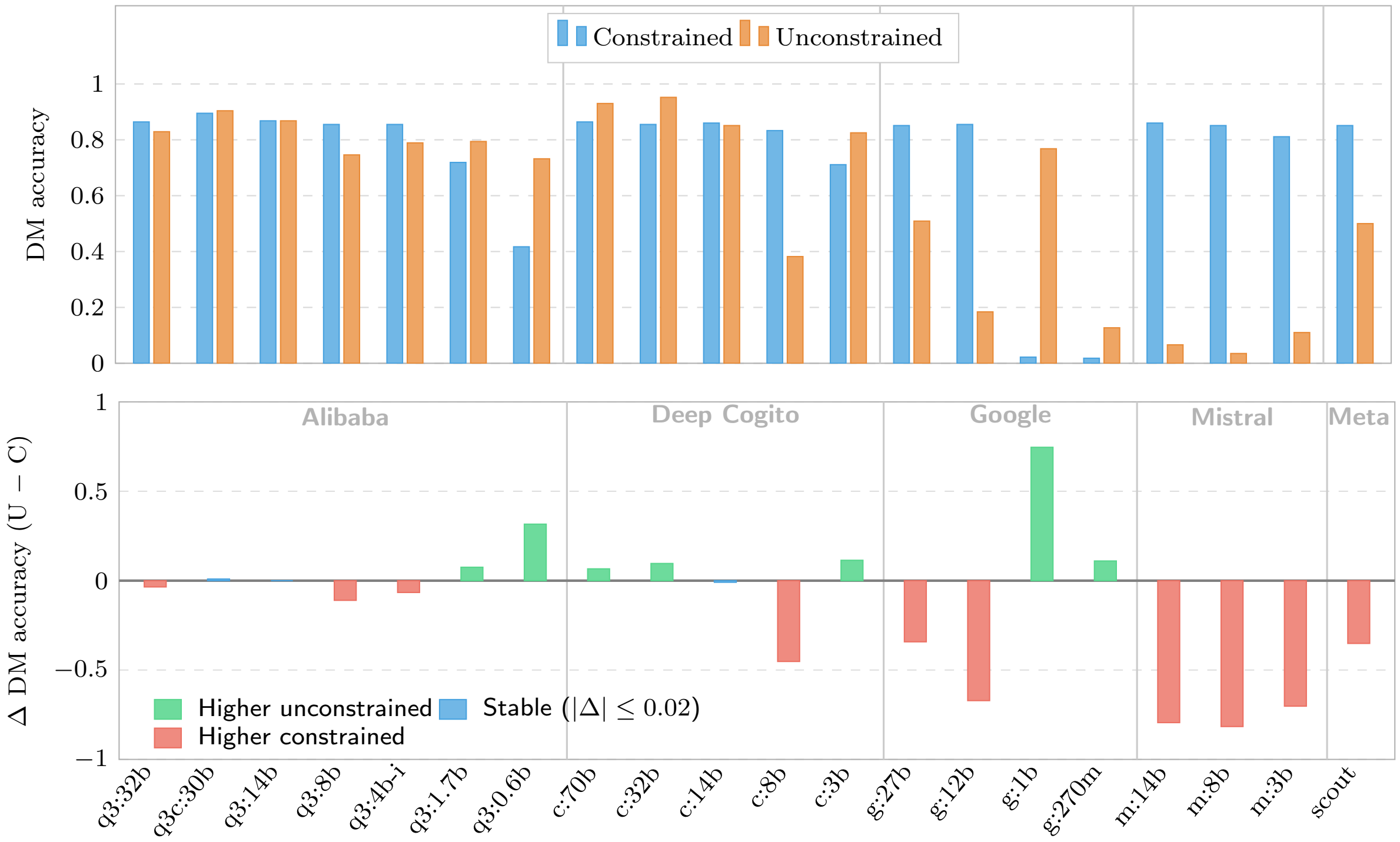
\begin{figure*}[t]
\centering
\definecolor{iotblue}{RGB}{52, 152, 219}
\definecolor{llmgreen}{RGB}{46, 204, 113}
\definecolor{conflictred}{RGB}{231, 76, 60}
\definecolor{standardorange}{RGB}{230, 126, 34}
\begin{tikzpicture}
\begin{axis}[
    width=\textwidth, height=5.6cm,
    ybar=1.5pt, bar width=5pt,
    ylabel={\gls{dm} accuracy}, ylabel style={font=\footnotesize},
    ymin=0, ymax=1.28, ytick={0,0.2,0.4,0.6,0.8,1.0},
    yticklabel style={font=\footnotesize},
    ymajorgrids=true, grid style={dashed, gray!30},
    legend style={at={(0.5,0.98)}, anchor=north, legend columns=2, font=\footnotesize, draw=gray!40, fill=white},
    legend cell align=left,
    xtick={1,...,20},
    xticklabels={q3:32b, q3c:30b, q3:14b, q3:8b, q3:4b-i, q3:1.7b, q3:0.6b, c:70b, c:32b, c:14b, c:8b, c:3b, g:27b, g:12b, g:1b, g:270m, m:14b, m:8b, m:3b, scout},
    xticklabels={}, xticklabel style={draw=none},
    tick style={draw=none},
    axis line style={gray!60},
    enlarge x limits=0.03,
    extra x ticks={7.5, 12.5, 16.5, 19.5},
    extra x tick style={grid=major, grid style={solid, gray!40, line width=0.6pt}, tick style={draw=none}, xticklabel={}},
]
\addplot[fill=iotblue!70, draw=iotblue!90] coordinates {
    (1, 0.864) 
    (2, 0.895) 
    (3, 0.868) 
    (4, 0.855) 
    (5, 0.855) 
    (6, 0.719) 
    (7, 0.417) 
    (8, 0.864) 
    (9, 0.855) 
    (10, 0.860) 
    (11, 0.833) 
    (12, 0.711) 
    (13, 0.851) 
    (14, 0.855) 
    (15, 0.022) 
    (16, 0.018) 
    (17, 0.860) 
    (18, 0.851) 
    (19, 0.811) 
    (20, 0.851) 
};
\addlegendentry{Constrained}
\addplot[fill=standardorange!70, draw=standardorange!90] coordinates {
    (1, 0.829) 
    (2, 0.904) 
    (3, 0.868) 
    (4, 0.746) 
    (5, 0.789) 
    (6, 0.794) 
    (7, 0.732) 
    (8, 0.930) 
    (9, 0.952) 
    (10, 0.851) 
    (11, 0.382) 
    (12, 0.825) 
    (13, 0.509) 
    (14, 0.184) 
    (15, 0.768) 
    (16, 0.127) 
    (17, 0.066) 
    (18, 0.035) 
    (19, 0.110) 
    (20, 0.500) 
};
\addlegendentry{Unconstrained}
\end{axis}
\end{tikzpicture}
\\[-2mm]
\begin{tikzpicture}
\begin{axis}[
    width=\textwidth, height=5.6cm,
    ylabel={$\Delta$ \gls{dm} accuracy (U $-$ C)}, ylabel style={font=\footnotesize},
    ymin=-1.0, ymax=1.0, ytick={-1.0,-0.5,0,0.5,1.0},
    yticklabel style={font=\footnotesize},
    ymajorgrids=true, grid style={dashed, gray!25},
    extra y ticks={0}, extra y tick style={grid=major, grid style={solid, black!50, line width=0.8pt}, tick style={draw=none}, yticklabel={}},
    xtick={1,...,20},
    xticklabels={q3:32b, q3c:30b, q3:14b, q3:8b, q3:4b-i, q3:1.7b, q3:0.6b, c:70b, c:32b, c:14b, c:8b, c:3b, g:27b, g:12b, g:1b, g:270m, m:14b, m:8b, m:3b, scout},
    xticklabel style={rotate=50, anchor=east, font=\footnotesize},
    tick style={draw=none},
    axis line style={gray!60},
    enlarge x limits=0.03,
    extra x ticks={7.5, 12.5, 16.5, 19.5},
    extra x tick style={grid=major, grid style={solid, gray!40, line width=0.6pt}, tick style={draw=none}, xticklabel={}},
]
\addplot[ybar, bar width=7pt, bar shift=0pt, fill=llmgreen!70, draw=llmgreen!80] coordinates {
    (6, +0.075) 
    (7, +0.316) 
    (8, +0.066) 
    (9, +0.096) 
    (12, +0.114) 
    (15, +0.746) 
    (16, +0.110) 
};
\addplot[ybar, bar width=7pt, bar shift=0pt, fill=conflictred!65, draw=conflictred!80] coordinates {
    (1, -0.035) 
    (4, -0.110) 
    (5, -0.066) 
    (11, -0.452) 
    (13, -0.342) 
    (14, -0.671) 
    (17, -0.794) 
    (18, -0.816) 
    (19, -0.702) 
    (20, -0.351) 
};
\addplot[ybar, bar width=7pt, bar shift=0pt, fill=iotblue!70, draw=iotblue!90] coordinates {
    (2, +0.009) 
    (3, +0.000) 
    (10, -0.009) 
};
\node[font=\footnotesize\bfseries\sffamily, text=gray!60] at (axis cs:4, 0.92) {Alibaba};
\node[font=\footnotesize\bfseries\sffamily, text=gray!60] at (axis cs:10, 0.92) {Deep Cogito};
\node[font=\footnotesize\bfseries\sffamily, text=gray!60] at (axis cs:14.5, 0.92) {Google};
\node[font=\footnotesize\bfseries\sffamily, text=gray!60] at (axis cs:18, 0.92) {Mistral};
\node[font=\footnotesize\bfseries\sffamily, text=gray!60] at (axis cs:20, 0.92) {Meta};
\node[fill=llmgreen!70, draw=llmgreen!80, minimum width=0.3cm, minimum height=0.22cm, inner sep=0pt] at (axis cs:1.2,-0.72) {};
\node[font=\footnotesize\sffamily, anchor=west] at (axis cs:1.5,-0.72) {Higher unconstrained};
\node[fill=conflictred!65, draw=conflictred!80, minimum width=0.3cm, minimum height=0.22cm, inner sep=0pt] at (axis cs:1.2,-0.88) {};
\node[font=\footnotesize\sffamily, anchor=west] at (axis cs:1.5,-0.88) {Higher constrained};
\node[fill=iotblue!70, draw=iotblue!90, minimum width=0.3cm, minimum height=0.22cm, inner sep=0pt] at (axis cs:5.7,-0.72) {};
\node[font=\footnotesize\sffamily, anchor=west] at (axis cs:6.0,-0.72) {Stable ($|\Delta| \le 0.02$)};
\end{axis}
\end{tikzpicture}
\vspace{-.5cm}
\caption{\gls{dm} accuracy under the constrained (C) and unconstrained (U) protocols (top) and their difference U $-$ C (bottom), for the 20 models with complete valid output in both protocols, grouped by provider.}
\vspace{-.4cm}
\label{p3:fig:accuracy_comparison}
\end{figure*}

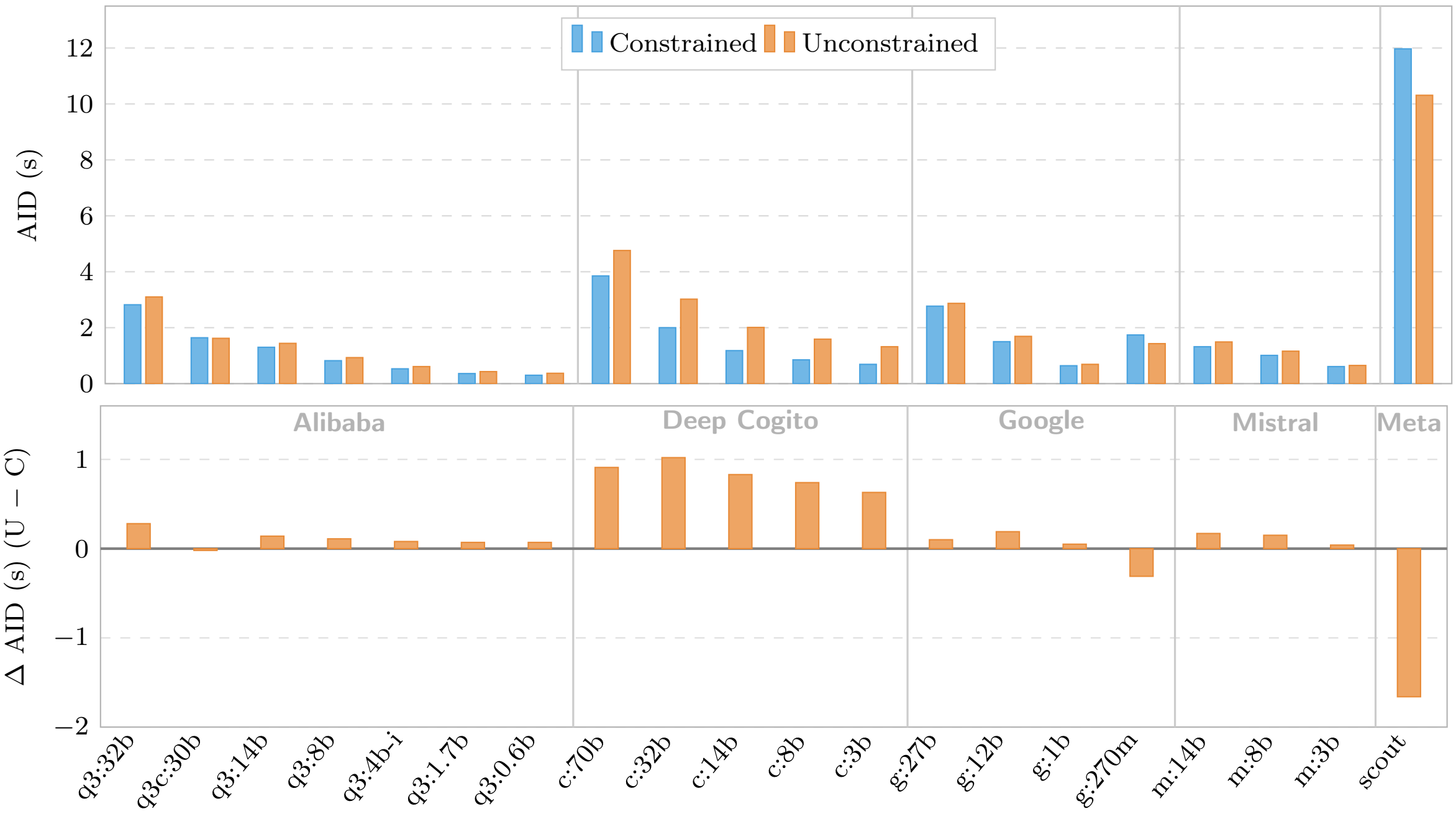
\begin{figure*}[t]
\centering
\begin{tikzpicture}
\begin{axis}[
    width=\textwidth, height=5.6cm,
    ybar=1.5pt, bar width=5pt,
    ylabel={\gls{aid} (s)}, ylabel style={font=\footnotesize},
    ymin=0, ymax=13.5, ytick={0,2,4,6,8,10,12},
    yticklabel style={font=\footnotesize},
    ymajorgrids=true, grid style={dashed, gray!30},
    legend style={at={(0.5,0.97)}, anchor=north, legend columns=2, font=\footnotesize, draw=gray!40, fill=white},
    legend cell align=left,
    xtick={1,...,20},
    xticklabels={q3:32b, q3c:30b, q3:14b, q3:8b, q3:4b-i, q3:1.7b, q3:0.6b, c:70b, c:32b, c:14b, c:8b, c:3b, g:27b, g:12b, g:1b, g:270m, m:14b, m:8b, m:3b, scout},
    xticklabels={}, xticklabel style={draw=none},
    tick style={draw=none},
    axis line style={gray!60},
    enlarge x limits=0.03,
    extra x ticks={7.5, 12.5, 16.5, 19.5},
    extra x tick style={grid=major, grid style={solid, gray!40, line width=0.6pt}, tick style={draw=none}, xticklabel={}},
]
\addplot[fill=iotblue!70, draw=iotblue!90] coordinates {
    (1, 2.82) 
    (2, 1.64) 
    (3, 1.30) 
    (4, 0.82) 
    (5, 0.53) 
    (6, 0.36) 
    (7, 0.30) 
    (8, 3.85) 
    (9, 2.00) 
    (10, 1.18) 
    (11, 0.85) 
    (12, 0.69) 
    (13, 2.77) 
    (14, 1.50) 
    (15, 0.64) 
    (16, 1.74) 
    (17, 1.32) 
    (18, 1.01) 
    (19, 0.61) 
    (20, 11.97) 
};
\addlegendentry{Constrained}
\addplot[fill=standardorange!70, draw=standardorange!90] coordinates {
    (1, 3.10) 
    (2, 1.62) 
    (3, 1.44) 
    (4, 0.93) 
    (5, 0.61) 
    (6, 0.43) 
    (7, 0.37) 
    (8, 4.76) 
    (9, 3.02) 
    (10, 2.01) 
    (11, 1.59) 
    (12, 1.32) 
    (13, 2.87) 
    (14, 1.69) 
    (15, 0.69) 
    (16, 1.43) 
    (17, 1.49) 
    (18, 1.16) 
    (19, 0.65) 
    (20, 10.31) 
};
\addlegendentry{Unconstrained}
\end{axis}
\end{tikzpicture}
\\[-2mm]
\begin{tikzpicture}
\begin{axis}[
    width=\textwidth, height=5cm,
    ylabel={$\Delta$ \gls{aid} (s) (U $-$ C)}, ylabel style={font=\footnotesize},
    ymin=-2.0, ymax=1.6, ytick={-2,-1,0,1},
    yticklabel style={font=\footnotesize},
    ymajorgrids=true, grid style={dashed, gray!25},
    extra y ticks={0}, extra y tick style={grid=major, grid style={solid, black!50, line width=0.8pt}, tick style={draw=none}, yticklabel={}},
    xtick={1,...,20},
    xticklabels={q3:32b, q3c:30b, q3:14b, q3:8b, q3:4b-i, q3:1.7b, q3:0.6b, c:70b, c:32b, c:14b, c:8b, c:3b, g:27b, g:12b, g:1b, g:270m, m:14b, m:8b, m:3b, scout},
    xticklabel style={rotate=50, anchor=east, font=\footnotesize},
    tick style={draw=none},
    axis line style={gray!60},
    enlarge x limits=0.03,
    extra x ticks={7.5, 12.5, 16.5, 19.5},
    extra x tick style={grid=major, grid style={solid, gray!40, line width=0.6pt}, tick style={draw=none}, xticklabel={}},
]
\addplot[ybar, bar width=7pt, bar shift=0pt, fill=standardorange!70, draw=standardorange!90] coordinates {
    (1, +0.28) 
    (2, -0.02) 
    (3, +0.14) 
    (4, +0.11) 
    (5, +0.08) 
    (6, +0.07) 
    (7, +0.07) 
    (8, +0.91) 
    (9, +1.02) 
    (10, +0.83) 
    (11, +0.74) 
    (12, +0.63) 
    (13, +0.10) 
    (14, +0.19) 
    (15, +0.05) 
    (16, -0.31) 
    (17, +0.17) 
    (18, +0.15) 
    (19, +0.04) 
    (20, -1.66) 
};
\node[font=\footnotesize\bfseries\sffamily, text=gray!60] at (axis cs:4, 1.42) {Alibaba};
\node[font=\footnotesize\bfseries\sffamily, text=gray!60] at (axis cs:10, 1.42) {Deep Cogito};
\node[font=\footnotesize\bfseries\sffamily, text=gray!60] at (axis cs:14.5, 1.42) {Google};
\node[font=\footnotesize\bfseries\sffamily, text=gray!60] at (axis cs:18, 1.42) {Mistral};
\node[font=\footnotesize\bfseries\sffamily, text=gray!60] at (axis cs:20, 1.42) {Meta};
\end{axis}
\end{tikzpicture}
\vspace{-0.5cm}
\caption{\gls{aid} per entity under the two protocols (top) and difference U $-$ C (bottom; positive values indicate that the unconstrained protocol is slower) for the 20 models of Figure~\ref{p3:fig:accuracy_comparison}. The values of llama4:scout are affected by partial offloading of its weights to system memory.}
\vspace{-0.25cm}
\label{p3:fig:aid_comparison}
\end{figure*}

This section compares the two protocols for the 20 models that returned valid output for all entities in both of them; qwen3:30b, qwen3:4b, gemma3:4b and the gpt-oss models are excluded because output-format failures would confound the comparison. As the unconstrained protocol only evaluates the \gls{dm} name, the comparison uses \gls{dm} accuracy in both protocols. The protocols differ in more than one respect (presence of the catalogue, requested outputs, prompt and output length), so the comparison describes the joint effect of the two formulations rather than isolating the contribution of the catalogue. Figures~\ref{p3:fig:accuracy_comparison} and~\ref{p3:fig:aid_comparison} show accuracy and \gls{aid} under both protocols together with their differences, and Table~\ref{p3:tab:prompt_comparison} summarizes representative models.

The two protocols rank models differently. Seven models achieved higher accuracy without the catalogue (difference above 2 percentage points), three were stable (within 2 points) and ten were less accurate. The largest gains were observed for models that performed poorly in the constrained protocol, i.e., gemma3:1b (+74.6 points), qwen3:0.6b (+31.6), cogito:3b (+11.4) and gemma3:270m (+11.0), but also for two top-group models, cogito:32b (+9.6) and cogito:70b (+6.6). Qwen3-coder:30b (+0.9), qwen3:14b (0.0) and cogito:14b ($-$0.9) were stable at high accuracy under both protocols. The largest losses concern the Ministral~3 models ($-$70.2 to $-$81.6 points), gemma3:12b ($-$67.1), cogito:8b ($-$45.2), llama4:scout ($-$35.1) and gemma3:27b ($-$34.2), i.e., the models with the lowest coverage in the unconstrained protocol.

Taken together with the coverage analysis, these results suggest that the catalogue mainly acts on abstention: models that tend to return \texttt{NA} when asked to name a \gls{dm} do provide an answer when selecting from a list, but the selection introduces wrong choices (85--90\% precision in the constrained protocol, against 97--100\% for most models in the unconstrained one). Conversely, the long candidate list appears to hinder some small models. Determining whether constrained errors are due to ambiguous pairs, to the length of the list or to context limitations requires a per-entity error analysis (Section~\ref{p3:ss:threats}).

Regarding inference duration, the unconstrained protocol was slower for 17 of the 20 models, despite the shorter prompt, because the requested output is longer (four names instead of two fields). The largest increases were observed for the Cogito models (+0.63\,s for cogito:3b to +1.02\,s for cogito:32b), whereas llama4:scout ($-$1.66\,s), gemma3:270m ($-$0.31\,s) and qwen3-coder:30b ($-$0.02\,s) were faster.

\begin{table}[t!]
\footnotesize
\centering
\caption{\gls{dm} accuracy under the constrained (C) and unconstrained (U) protocols for representative models, with their difference ($\Delta$ = U $-$ C, in percentage points) and the coverage in the unconstrained protocol (Cov.~U).}
\vspace{-0.25cm}
\label{p3:tab:prompt_comparison}
\setlength{\tabcolsep}{4pt}\renewcommand{\arraystretch}{1.15}
\begin{adjustbox}{max width=\columnwidth,center}\begin{tabular}{p{.30\linewidth}rrrr}
\toprule
\textbf{Model} & \textbf{C (\%)} & \textbf{U (\%)} & $\Delta$ & \textbf{Cov.~U (\%)} \\
\midrule
qwen3-coder:30b & 89.5 & 90.4 & +0.9 & 92.1 \\
qwen3:14b & 86.8 & 86.8 & 0.0 & 88.2 \\
qwen3:0.6b & 41.7 & 73.3 & +31.6 & 75.4 \\
\midrule
cogito:70b & 86.4 & 93.0 & +6.6 & 93.0 \\
cogito:32b & 85.5 & 95.2 & +9.6 & 96.1 \\
cogito:8b & 83.3 & 38.2 & $-$45.2 & 38.6 \\
\midrule
gemma3:27b & 85.1 & 50.9 & $-$34.2 & 55.7 \\
gemma3:12b & 85.5 & 18.4 & $-$67.1 & 23.7 \\
gemma3:1b & 2.2 & 76.8 & +74.6 & 78.1 \\
\midrule
ministral-3:14b & 86.0 & 6.6 & $-$79.4 & 11.0 \\
ministral-3:8b & 85.1 & 3.5 & $-$81.6 & 5.7 \\
ministral-3:3b & 81.1 & 11.0 & $-$70.2 & 13.2 \\
\midrule
llama4:scout & 85.1 & 50.0 & $-$35.1 & 53.1 \\
\bottomrule
\end{tabular}\end{adjustbox}
\vspace{-0.7cm}
\end{table}

\section{Discussion}
\label{s:discussion}
This section discusses the findings of each benchmark (Sections~\ref{s:disc_a} and~\ref{p3:s:final_remarks}), their implications for \gls{er} pipelines, the patterns common to both benchmarks, and the threats to validity.

\subsection{Benchmark A: findings and recommendations}
\label{s:disc_a}

\subsubsection{Key Findings and Implications}

\textbf{Model Specialization.} Model specialization offers limited predictive value for classification performance. The hypothesis that 
\Gls{cs} models would dominate structured classification tasks is only partially supported. In contrast, \textit{qwen2.5-coder:3b} reached a top-tier 80\% accuracy and several code expert models failed entirely (0\% accuracy). In this sense, it is possible to state that the specialization alone is insufficient.
\Gls{gp} instruction-tuned models, particularly \textit{qwen3:4b-instruct}, match the best code models, suggesting that instruction-following capabilities and broad semantic understanding may be equally or more important than code specific pretraining. This finding has practical implications for practitioners: deploying \Gls{cs} models does not guarantee superior performance on structured classification tasks, and \Gls{gp} models should not be dismissed for such applications.

\textbf{Parameter Scaling.} Parameter scaling exhibits highly nonlinear returns within the light weight regime. Critically, several sub-3B models outperform larger counterparts, demonstrating that architectural efficiency can compensate for parameter count. This further suggests that aggressive parameter reduction is viable for resource constrained deployments when appropriate model families are selected, with 1.5B emerging as a practical lower bound for acceptable performance in this domain.

\textbf{Task Formulation.} The unconstrained classification task produces counterintuitive results, with several models achieving equal or superior performance compared to constrained taxonomy-guided classification. Models such as \textit{gemma3:1b} and \textit{llama3.2:1b} show dramatic improvements from constrained (0.0, 0.1) to unconstrained settings (0.8, 0.7), suggesting that large taxonomies may introduce cognitive overhead through list-matching complexity rather than facilitating classification. 
This finding challenges the conventional wisdom that providing explicit taxonomies always improves classification accuracy and indicates that task formulation significantly impacts apparent model capabilities. Practitioners should consider unconstrained or hybrid approaches rather than assuming taxonomy provision uniformly benefits model performance.

\textbf{Reasoning Architectures.} For \textit{direct taxonomic classification}, the task evaluated in this study, \Gls{rs} architectures with explicit \textit{thinking} modes impose substantial computational penalties without consistent accuracy benefits. Chain-of-thought overhead is unjustified when the task requires pattern matching against a fixed taxonomy rather than multi-step logical deduction. For production \gls{iot} deployments where latency and efficiency are critical, \Gls{gp} or \Gls{cs} models without explicit reasoning mechanisms offer superior performance-efficiency tradeoffs for this task type. This conclusion is strictly scoped to direct schema-to-taxonomy mapping; complex \gls{er} scenarios involving multi-hop reasoning, ambiguous entity boundaries, or heterogeneous knowledge integration were not evaluated in this study and may still benefit from reasoning-focused architectures.

\subsubsection{Practical Recommendations}

For practitioners deploying automated \Gls{sdm} classification systems in \gls{iot} environments, we offer the following actionable guidance:

\paragraph{\textbf{Model Selection Strategy}} Prioritize instruction-tuned \Gls{gp} models (\textit{qwen3:4b-instruct}) and well-scaling \Gls{cs} families (Qwen2.5-Coder series) over reasoning-focused or poorly-performing code models. Avoid assumption that code specialization guarantees structured data performance.
    
\paragraph{\textbf{Parameter Budget Optimization}} Target 1.5B--3B parameter range for optimal performance vs. efficiency balance. Models below 1B show inconsistent performance, while the 3B--4B range provides marginal accuracy improvements at substantial memory and latency costs. For severely resource constrained edge deployments, \textit{qwen2.5:1.5b} (0.6 accuracy, 243s) represents the minimum viable option.

\paragraph{\textbf{Task Formulation}} Evaluate both constrained and unconstrained approaches during model selection, as taxonomy provision may degrade rather than improve performance for certain architectures. Consider hybrid approaches where models generate candidates in unconstrained mode, subsequently validated against formal taxonomies through lightweight rule-based post-processing.

\paragraph{\textbf{Always Benchmark Against a Lexical Retriever}} When entity JSON keys lexically overlap with taxonomy names (as is typical for \glspl{sdm} and similar schema-aligned vocabularies), a unigram--bigram \gls{tfidf} retriever provides a strong and nearly free sanity check. In this study it achieved $0.479$ \gls{dmem} while running roughly $3{,}500\times$ faster on CPU (see Table~\ref{tab:baseline-results}) than the best \gls{llm}. However, on the expanded seven-domain dataset the \gls{llm} significantly outperforms the retriever ($0.875$ vs.\ $0.479$), confirming its value for multi-domain classification. Practitioners should adopt the lexical retriever as a default fallback and reserve \gls{llm} inference for cold-start cases where the retriever fails: vendor-specific or multilingual fields, free-text payloads, or missing taxonomy entries.

\paragraph{\textbf{Deployment Architecture}} Avoid \Gls{rs} models with thinking modes for latency-sensitive applications. The computational overhead (1.5$\times$--2$\times$ inference duration) rarely justifies minimal accuracy gains for structured classification. Reserve reasoning architectures for inherently complex analytical tasks requiring multi-step inference.

\paragraph{\textbf{Deployment Decision Matrix for the Compute Continuum}}
Deployments across the \gls{cc} are governed by an Iron Triangle of competing constraints: mapping accuracy (\Gls{dmem}), inference latency (\Gls{aid}), and memory footprint. No single model is optimal across all tiers of the continuum.

Table~\ref{tab:decision-matrix} provides a scenario-based decision matrix derived from the Pareto frontier across these three dimensions. The on-device row aggregates measured latencies across the three edge platforms evaluated in this study (Raspberry Pi 4, BeagleBone AI-64, Jetson AGX Orin); Table~\ref{tab:edge-device-comparison} provides the per-device breakdown. Practitioners should select the model whose operating point best matches their deployment tier and constraint priority, rather than defaulting to the highest-accuracy option. The continuum spans from edge nodes (memory-constrained, CPU-only) through fog gateways (balanced) to cloud/HPC ingress servers (quality-critical).

\begin{table*}[!htbp]
\centering
\caption{Deployment decision matrix for \gls{fair}-enabling entity resolution across \gls{cc} tiers. \Gls{dmem} and \Gls{aid} from constrained classification (Table~\ref{tab:constrained-results}); memory from Table~\ref{tab:model-memory}. Models on the Pareto frontier across all three dimensions are marked ($\dagger$). Raspberry Pi, BeagleBone AI-64, and Jetson AGX Orin results are reported in Sections~\ref{ss:raspberry-pi}, \ref{ss:beaglebone-ai64}, and \ref{ss:jetson-orin}.}
\label{tab:decision-matrix}
\small
{\setlength{\tabcolsep}{3pt}\begin{adjustbox}{max width=\textwidth,center}\begin{tabular}{p{.22\textwidth}p{.24\textwidth}p{.20\textwidth}p{.09\textwidth}p{.11\textwidth}p{.09\textwidth}}
\toprule
\textbf{Scenario} & \textbf{Recommended Model} & \textbf{Binding Constraint} & \textbf{DMEM} & \textbf{AID (ms)} & \textbf{Mem (GB)} \\
\midrule
Lexical retrieval baseline (CPU, no GPU) & \texttt{\gls{tfidf} (names only)}$^\dagger$ & Cost/latency floor & 0.48 & 0.16 & $<$\,0.01 \\
\midrule
Cloud/HPC ingress server ($\geq$4\,GB VRAM) & \texttt{qwen2.5-coder:3b}$^\dagger$ & Max accuracy & 0.79 & 480 & 1.90 \\
\midrule
Fog/gateway node (2--4\,GB VRAM) & \texttt{qwen2.5:1.5b}$^\dagger$ & Accuracy/latency tradeoff & 0.48 & 364 & 0.99 \\
\midrule
Latency-critical edge ($\leq$2\,GB VRAM) & \texttt{qwen2.5:1.5b}$^\dagger$ & Min latency, moderate accuracy & 0.48 & 364 & 0.99 \\
\midrule
Memory-constrained edge ($<$1\,GB VRAM) & \texttt{qwen2.5:0.5b}$^\dagger$ & Min memory footprint & 0.35 & 328 & 0.40 \\
\midrule
On-device edge (RPi 4, BeagleBone, Jetson Orin) & \texttt{qwen2.5:1.5b}, \texttt{qwen2.5-coder:3b} & Cold-start onboarding, device-specific & 0.48--0.79 & 8{,}400--535{,}000 & 0.99--3.30 \\
\midrule
GP-preferred server ($\geq$4\,GB VRAM) & \texttt{qwen3:4b-instruct} & Max accuracy, GP architecture & 0.87 & 567 & 2.50 \\
\bottomrule
\end{tabular}\end{adjustbox}}
\end{table*}

\paragraph{\textbf{Positioning Within the Compute Continuum}} \gls{llm}-based entity resolution for \gls{fair} data interoperability is complementary to, not a replacement for, established deterministic integration standards such as W3C \gls{wot} Descriptions, NGSI-LD context definitions, or JSONata transformation rules. Where pre-registered schemas or authored mapping rules exist, deterministic pipelines remain the recommended approach due to guaranteed precision and millisecond-level latency. \gls{llm}-based \gls{er} is most appropriate in \textit{cold-start} scenarios at the edge of the \gls{cc}, where previously unseen, heterogeneous, or undocumented device types are first encountered. It automates the initial \gls{fair}-enabling classification step, reducing manual schema-authoring effort and accelerating data standardization before deterministic rules are established for upstream scientific workflows in cloud and \gls{hpc} tiers.

\subsection{Benchmark B: findings}
\label{p3:s:final_remarks}

\paragraph{Accuracy with a candidate catalogue} When the catalogue of subject/\gls{dm} pairs is provided, 13 of the 25 models identified the correct \gls{dm} for at least 85\% of the entities, with qwen3-coder:30b reaching 89.5\% (subject 90.4\%). The confidence intervals of these models overlap, so the benchmark supports the existence of a top group rather than a strict ranking. Models with 1B parameters or fewer were unreliable, and five models, including both gpt-oss variants, returned incomplete valid output in at least one protocol, which we attribute to output-format handling rather than to their semantic capabilities. These results are obtained in a closed-set setting built from canonical repository examples\iftypestripped\else\ that retain their \texttt{type} attribute\fi, and they should be regarded as an upper bound for real vendor payloads (Section~\ref{p3:ss:threats}).

\paragraph{Accuracy--duration trade-offs} Accuracy saturates at around 85--90\% from about 4--8B parameters upwards, whereas inference duration keeps growing with the number of active parameters. On the evaluated workstation, sub-second identification at the top-group level was achieved by qwen3:4b-instruct (85.5\%, 0.53\,s) and qwen3:8b (85.5\%, 0.82\,s), and the \gls{moe} model qwen3-coder:30b combined the highest accuracy with 1.64\,s per entity. Models whose weights do not fit in GPU memory, such as llama4:scout, were an order of magnitude slower without accuracy benefits. Since the experiments were run on a single high-end fog server, these trade-offs indicate relative behaviour and do not transfer directly to constrained edge devices.

\paragraph{Effect of removing the catalogue} Removing the catalogue changes the behaviour of models qualitatively rather than uniformly. In the unconstrained protocol, errors are mostly abstentions, and answered entities are almost always correct; in the constrained protocol, models rarely abstain but make wrong selections for 10--15\% of the answered entities. Among the 20 models with complete valid output in both protocols, seven improved without the catalogue, three were stable and ten degraded. The highest accuracy overall was obtained by cogito:32b in the unconstrained protocol (95.2\%), while the Ministral~3 models, gemma3:12b and gemma3:27b, cogito:8b and llama4:scout depended strongly on the catalogue, mainly because they abstained when asked to generate a name.

\subsection{Implications for entity resolution pipelines}
\label{p3:ss:implications}
The results suggest several considerations for integrating local language models into \gls{er} pipelines for \gls{iot} data, which should be validated in future work.
\begin{itemize}
    \item \emph{Error cost.} When \gls{dmi} provides the blocking key, a wrong model assignment silently prevents correct matches, whereas an abstention can be routed to a fallback (e.g., human review or a second model). The high precision of unconstrained generation and the high coverage of constrained selection suggest a two-stage strategy, in which abstentions of a first, high-precision pass are resolved by selection from the catalogue; this combination was not evaluated in this study.
    \item \emph{Model choice.} Where accuracy is the priority, qwen3-coder:30b (constrained) or cogito:32b (unconstrained) performed best; where latency or memory are the priority, qwen3:4b-instruct offered top-group constrained accuracy at about half a second per entity. Qwen3-coder:30b and qwen3:14b were the most robust to the choice of protocol.
    \item \emph{Output handling.} Output validity varied across releases and prompts. Production pipelines should rely on structured-output mechanisms or robust parsers and handle reasoning content explicitly, rather than excluding models on the basis of format failures.
    \item \emph{Catalogue size.} The full catalogue of 216 pairs could be included in the prompt, but larger catalogues, or catalogues covering all \gls{sdm} domains, would require retrieval-based shortlisting of candidates, analogous to blocking; Section~\ref{s:rag} proposes such a pipeline.
\end{itemize}

\subsection{Patterns common to both benchmarks}
\label{s:patterns}
Although absolute accuracies are not comparable across the two benchmarks, three qualitative patterns appear in both. First, the constrained and the unconstrained protocols rank models differently: in Benchmark~A, \texttt{cogito:3b} improves from 0.73 to 0.92 \gls{dmem} without the taxonomy, and in Benchmark~B seven of 20 models improve and ten degrade when the catalogue is removed. Second, output-format failures are specific to the combination of model release and prompt rather than to model size: \texttt{phi4-mini:3.8b} fails to return a usable answer for most entities in Benchmark~A, and in Benchmark~B qwen3:30b fails only in the constrained protocol while qwen3:4b-instruct, with the same size as the failing qwen3:4b, returns valid output for all entities. Third, accuracy does not grow monotonically with parameter count: in Benchmark~A, \texttt{qwen2.5:1.5b} (0.48 \gls{dmem}) outperforms \texttt{phi4-mini:3.8b} (0.08), and in Benchmark~B, qwen3:4b-instruct reaches the same top group as models up to 70B parameters, whereas within each benchmark the smallest models of a family are the least reliable in the constrained protocol. These patterns are observations on two benchmarks built from canonical repository examples; they are not tested on vendor payloads (Section~\ref{p3:ss:threats}).

\subsection{Threats to validity}
\label{p3:ss:threats}

The threats below apply to Benchmark~B unless stated otherwise; most also apply to Benchmark~A, which was built and scored in the same way.

\paragraph{Cold-start onboarding and vendor heterogeneity are not tested} The motivation of this work is the cold-start onboarding of previously unseen, heterogeneous devices (Figure~\ref{fig:vendor_heterogeneity}). Neither benchmark tests this scenario directly. Both use the canonical example payloads published with the \glspl{sdm}, written by the authors of the models with the standard attribute names, rather than payloads from different vendors with renamed attributes, different units or alternative structures; neither benchmark contains entities whose model is absent from the catalogue; and the payloads may have been seen during pre-training. The results therefore measure identification of canonical \gls{sdm} examples and should be read as an upper bound for the cold-start setting. Evaluating perturbed vendor-like variants, entities without identifying attributes and out-of-catalogue entities is left to future work (Section~\ref{s:conclusions}).

\paragraph{Construct validity} The benchmark is closed-set and one-to-one: every entity has its correct pair in the catalogue, so the ability to recognize entities that do not correspond to any catalogued model is not measured, and \texttt{NA} answers are always errors. The entities are canonical examples written by the model authors rather than payloads produced by heterogeneous vendors, so the attribute-level heterogeneity illustrated in Figure~\ref{fig:vendor_heterogeneity} (renamed attributes, different units, alternative structures) is not represented.
\iftypestripped
Although explicit type declarations were removed, other properties or values may still reveal the model name.
\else
In addition, the entities retain the NGSI \texttt{id} and \texttt{type} attributes, from which the \gls{dm} name can be read directly; the results therefore do not show whether models can identify \glspl{dm} from the remaining properties alone. The near-perfect precision observed in the unconstrained protocol, including for sub-1B models, is consistent with this possibility.
\fi
Correctness is assessed by string matching against a single canonical name, which penalizes semantically correct variants, and the alternative names are not evaluated for synonym quality.

\paragraph{Internal validity} The prompts were refined in pilot runs, and a possible overlap between the pilot entities and the benchmark could favour the evaluated formulation. Each entity was processed once at temperature 0.4, so the run-to-run variability of the results is unknown. Output validity depends on the parsing rules and on how reasoning content and context length were configured, which may have penalized specific releases, and default quantized weights were used for all models. Finally, inference duration was measured end-to-end without normalization by the number of input and output tokens.

\paragraph{Statistical conclusion validity} With 228 entities and a single instance per \gls{dm}, the 95\% intervals of the best models are about 9 percentage points wide, and differences between most top-group models are within sampling uncertainty. No paired significance tests or multiple-comparison corrections were performed.

\paragraph{External validity} The benchmark covers three \gls{sdm} domains and is dominated by Smart Cities (76.8\% of the entities) and by two building-related subjects (S4BLDG and ZEB, 35.5\%). Results may not generalize to other domains, to other \gls{dm} standards or to future model releases. Since the \gls{sdm} repository is public, part of the observed performance may stem from memorization during pre-training. The experiments of Benchmark~B were run on a single high-end workstation, so its latency and memory requirements on constrained fog and edge devices remain to be measured. In Benchmark~A, the edge measurements cover few models and small samples (100 entities on the Raspberry Pi, 23 on the BeagleBone and a 5-entity pilot on the Jetson) and were taken with different Ollama releases (Table~\ref{tab:runs}); they establish feasibility, not accuracy on the device.

\section{A Proposed Retrieval-Augmented Generation (RAG) Pipeline for Data Model Identification}
\label{s:rag}
\noindent\textbf{Status: this is a proposed design. It has not been evaluated, and none of the results reported in Sections~\ref{s:results} and~\ref{s:discussion} depend on it.}

The two benchmarks point to three limitations of the current prompting protocols. First, the constrained prompt carries the whole catalogue: in Benchmark~B, models processed between 1{,}480 and 2{,}170 input tokens per entity, and on the Raspberry Pi of Benchmark~A prompt evaluation of about 1{,}900 tokens at 10\,tok/s accounted for most of the 194\,s per entity. This does not scale to the full \gls{sdm} repository and dominates latency on CPU-only edge devices. Second, the two protocols fail in complementary ways: unconstrained generation is highly precise when it answers but abstains often, whereas constrained selection rarely abstains but makes wrong selections (Section~\ref{p3:ss:ablation_study}). Third, both protocols see only names: the catalogue lists subject and \gls{dm} names, which is sufficient for canonical examples but offers little support for vendor payloads whose attribute names differ from the standard ones (Section~\ref{p3:ss:threats}).

\begin{figure*}[!htbp]
\centering
\resizebox{\textwidth}{!}{
\begin{tikzpicture}[
    node distance=0.55cm and 0.7cm,
    stage/.style={rectangle, rounded corners=2pt, draw=iotblue!80, fill=iotblue!10, align=center, font=\footnotesize\sffamily, minimum height=1.05cm, text width=2.9cm},
    store/.style={rectangle, rounded corners=2pt, draw=llmgreen!70, fill=llmgreen!10, align=center, font=\footnotesize\sffamily, minimum height=1.05cm, text width=2.9cm},
    io/.style={rectangle, rounded corners=2pt, draw=gray!70, fill=gray!10, align=center, font=\footnotesize\sffamily, minimum height=1.05cm, text width=2.2cm},
    dec/.style={diamond, aspect=2.2, draw=standardorange!80, fill=standardorange!10, align=center, font=\scriptsize\sffamily, inner sep=1pt, text width=2.0cm},
    arr/.style={-Stealth, thick, gray!70},
    lbl/.style={font=\scriptsize\sffamily, text=gray!70!black}
]
\node[io] (in) {Incoming JSON entity};
\node[stage, right=of in] (gen) {\textbf{1. Generate}\\unconstrained prompt:\\\gls{dm} name or \texttt{NA}};
\node[stage, right=of gen] (ret) {\textbf{2. Ground}\\retrieve top-$k$ \glspl{dm}\\(entity + generated name)};
\node[dec, right=of ret] (chk) {name matches a unique top candidate?};
\node[io, right=of chk] (acc) {Accept\\(subject, \gls{dm})};
\node[store, below=0.9cm of ret] (idx) {\textbf{\gls{sdm} index}\\names, subjects and property lists from \texttt{schema.json}};
\node[stage, below=0.9cm of chk] (sel) {\textbf{3. Select}\\constrained prompt with $k$ candidates and their properties};
\node[io, right=of sel] (out) {(subject, \gls{dm})\\or \texttt{NA} $\rightarrow$ review};
\node[io, left=of idx] (cat) {\gls{sdm} repository snapshot (offline)};
\draw[arr] (in) -- (gen);
\draw[arr] (gen) -- (ret);
\draw[arr] (ret) -- (chk);
\draw[arr] (chk) -- node[above, lbl] {yes} (acc);
\draw[arr] (chk) -- node[right, lbl] {no / \texttt{NA}} (sel);
\draw[arr] (sel) -- (out);
\draw[arr] (cat) -- node[above, lbl] {build} (idx);
\draw[arr, dashed] (idx) -- (ret);
\draw[arr, dashed] (idx) -- node[above, lbl] {$k$ candidates} (sel);
\end{tikzpicture}
}
\caption{Proposed design (not evaluated) of a RAG pipeline for \gls{dm} identification. An offline index stores the names, subjects and property lists of the \glspl{dm}. Each entity is first named freely (1); the name and the entity are grounded in the catalogue by retrieval (2); if the generated name does not identify a unique catalogue entry, a constrained prompt selects among the $k$ retrieved candidates, shown with their properties (3).}
\label{fig:rag}
\end{figure*}
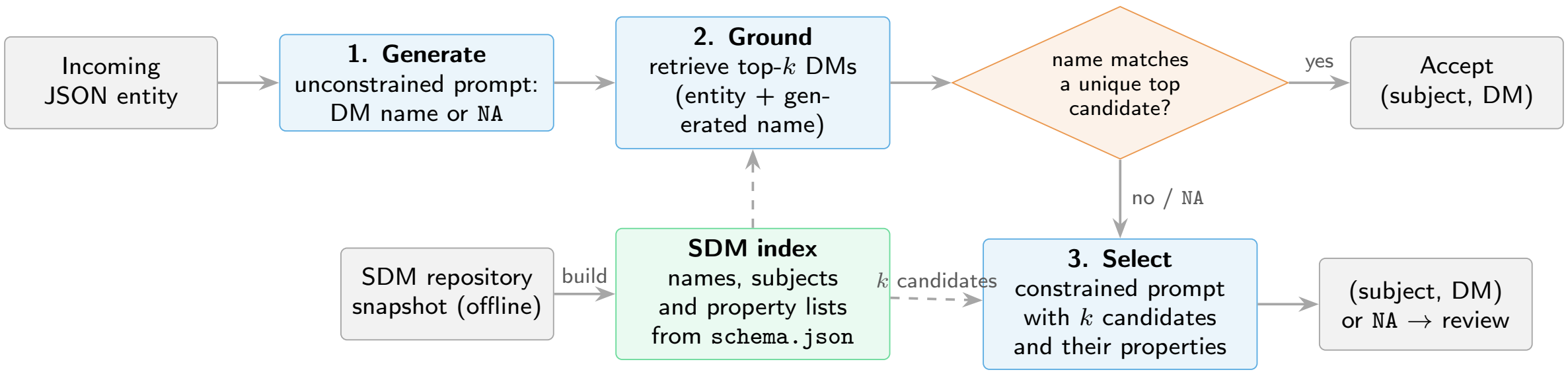

We therefore propose a retrieval-augmented generation (RAG) pipeline. In RAG, documents retrieved from an external index are added to the prompt so that the model can ground its output in them~\cite{Lewis2020RAG}; RAG has also been applied to schema matching with knowledge graphs~\cite{molnar2025kgraphrag}. The proposed pipeline combines three ideas: retrieval-based shortlisting of candidate \glspl{dm}, candidates augmented with their schema properties, and grounding of a freely generated name in the catalogue (Figure~\ref{fig:rag}). The pipeline has not been evaluated; this section describes its design and the experiments needed to assess it.

\paragraph{Offline index} For each \gls{dm} of a repository snapshot, the index stores its subject, its name and its property names, read from the \texttt{schema.json} of the \gls{dm}, optionally with short property descriptions. The entries are indexed with the two retrievers of Benchmark~A, \gls{tfidf} and the 22M-parameter \texttt{all-MiniLM-L6-v2} encoder (Section~\ref{ss:similarity-baselines}), which run in milliseconds on CPU and have a negligible memory footprint, so the index can reside on the same edge or fog node as the language model. Because Benchmark~A found that long natural-language descriptions dilute the name tokens and reduce retrieval accuracy, the retrieval key uses names and property names only; descriptions, if used, are shown to the model but not indexed.

\paragraph{Stage 1: generate} The entity is first submitted with the unconstrained prompt, which is short because it contains no catalogue. In Benchmark~B, most models that answered in this protocol were correct for at least 97\% of the answered entities, so a generated name is a strong but incomplete signal.

\paragraph{Stage 2: ground} The retriever is queried with the entity's attribute names and string values, extended with the generated name when one is returned, and returns the top-$k$ catalogue entries. If the generated name equals the \gls{dm} name of exactly one retrieved entry, that entry is accepted and the pipeline stops after a single model call. Grounding converts a free-form name into a valid catalogue pair, which also resolves the subject, and rejects generated names that do not exist in the catalogue. Names shared by several subjects (e.g., \textit{Building} and \textit{Fan}) do not identify a unique entry and are passed to Stage~3.

\paragraph{Stage 3: select} When the model abstains, generates a name outside the catalogue or generates an ambiguous name, the constrained prompt of Listing~\ref{box:constrainedP} is used with the $k$ retrieved candidates instead of the whole catalogue. Each candidate is shown with its subject and the list of its property names, so that the model can match the entity's attributes against the properties of each \gls{dm} (the first matching criterion of the prompt) rather than against names alone. This schema augmentation is intended for vendor payloads in which the \gls{dm} name and the standard attribute names are absent; abbreviated or renamed attributes (e.g., \texttt{tmp} for \texttt{temperature}) can still be related to property names, by the dense retriever and by the model. An \texttt{NA} answer at this stage is routed to human review.

\paragraph{Expected benefits} The design reuses components already evaluated in this article: both prompts, both retrievers and the scoring rule. It is expected to shorten the constrained prompt from the whole catalogue to $k$ candidates, which matters most where prompt evaluation dominates latency; to scale to the full repository, including subjects excluded from Benchmark~B because of their size (EnergyCIM); to combine the precision of generation with the coverage of selection, as suggested in Section~\ref{p3:ss:implications}; and to give the model property-level evidence for heterogeneous payloads. Retrieval-based shortlisting plays the role of blocking in \gls{er} at the level of the catalogue, and the combination of a cheap retriever with a language model that decides among few candidates follows designs used for schema matching~\cite{Liu2025Magneto} and RAG-based entity matching~\cite{Zhang2025}.

\paragraph{Risks and evaluation plan} The accuracy of Stage~3 is bounded by the recall of the retriever at $k$: an entity whose correct \gls{dm} is not retrieved cannot be identified. The first experiment is therefore to measure recall@$k$ of the two retrievers on both benchmarks for $k \in \{5, 10, 20\}$, and to choose $k$ and the retriever from it. The pipeline would then be compared with the two current protocols on both benchmarks in terms of accuracy, coverage, number of model calls and \gls{aid}, on the workstation and on the edge devices, and evaluated on vendor-like variants of the entities (renamed attributes, different units, removed \texttt{type} and \texttt{id}) to test the cold-start scenario. Two further risks must be measured: entities for which Stage~3 is needed require two model calls, so the average latency depends on how often Stage~2 accepts; and property lists lengthen each candidate, which may offset part of the reduction in prompt length for large $k$.

\section{Conclusions}
\label{s:conclusions}
This article evaluated lightweight open-source language models for identifying the Smart Data Model of IoT entities with two benchmarks. Benchmark~A (263 \glspl{dm}, 21 models up to 4B parameters) showed that the best lightweight models clearly outperform lexical and dense retrieval baselines in \gls{dm} accuracy, that a lexical retriever remains a strong, inexpensive reference, and that selected models can run on edge devices, with per-entity latencies from seconds on a Jetson AGX Orin to minutes on CPU-only boards. Benchmark~B (228 \glspl{dm}, 25 models up to 120B parameters) showed that, with a candidate catalogue, 13 models reach 85--90\% \gls{dm} accuracy with overlapping confidence intervals, some of them below one second per entity on a fog-class workstation, and that removing the catalogue turns most errors into abstentions rather than wrong answers. In both benchmarks, the constrained and unconstrained protocols rank models differently and output validity depends on the combination of model release and prompt. Absolute accuracies are not comparable across the benchmarks, which differ in snapshot, model set and protocol details. Both benchmarks are built from canonical repository examples; the cold-start onboarding of heterogeneous vendor payloads that motivates this work was not tested, and the results are an upper bound for that setting.

\subsection{Future work}
Several directions remain open. They fall into four groups.

\paragraph{Benchmark robustness and evaluation protocol.}
\begin{itemize}
    \item Test the cold-start and vendor-heterogeneity scenario directly: build payloads that imitate different vendors (renamed and abbreviated attributes, different units and value formats, alternative nesting) for the same \glspl{dm}, collect real payloads from devices onboarded to an \gls{iot} platform, and measure identification accuracy, abstention and latency on them, compared with the canonical examples used here.
    \item Extend the benchmarks with entities whose identifying attributes (\texttt{type}, \texttt{id}) are removed and with entities outside the catalogue, to measure robustness and open-set rejection.
    \item Strengthen the protocol with repeated runs, per-entity error analysis, paired significance tests and structured-output decoding.
    \item Implement and evaluate the RAG pipeline of Section~\ref{s:rag}: measure retriever recall@$k$ on both benchmarks, then compare the pipeline with the two current protocols in accuracy, coverage, number of model calls and latency, on the workstation, on edge devices and on vendor-like variants of the entities.
\end{itemize}

\paragraph{Edge deployment and model adaptation.}
\begin{itemize}
    \item Systematic model compression (INT8/INT4 quantization, AWQ, GPTQ and GGUF formats, pruning and distillation) with evaluation on edge runtimes such as llama.cpp, MLC-LLM, TensorRT-Edge-LLM and Ollama.
    \item Parameter-efficient fine-tuning (LoRA, QLoRA) of small models on taxonomy-labelled data, in place of prompting alone.
    \item Federated adaptation across edge nodes, keeping raw data local for privacy and data-protection compliance.
    \item Validation on further heterogeneous hardware, including RISC-V and lower-tier GPU-accelerated boards, with energy and robustness measured on the device and interpretability checks.
    \item Multi-tier orchestration that selects the model for each tier from its available resources.
\end{itemize}

\paragraph{Agentic and multimodal extensions.}
\begin{itemize}
    \item Multi-agent coordination in which the classifier is one agent among sensing, decision and actuation agents.
    \item Multimodal inputs beyond JSON payloads, covering heterogeneous signal types.
    \item Two application scenarios: real-time multi-agent detection of disinformation and source trust at the point of data collection, and synthetic urban-data generation for smart-city simulation where real data are scarce, imbalanced or privacy-sensitive.
\end{itemize}

\paragraph{Data spaces, workflows and assessment.}
\begin{itemize}
    \item Sovereign data-space integration: policy-aware access control and governance in the Gaia-X and International Data Spaces style around entity resolution outputs, with provenance tracking.
    \item A small-language-model and retrieval engine that ranks sources, detects bias and produces provenance-aware answers over governed data.
    \item Semantic grounding through refined ontology and metadata models (RDF/OWL) for mapping across heterogeneous sources.
    \item Integration with scientific workflow managers (e.g., Pegasus, NextFlow) and with a digital-twin reference model across the edge, cloud and HPC tiers.
    \item FAIR assessment that quantifies how much automated entity resolution improves findability, interoperability and reusability.
    \item Domain adaptation through fine-tuning on workflow-specific ontologies and data formats.
\end{itemize}

\section{Acknowledgments}
This research was partially supported by grant from the Italian Research Center on High Performance Computing, Big Data and Quantum Computing (ICSC) funded by EU-NextGenerationEU (PNRR-HPC, CUP: C83C22000560007), FIWARE Foundation and D.M. n. 117/2023 (CUP: 9311). This work was funded by the Italian Ministry of University and Research (MUR) within the framework of the National Programme “Research, Innovation and Competitiveness for the Green and Digital Transition” (PN RIC) 2021--2027, Call D.D. No. 307 -- Project ECHO TWIN. The project is co-funded by the European Union through the European Regional Development Fund (ERDF). Azione 1.1.2\_CUP: B99H26000290007

\section{Data availability}
All source code, evaluation scripts, and datasets developed in this study are available in the GitHub repository\footnote{\url{https://github.com/datalab-unisalento/LM4ER-artifacts}}.

\appendix

\section{Complete taxonomy of Benchmark B}
\label{p3:app:taxonomy}
Table~\ref{p3:tab:subjects_dms} lists the 228 \glspl{dm} included in the benchmark, grouped by domain and subject. The catalogue used in the constrained prompt contains the 216 distinct subject/\gls{dm} pairs obtained by merging the duplicated Weather and Waste Management subjects.

\begin{table*}[!p]
\centering
\caption{Subjects and \glspl{dm} included in the benchmark (one entity per \gls{dm}).}
\label{p3:tab:subjects_dms}
\scriptsize\setlength{\tabcolsep}{3pt}\renewcommand{\arraystretch}{1.0}
\begin{adjustbox}{max width=\textwidth,center}\begin{tabular}{|p{0.15\textwidth}|p{0.22\textwidth}|p{0.60\textwidth}|}
\hline
\textbf{Domain} & \textbf{Subject} & \textbf{DM} \\\hline
\multirow{1}{*}{\parbox{1.5cm}{\textit{Smart Cities}}}
& Building & Building, BuildingOperation, BuildingType, VibrationsObserved \\\cline{2-3}
& GBFS & free\_bike\_status, gbfs, gbfs\_versions, geofencing\_zones, station\_information, station\_status, system\_alerts, system\_calendar, system\_hours, system\_information, system\_pricing\_plans, system\_regions, vehicle\_types \\\cline{2-3}
& OSLO & BicycleParkingStation, BicycleParkingStationForecast, ResourceReport, ResourceReportForecast \\\cline{2-3}
& Parking & OffStreetParking, OnStreetParking, ParkingAccess, ParkingGroup, ParkingSpot \\\cline{2-3}
& ParksAndGardens & FlowerBed, Garden, GreenspaceRecord \\\cline{2-3}
& PointOfInterest & Beach, Museum, PointOfInterest, Store \\\cline{2-3}
& Ports & BoatAuthorized, BoatPlacesAvailable, BoatPlacesPricing, SeaportFacilities \\\cline{2-3}
& S4BLDG & Actuator, AirToAirHeatRecovery, Alarm, AudioVisualAppliance, Boiler, Building, BuildingSpace, Burner, Chiller, Coil, CommunicationAppliance, Compressor, Condenser, Controller, CooledBeam, CoolingTower, Damper, DuctSilencer, ElectricAppliance, ElectricFlowStorageDevice, ElectricGenerator, ElectricMotor, ElectricTimeControl, Engine, EvaporativeCooler, Evaporator, Fan, Filter, FireSuppressionTerminal, FlowInstrument, FlowMeter, HeatExchanger, Humidifier, Interceptor, Lamp, MedicalDevice, Outlet, ProtectiveDevice, ProtectiveDeviceTrippingUnit, Pump, SanitaryTerminal, ShadingDevice, SolarDevice, SpaceHeater, SwitchingDevice, Tank, Transformer, TransportElement, TubeBundle, UnitaryControlElement, Valve, VibrationIsolator \\\cline{2-3}
& Streetlighting & Streetlight, StreetlightControlCabinet, StreetlightFeeder, StreetlightGroup, StreetlightModel \\\cline{2-3}
& Transportation & AnonymousCommuterId, AnprFlowObserved, APDSObservation, BikeHireDockingStation, BikeLane, CityWork, CrowdFlowObserved, EVChargingStation, FareCollectionSystem, FleetVehicle, FleetVehicleOperation, FleetVehicleStatus, ItemFlowObserved, RestrictedTrafficArea, RestrictionException, Road, RoadAccident, RoadSegment, SpecialRestriction, TrafficFlowObserved, TrafficViolation, TransportStation, Vehicle, VehicleFault, VehicleModel \\\cline{2-3}
& UrbanMobility & ArrivalEstimation, GtfsAccessPoint, GtfsAgency, GtfsCalendarDateRule, GtfsCalendarRule, GtfsFrequency, GtfsRoute, GtfsService, GtfsShape, GtfsStation, GtfsStop, GtfsStopTime, GtfsTransferRule, GtfsTrip, PublicTransportRoute, PublicTransportStop, TransitManagement \\\cline{2-3}
& WasteManagement & WasteContainer, WasteContainerIsle, WasteContainerModel, WasteObserved \\\cline{2-3}
& Weather & SeaConditions, WeatherAlert, WeatherForecast, WeatherObserved \\\cline{2-3}
& WifiNetwork & AccessPoint, WifiPointOfInterest \\\cline{2-3}
& ZEB & AirConditionerTerminal, Area, AreaEnvironmentForecast, Beacon, BuildingZEB, Column, DeviceForecast, Door, Elevator, Equipment, Fan, GatewayController, Glass, IndoorAirConditioner, Lighting, Material, MaterialLayer, Opening, OutdoorAirConditioner, OutdoorAirTreatingUnit, Room, Sensor, Slab, Stair, Storey, TotalHeatExchanger, Wall, WaterHeater, Window \\\hline
\multirow{1}{*}{\parbox{1.5cm}{\textit{Smart Energy}}}
& Battery & Battery, BatteryStatus, StorageBatteryDevice, StorageBatteryMeasurement \\\cline{2-3}
& Consumption & ConsumptionCost, ConsumptionPoint \\\cline{2-3}
& Energy & ACMeasurement, InverterDevice, SolarEnergy, TechnicalCabinetDevice, ThreePhaseAcMeasurement \\\cline{2-3}
& GreenEnergy & GreenEnergyGenerator, GreenEnergyMeasurement, PhotovoltaicDevice, PhotovoltaicMeasurement \\\cline{2-3}
& Weather & SeaConditions, WeatherAlert, WeatherForecast, WeatherObserved \\\hline
\multirow{1}{*}{\parbox{1.5cm}{\textit{Smart Environment}}}
& Environment & AeroAllergenObserved, AirQualityForecast, AirQualityMonitoring, AirQualityObserved, CarbonFootprint, ElectroMagneticObserved, EnvironmentObserved, FloodMonitoring, IndoorEnvironmentObserved, MosquitoDensity, NightSkyQuality, NoiseLevelObserved, NoisePollution, NoisePollutionForecast, PhreaticObserved, RainFallRadarObserved, TrafficEnvironmentImpact, TrafficEnvironmentImpactForecast, WaterObserved \\\cline{2-3}
& FrictionlessData & CSVDialectFrictionlessData, DataPackageFrictionlessData, DataResourceFrictionlessData, TableSchemaFrictionlessData \\\cline{2-3}
& WasteManagement & WasteContainer, WasteContainerIsle, WasteContainerModel, WasteObserved \\\cline{2-3}
& WaterQuality & SludgeQualityObserved, WaterQualityObserved, WaterQualityPredicted \\\cline{2-3}
& Weather & SeaConditions, WeatherAlert, WeatherForecast, WeatherObserved \\\hline
\end{tabular}\end{adjustbox}
\end{table*}

\bibliographystyle{plain}
\bibliography{ref}
\end{sloppypar}
\end{document}